\PassOptionsToPackage{hyphens}{url}
\PassOptionsToPackage{table}{xcolor}
\documentclass{article}
\usepackage[T1]{fontenc}
\usepackage{preprint,times}

\usepackage{amsmath,amssymb}
\usepackage{booktabs}
\usepackage{graphicx}
\usepackage{float}
\usepackage{microtype}
\usepackage{xcolor}
\usepackage{colortbl}
\definecolor{gold1}{HTML}{FFD54F}
\definecolor{gold2}{HTML}{FFF9C4}
\definecolor{green1}{HTML}{81C784}
\definecolor{green2}{HTML}{C8E6C9}
\definecolor{blue1}{HTML}{90CAF9}
\definecolor{blue2}{HTML}{E3F2FD}
\newcommand{\faceroutew}{\textsc{FaceRoute-W}}
\newcommand{\faceroutef}{\textsc{FaceRoute-F}}

\usepackage{multirow}
\usepackage{array}
\usepackage{placeins}
\usepackage{hyperref}
\usepackage{xurl}
\hypersetup{hidelinks,pdfauthor={Boyu Deng, Zhiping Luo, Hsinyu Chen},pdfsubject={Preprint},pdftitle={FaceRoute: Reweighting Reference Access for Multi-Person Identity Preservation}}

\newcommand{\method}{\textsc{FaceRoute}}
\newcommand{\backbone}{\textsc{Qwen-Image-Edit-2511}}
\newcommand{\fluxbackbone}{\textsc{FLUX.2-klein-base-9B}}
\newcommand{\globalroute}{\ensuremath{\mathcal{T}_{\mathrm{all}}}}
\newcommand{\halves}{\texttt{halves}}
\newcommand{\best}[1]{\textbf{#1}}
\newcommand{\uparrowm}{\ensuremath{\uparrow}}
\newcommand{\downarrowm}{\ensuremath{\downarrow}}
\newcommand{\simref}{\ensuremath{\mathrm{sim}_{\mathrm{ref}}}}
\newcommand{\simgt}{\ensuremath{\mathrm{sim}_{\mathrm{GT}}}}
\newcommand{\simmis}{\ensuremath{\mathrm{sim}_{\mathrm{mis}}}}
\newcommand{\copygeo}{\ensuremath{\mathrm{M}_{\mathrm{CP}}}}
\title{FaceRoute: Reweighting Reference Access\\for Multi-Person Identity Preservation}
\author{Boyu Deng\qquad Zhiping Luo\qquad Hsinyu Chen\\[3pt]{\normalsize MT Lab, Meitu Inc.}}
\date{}

\begin{document}

\maketitle

\begin{abstract}
A multi-person editor can make faces look more like their input photographs
without preserving identity any better in a new scene. How much of the gain
from a routing rule can we obtain simply by strengthening attention to the
references? We study this question with \method{}, a training-free intervention
that adds $\log\alpha$ to attention logits from target-image queries to
all reference image keys or just those inside detected faces. On both
MultiID-Bench splits, whole-image routing at $\alpha=1.5$ improves similarity
to the input references and to unseen photographs of the same people with
both \backbone{} and \fluxbackbone{}. All eight paired 95\% bootstrap
intervals exclude zero. Copy-paste preference also rises, and aesthetic
scores fall slightly. On the 1,125 three- to five-person cases of
MultiHuman-Testbench, whole-image routing raises the official Multi-ID score
from 27.9 to 34.3 on FLUX, with count accuracy of 84.9\% versus 85.0\%.
To isolate what routing adds beyond strength, we compare each configuration
with a face-local strength sweep at the same mean gain in reference
similarity. Of 43 comparisons, 37 fall within the sweep for unseen-photo
similarity and 36 for copy-paste preference. After correction within each
backbone and split, none shows a reliable improvement over the sweep.
This distinction matters for individual faces: even when average identity
improves, stronger reference access can benefit one person while increasing
reference preference for another.
\end{abstract}

\begin{figure}[!ht]
\centering
\includegraphics[width=0.96\textwidth]{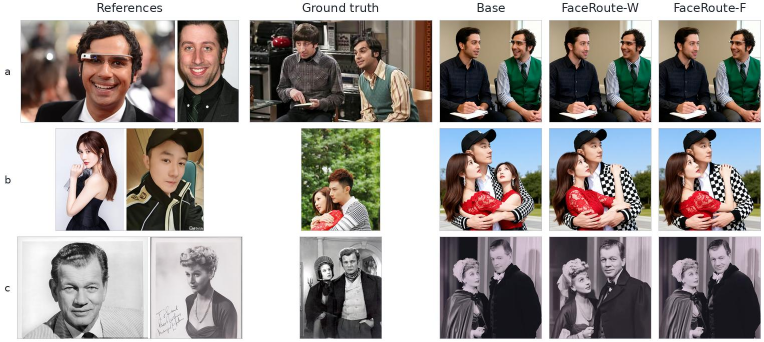}
\caption{Three two-person MultiID-Bench examples with matched seeds and the
40-step \backbone{} setting. Each row shows two identity references, ground
truth, baseline, \faceroutew{} and \faceroutef{}; both routing methods use
$\alpha=1.5$.}
\label{fig:qualitative}
\end{figure}

\section{Introduction}

Multi-person image editing asks a model to preserve several facial identities
while composing a new scene. Frozen editors built on diffusion-transformer
backbones~\citep{dit} encode full reference images and expose them to
target-image queries through joint attention~\citep{qwenimage,flux2klein},
yet generated faces can lose distinctive features or acquire attributes of
another person~\citep{fastcomposer,mixofshow,withanyone}
(Figure~\ref{fig:qualitative}). The identity evidence is already in the
conditioning sequence. We therefore ask (i) whether strengthening
target-to-reference attention improves identity preservation, and (ii)
whether the choice of reference region matters at the same added attention
mass. A third question concerns the output: can a routing rule improve
identity beyond what a simple increase in attention strength achieves at
the same resemblance to the input photographs?

For (i), we add a constant $\log\alpha$ to the attention logits from every
target-image query to the reference-image VAE keys. This multiplies their
unnormalized attention weights by $\alpha$, without training, weight
changes, or a new conditioning branch. Applied to all reference keys, this
whole-image routing (\faceroutew{}) at $\alpha=1.5$ improves reference and
ground-truth identity similarity with frozen
\backbone{}~\citep{qwenimage,qwenimageedit2511} and
\fluxbackbone{}~\citep{flux2klein} on the two-person (P2) and
three-/four-person (P3) splits of MultiID-Bench~\citep{withanyone}; all eight
paired bootstrap intervals lie above zero. The ground-truth photograph is
never given to the editor, so its similarity gain indicates recovered
identity rather than only closer reproduction of the references. On Qwen P2,
adding the same offset to text keys instead lowers both identity metrics,
tying the gain to the reference pathway rather than to a generic positive
bias. Under its default attention allocation, the editor thus under-uses
reference evidence that helps identity. The gain has a cost: copy-paste
preference rises, and raising $\alpha$ further trades aesthetic score for
identity.

Whole-image routing, however, raises every reference key equally: face,
body, and background. On MultiID-Bench P2, detected face boxes cover
$16.35\%$ of the reference area on average, so most boosted keys lie outside
the face, and this imbalance grows for full-body or environmental
references. To study this regime, we assemble a small-face stress test
following the MultiID-Bench protocol~\citep{withanyone}, where the mean
detected face area drops to $1.63\%$.
Face-local routing (\faceroutef{}) detects each reference face with
SCRFD~\citep{scrfd}, maps the box to packed VAE tokens, and adds the same
$\log\alpha$ only to those keys. All other reference tokens remain in the
sequence, so the editor keeps appearance and scene context. The two variants
share one reweighting rule and differ only in the selected key set.

For (ii), \faceroutew{} yields higher reference similarity than \faceroutef{}
on ordinary P2 images at the same $\alpha$. Once we match the added attention
mass, neither backbone shows a clear identity difference. On the small-face
stress test, point estimates favor \faceroutef{}, but the unfiltered paired
intervals include zero (Appendix~\ref{sec:supp-scope}).

The third question requires a different control. We vary $\alpha$ for
\faceroutef{} and trace the relation between similarity to the input
photographs and similarity to a held-out photograph of the same people. A
variant above this curve recovers more identity at the same mean increase in
reference similarity. We also ask whether it lowers copy-paste preference
(CP), a measure of how much the generated face favors the reference over the
held-out photograph. Section~\ref{sec:matched-similarity} tests both
predictions and examines which person benefits when the bias is uneven.

Our contributions are as follows.
\begin{itemize}
    \item \textbf{A training-free control for reference access.}
    A single logit offset improves identity on two frozen editors across
    both MultiID-Bench splits. Face-local P2 gains replicate across three
    seeds. On MultiHuman-Testbench, whole-image routing improves the
    official Multi-ID score for groups of three, four, and five people
    without retuning $\alpha$ (Section~\ref{sec:multihuman}).
    \item \textbf{A test of routing beyond strength.}
    We measure how far each variant lies from the face-local strength sweep
    at matched reference similarity (Eq.~\ref{eq:collapse-residual}). Across
    43 comparisons, no in-range variant reliably improves held-out identity
    or reduces CP after correction within each backbone and split. The
    apparent CP reduction for mid-generation routing does not replicate
    with a second seed.
    \item \textbf{A per-person analysis of the trade-off.}
    Image averages can hide gains for one face and greater reference
    preference for another. We identify these conflicts in 30 of 168
    fully matched Qwen P2 images and test whether assigning strength by
    person helps the least well-preserved identity
    (Section~\ref{sec:redistribution}).
\end{itemize}
Replacing face boxes with SAM3~\citep{sam3} subject masks transfers the
key-selection rule to XVerseBench~\citep{chen2025xverse} (300 prompts,
FLUX), where subject and identity similarity improve over the base editor.

\section{Related Work}

\paragraph{Reference-conditioned personalization.}
Personalization methods use fine-tuning, learned embeddings, adapters, or
identity encoders to represent a subject
\citep{dreambooth,textualinversion,customdiffusion,ipadapter,instantid,photomaker,pulid}.
Multi-subject systems introduce grounding, regional attention, interaction
modules, two-phase customization~\citep{breakascene}, or staged sampling
\citep{msdiffusion,instantfamily,omg,mixofshow,fastcomposer,subjectdiffusion,mosaic,withanyone,dynamicid,storymaker}.
PAF combines inversion, token replacement, perturbation, and masks
\citep{feng2025personalize}. \method{} instead reweights reference VAE tokens
already present in a frozen editor.
Canvas-to-Image, Ar2Can, and CanvasComposer study compositional multi-human
generation with canvas-based controls
\citep{dalva2025canvastoimagecompositionalimagegeneration,borse2026ar2canarchitectartistleveraging,qian2026canvascomposerpersonalizedgroupphoto};
MultiHuman-Testbench broadens multi-human evaluation
\citep{borse2026multihumantestbenchbenchmarkingimagegeneration}.

\paragraph{Inference-time attention control.}
Prompt-to-Prompt edits text--image cross-attention, MasaCtrl reuses source
self-attention keys and values, and FreeControl guides diffusion features
with semantic subspaces and structural conditions
\citep{prompt2prompt,masactrl,freecontrol}; related work also injects source
features \citep{pnp}. These methods address source-image editing or
structure-conditioned generation. \method{} changes target-to-reference
logits in multi-reference joint attention. Appendix~\ref{sec:multiid-systems}
compares these interfaces, including automatically derived masks where
supported.
Regional Prompting associates spatial regions with conditioning
\citep{chen2024trainingfreeregionalpromptingdiffusion}, while GRAG modulates
keys around their group mean \citep{zhang2025grouprelativeattentionguidance}.
Our constant selected-key offset preserves relative logits within the selected
set; Appendix~\ref{sec:supp-knobs} compares related inference-time controls.

DeContext~\citep{shen2025decontext} optimizes pixel perturbations to suppress
target-to-context attention and protect images from unauthorized editing.
We intervene directly on the same attention pathway in the opposite
direction: increasing access to selected reference keys while retaining
unperturbed RGB inputs.

\section{Problem Setup}
\label{sec:problem}

Consider one denoising step of a frozen editor conditioned on a text
prompt and $N$ reference images, one per identity to be preserved. Let
$H^{\mathrm{text}}$, $H^{\mathrm{tgt}}$, and $H_i^{\mathrm{ref}}$ denote
the prompt-encoder tokens (multimodal for \backbone{}), the noisy target-image
tokens, and the packed VAE tokens of reference $i$. Their joint-attention
sequence of length $L$ is
\begin{equation}
    H=[H^{\mathrm{text}};\;H^{\mathrm{tgt}};\;
    H_1^{\mathrm{ref}};\;\ldots;\;H_N^{\mathrm{ref}}].
\end{equation}
We write $\mathcal T\subset\{1,\ldots,L\}$ for the positions of
$H^{\mathrm{tgt}}$ and $\mathcal R_i$ for those of $H_i^{\mathrm{ref}}$.
For one head with key dimension $d$, let $Q,K,V$ be the projections of
$H$; the attention logits and output are
\begin{equation}
    A=\frac{QK^\top}{\sqrt d}+M,\qquad
    O=\operatorname{softmax}(A)V,
\end{equation}
where $M$ is the backbone's existing mask. Target queries
$q\in\mathcal T$ already attend to every $\mathcal R_i$ in the baseline.
We ask whether changing only the logits from $\mathcal T$ to a selected
key set $\mathcal K\subseteq\bigcup_i\mathcal R_i$ improves identity
preservation while following the prompt, with backbone weights fixed and
without specifying where each person should appear.

Similarity to a reference can increase through better identity retention
or through more literal reproduction of the reference photo. We
therefore measure identity against both the references ($\simref$) and
the benchmark ground truth ($\simgt$), a different photo of each person
that is not given to the editor, and use the copy-paste preference
$\copygeo$~\citep{withanyone} (Eq.~\ref{eq:copygeo}) to quantify
relative preference for the reference over the ground truth.

\section{Method}
\label{sec:method}

\method{} strengthens target-to-reference attention with a single logit
bias. \faceroutew{} applies it to all reference keys, and \faceroutef{}
restricts it to detected face keys; the two variants differ only in the
selected key set.

\subsection{Reweighting Reference Access}

For a joint sequence of length $L$, let $\mathcal K$ be the set of
selected reference keys. Define a head-shared bias
$B^{(\ell,t)}\in\mathbb R^{L\times L}$ at layer $\ell$ and denoising
step $t$:
\begin{align}
 B^{(\ell,t)}_{qk}&=\log\alpha\,
    \mathbb 1[q\in\mathcal T,\ k\in\mathcal K],\label{eq:routing}\\
 O'&=\operatorname{softmax}(A+B)V.
\end{align}
We denote the all-target query scope $q\in\mathcal T$ by \globalroute{}.
Adding $\log\alpha$ multiplies the unnormalized attention weight of each
selected key by $\alpha$; $\alpha=1$ recovers the baseline. The default
uses a constant $\alpha$ across all layers and steps, introducing one
user-controlled hyperparameter but no trainable weights.

For one target query, let $S=\sum_{k\in\mathcal K}
\operatorname{softmax}(A)_{qk}$ be its original selected-key mass. At fixed
logits, the biased mass is exactly
\begin{equation}
    S'=\frac{\alpha S}{1+(\alpha-1)S}.
    \label{eq:face-mass}
\end{equation}
When $\alpha>1$ and $0<S<1$, the selected-key mass increases while
relative weights within $\mathcal K$ are preserved.

\subsection{Whole-Image Selection}
\label{sec:whole-method}

The simplest instantiation sets $\mathcal K$ to all packed VAE tokens
of every reference image, $\mathcal K=\bigcup_{i=1}^{N}\mathcal R_i$.
Every target query then reads all reference
content more strongly. This variant requires no face detector and serves
as both a standalone method and a comparator for spatial selection.

\subsection{Face-Local Selection}

\begin{figure}[t]
\centering
\includegraphics[width=\linewidth]{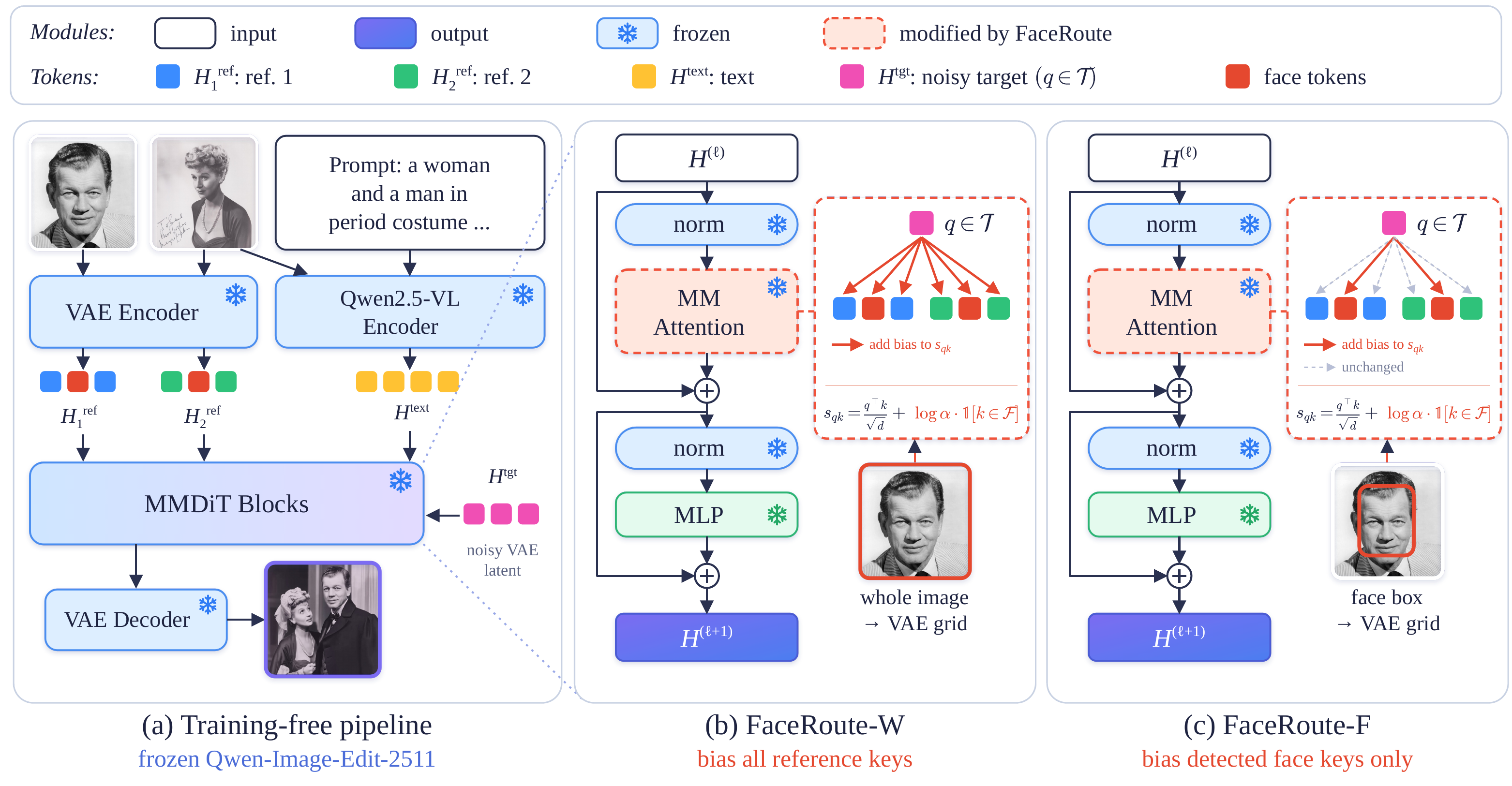}
\caption{\faceroutef{} in Qwen-Image-Edit-2511. Qwen2.5-VL provides multimodal
conditioning, while the VAE supplies reference-image and target tokens.
Detected face boxes select reference keys $\mathcal F$; the whole-image
variant instead selects all reference keys (Section~\ref{sec:whole-method}).
The reused DiT attention operation adds $\log\alpha$ from target queries
to the selected keys; no additional K/V branch or trainable weights are
introduced.}
\label{fig:overview}
\end{figure}

\faceroutef{} narrows $\mathcal K$ to tokens that correspond to detected
faces (Figure~\ref{fig:overview}). For each reference $I_i$,
SCRFD~\citep{scrfd} detects its face on the image resized to the VAE
canvas resolution. Detections covering less than $0.5\%$ of the canvas
are discarded. The retained bounding box is mapped to packed VAE token
indices using floor and ceiling boundaries, producing an index set
$\mathcal F_i\subseteq\mathcal R_i$. If no eligible face is found,
$\mathcal F_i$ is empty
and that reference receives no bias. The union
$\mathcal F=\bigcup_{i=1}^{N}\mathcal F_i$ gives the face-local key
set $\mathcal K=\mathcal F$.

Every target query receives the same bias toward $\mathcal K$. The mask
is symmetric over reference order, but learned logits still determine
which reference a target person prefers. Layer schedules and
cross-reference isolation are diagnostic variants tested in
Appendix~\ref{sec:ablations-app}.

\section{Experimental Setup}
\label{sec:setup}

\subsection{Backbones and Data}

We evaluate \backbone{}~\citep{qwenimage,qwenimageedit2511} (hereafter Qwen) and
\fluxbackbone{}~\citep{flux2klein} (hereafter FLUX) with 40 denoising
steps, guidance scale 4 unless stated otherwise, and $1024\times1024$ outputs. Controlled
comparisons are within-backbone: each routed output shares the prompt,
references, and seed of its baseline. Unless stated otherwise, routing uses
$\alpha=1.5$ with all-target queries (\globalroute{}).

MultiID-Bench~\citep{withanyone} provides 194 two-person (P2) and 33
three-/four-person (P3) instances; a few P3 analyses use an earlier 31-ID
cohort, marked where they appear (Appendix~\ref{sec:alignment-audit}).
As system-level context, we report the training-free
PAF~\citep{feng2025personalize} and three trained methods:
XVerse~\citep{chen2025xverse}, MOSAIC~\citep{mosaic}, and
WithAnyone~\citep{withanyone}. Their backbones and protocols differ, so
these rows are not controlled comparisons
(Appendix~\ref{sec:multiid-systems}).

For the scope ablation, we collect a 49-example two-person small-face
stress test from the web with the MultiID-Bench collection
procedure~\citep{withanyone}. Examples are not selected by routing outcome;
the set size is limited by data availability.
Detected faces cover $1.63\%$ of the reference area on average, versus
$16.35\%$ on ordinary P2 references. All 49 examples are evaluated with
Qwen; an aligned 31-example subset is also evaluated with FLUX
(Appendix~\ref{sec:smallface-49-protocol}). Implementation details are in
Appendix~\ref{sec:reproducibility-scope}.

\subsection{Metrics and Statistical Protocol}

Following the released MultiID-Bench evaluator, generated faces are
matched to ground-truth and reference faces by two independent Hungarian
assignments; a reference-anchored audit on Qwen preserves the direction of
the identity and CP changes (Appendix~\ref{sec:identity-matching-audit}).
The primary scores, $\simref$ and $\simgt$, are cosine similarities to the
matched reference and ground-truth faces under ArcFace, FaceNet, and
AdaFace~\citep{arcface,facenet,adaface}. CLIP-I and CLIP-T measure
image-level ground-truth similarity and prompt alignment~\citep{clip}.
Bld (blending) is the mean identity similarity to non-matched ground-truth
persons; lower is better. Aes is the aesthetic
score~\citep{aesthetic-v25,siglip}. For a matched generated, ground-truth,
and reference triplet $(g,t,r)$, the copy-paste preference
(CP)~\citep{withanyone} is
\begin{equation}
 \copygeo(g,t,r)=
 \begin{cases}
  0, & \theta_\varepsilon(t,r)<\varepsilon,\\[2pt]
  \dfrac{\theta_\varepsilon(g,t)-\theta_\varepsilon(g,r)}
  {\theta_\varepsilon(t,r)}, & \text{otherwise},
 \end{cases}
 \label{eq:copygeo}
\end{equation}
where $\varepsilon=10^{-6}$ and $\theta_\varepsilon$ is the angular distance
computed with stabilized embedding normalization and cosine clipping
(Appendix~\ref{sec:copygeo-implementation}); larger values indicate greater
reference preference.

Paired comparisons average encoder scores within each example, without
outlier filtering, and report percentile 95\% bootstrap intervals
(10{,}000 resamples over exact common IDs); they are the basis for our
MultiID-Bench conclusions. Table~\ref{tab:main} and the 49-example
comparison instead pool encoder scores under the evaluator's
$1.5\times$IQR filter, without intervals, and are descriptive; the
31-example tables use unfiltered means (Appendices~\ref{sec:alignment-audit}
and~\ref{sec:paired-stats}).

A gain at one $\alpha$ does not show that a variant is better than choosing
another $\alpha$. We therefore also compare variants at matched \simref{}.
For a variant $m$, let $\Delta\simref^{(m)}$ and $\Delta\simgt^{(m)}$ be its
mean paired changes from its unrouted baseline, averaged over the three
encoders on the IDs shared by all runs in the comparison. Let $f$ be the
piecewise-linear curve through the origin and the \faceroutef{} $\alpha$
sweep in the $(\Delta\simref,\Delta\simgt)$ plane. The residual
\begin{equation}
 r_m=\Delta\simgt^{(m)}-f\bigl(\Delta\simref^{(m)}\bigr)
 \label{eq:collapse-residual}
\end{equation}
is the \simgt{} gain beyond what changing $\alpha$ gives at the same
\simref{}. Each bootstrap replicate resamples IDs and recomputes $f$ and $m$
together. As a scale for $r_m$, we use runs expected to lie on $f$: other
seeds, reruns, and sweep strengths left out of $f$. Their largest
$\lvert r_m\rvert$ is $0.0076$ on Qwen P2 and $0.0035$ on FLUX P2. We repeat
the comparison on P3. We also repeat it with CP in place of \simgt{}, where a
negative residual is better and each test uses the IDs with defined CP. This
comparison is retrospective and reuses completed runs.

The default $\alpha=1.5$ was chosen retrospectively from a Qwen sweep on
the same benchmark (Table~\ref{tab:alpha}) and reused unchanged for both
routing variants and FLUX. Split-half checks recover it in $93.9\%$ of P2
folds and $51.5\%$ of P3 folds (Appendix~\ref{sec:alpha-selection}).
Appendix~\ref{sec:supp-selection} adds cross-split and cross-backbone checks,
and a separate 50-group five-person test uses fixed $\alpha=1.5$ at guidance
scales 1 and 4 (Appendix~\ref{sec:supp-five-person}).
FID~\citep{fid} is reported only in appendix tables.

\section{Main Results}

\begin{table}[t]
\centering
\caption{MultiID-Bench results. \faceroutew{} biases all reference VAE keys;
\faceroutef{} biases detected-face keys only; the number after each routed
system is $\alpha$. Scores are method-wise pooled, IQR-filtered aggregates of
available scores in each split. Cross-system backbones and protocols differ
(Appendix~\ref{sec:multiid-systems}). Dark/light yellow and green mark the
best/second-best trained and training-free systems within each split and
metric. PAF$^\dagger$ requires additional layout masks; $^\ddagger$its CP uses
68--70 P2 and 5 P3 samples per encoder before IQR filtering.}
\label{tab:main}
\footnotesize
\setlength{\tabcolsep}{2.3pt}
\begin{tabular}{@{}lcccccccc@{}}
\toprule
System & \shortstack{Processed\\/ Total} & $\simgt$ $\uparrow$ & $\simref$ $\uparrow$ & CP $\downarrow$ & Bld $\downarrow$ & CLIP-I $\uparrow$ & CLIP-T $\uparrow$ & Aes $\uparrow$ \\
\midrule
\multicolumn{9}{l}{\emph{Two-person split} --- Trained personalization} \\
XVerse & 194/194 & 0.2298 & 0.2742 & \cellcolor{gold1}0.0374 & \cellcolor{gold2}0.0870 & \cellcolor{gold2}0.7276 & \cellcolor{gold2}0.3218 & \cellcolor{gold2}5.4623 \\
MOSAIC & 194/194 & \cellcolor{gold2}0.2356 & \cellcolor{gold2}0.3113 & \cellcolor{gold2}0.0723 & 0.0929 & 0.6970 & \cellcolor{gold1}0.3288 & \cellcolor{gold1}5.7693 \\
WithAnyone & 194/194 & \cellcolor{gold1}0.4423 & \cellcolor{gold1}0.6397 & 0.2235 & \cellcolor{gold1}0.0688 & \cellcolor{gold1}0.7638 & 0.3203 & 4.9479 \\
\addlinespace[2pt]
\multicolumn{9}{l}{\emph{Two-person split} --- Training-free inference} \\
PAF$^\dagger$ & 194/194 & 0.2486 & 0.3962 & 0.1465$^\ddagger$ & \cellcolor{green1}0.0580 & 0.6639 & 0.2961 & 4.5769 \\
\addlinespace[2pt]
Qwen Base & 194/194 & 0.3892 & 0.5466 & 0.1848 & 0.1193 & 0.7766 & 0.3310 & 5.5301 \\
Qwen + \faceroutew{} $1.5$ & 194/194 & 0.4214 & 0.6056 & 0.2289 & 0.1140 & \cellcolor{green2}0.7804 & 0.3288 & 5.4815 \\
Qwen + \faceroutew{} $2.5$ & 194/194 & \cellcolor{green1}0.4384 & \cellcolor{green1}0.6406 & 0.2549 & 0.1145 & \cellcolor{green1}0.7806 & 0.3296 & 5.3937 \\
Qwen + \faceroutef{} $1.5$ & 194/194 & 0.4170 & 0.5916 & 0.2129 & 0.1168 & 0.7768 & 0.3318 & 5.5003 \\
Qwen + \faceroutef{} $2.5$ & 194/194 & \cellcolor{green2}0.4362 & \cellcolor{green2}0.6359 & 0.2473 & 0.1143 & 0.7800 & 0.3302 & 5.4834 \\
\addlinespace[2pt]
FLUX.2 Base & 194/194 & 0.3465 & 0.4388 & \cellcolor{green1}0.1044 & 0.0775 & 0.7527 & \cellcolor{green1}0.3365 & \cellcolor{green1}5.8342 \\
FLUX.2 + \faceroutew{} $1.5$ & 194/194 & 0.3766 & 0.4866 & 0.1236 & \cellcolor{green2}0.0746 & 0.7611 & 0.3358 & 5.7901 \\
FLUX.2 + \faceroutew{} $2.5$ & 194/194 & 0.3979 & 0.5376 & 0.1658 & 0.0756 & 0.7594 & 0.3309 & 5.7303 \\
FLUX.2 + \faceroutef{} $1.5$ & 194/194 & 0.3684 & 0.4789 & \cellcolor{green2}0.1204 & \cellcolor{green2}0.0746 & 0.7553 & \cellcolor{green2}0.3359 & 5.8098 \\
FLUX.2 + \faceroutef{} $2.5$ & 194/194 & 0.3907 & 0.5271 & 0.1608 & 0.0809 & 0.7595 & 0.3343 & \cellcolor{green2}5.8119 \\
\midrule
\multicolumn{9}{l}{\emph{Three-/four-person split} --- Trained personalization} \\
XVerse & 33/33 & 0.2196 & 0.2687 & \cellcolor{gold1}0.0449 & \cellcolor{gold2}0.0746 & \cellcolor{gold2}0.7157 & \cellcolor{gold2}0.3266 & \cellcolor{gold1}5.5635 \\
MOSAIC & 33/33 & \cellcolor{gold2}0.2353 & \cellcolor{gold2}0.3116 & \cellcolor{gold2}0.0693 & 0.0846 & 0.6736 & 0.3179 & \cellcolor{gold2}5.4441 \\
WithAnyone & 33/33 & \cellcolor{gold1}0.4605 & \cellcolor{gold1}0.6561 & 0.2413 & \cellcolor{gold1}0.0496 & \cellcolor{gold1}0.7647 & \cellcolor{gold1}0.3280 & 4.8973 \\
\addlinespace[2pt]
\multicolumn{9}{l}{\emph{Three-/four-person split} --- Training-free inference} \\
PAF$^\dagger$ & 31/33 & 0.2627 & 0.3788 & 0.1153$^\ddagger$ & 0.0565 & 0.6909 & 0.3141 & 4.5582 \\
\addlinespace[2pt]
Qwen Base & 33/33 & 0.3785 & 0.5314 & 0.1958 & 0.0843 & 0.7647 & 0.3212 & 5.5000 \\
Qwen + \faceroutew{} $1.5$ & 33/33 & 0.4021 & 0.6051 & 0.2550 & 0.0795 & 0.7560 & 0.3207 & 5.4556 \\
Qwen + \faceroutew{} $2.5$ & 33/33 & \cellcolor{green1}0.4323 & \cellcolor{green1}0.6681 & 0.2984 & 0.0767 & \cellcolor{green2}0.7671 & 0.3150 & 5.2661 \\
Qwen + \faceroutef{} $1.5$ & 33/33 & 0.4049 & 0.6057 & 0.2354 & 0.0810 & \cellcolor{green1}0.7748 & 0.3180 & 5.4366 \\
Qwen + \faceroutef{} $2.5$ & 33/33 & \cellcolor{green2}0.4159 & \cellcolor{green2}0.6543 & 0.2998 & 0.0778 & 0.7670 & 0.3151 & 5.3975 \\
\addlinespace[2pt]
FLUX.2 Base & 33/33 & 0.3044 & 0.3626 & \cellcolor{green1}0.0759 & 0.0465 & 0.7128 & 0.3388 & \cellcolor{green1}6.4927 \\
FLUX.2 + \faceroutew{} $1.5$ & 33/33 & 0.3383 & 0.4247 & \cellcolor{green2}0.0981 & \cellcolor{green2}0.0445 & 0.7186 & \cellcolor{green1}0.3404 & 6.4198 \\
FLUX.2 + \faceroutew{} $2.5$ & 33/33 & 0.3919 & 0.5066 & 0.1400 & 0.0547 & 0.7353 & 0.3360 & 6.2450 \\
FLUX.2 + \faceroutef{} $1.5$ & 33/33 & 0.3391 & 0.4215 & 0.1014 & \cellcolor{green1}0.0436 & 0.7157 & \cellcolor{green2}0.3402 & \cellcolor{green2}6.4741 \\
FLUX.2 + \faceroutef{} $2.5$ & 33/33 & 0.3730 & 0.4839 & 0.1463 & 0.0472 & 0.7300 & 0.3349 & 6.3854 \\
\bottomrule
\end{tabular}
\end{table}

\subsection{Whole-Image Routing}
\label{sec:global-routing}

At $\alpha=1.5$, \faceroutew{} improves identity on every backbone--split
combination: paired $\Delta\simref$ ranges from $+0.047$ to $+0.074$ and
$\Delta\simgt$ from $+0.024$ to $+0.034$, with all eight 95\% bootstrap
intervals above zero (Table~\ref{tab:whole-base-paired}).

For \faceroutew{}, raising $\alpha$ from $1.5$ to $2.5$ further increases
identity similarity (differences between the $2.5$ and $1.5$ aggregates in
Table~\ref{tab:main}: $\Delta\simref$ $+0.0350$ to $+0.0819$;
$\Delta\simgt$ $+0.0170$ to $+0.0536$),
while CP increases and Aes decreases on all four backbone--split
combinations, showing an identity--quality trade-off between these two strengths.

\subsection{Face-Local Routing}
\label{sec:face-routing-main}

Restricting the bias to detected-face keys retains most of the identity
gain of \faceroutew{}. On Qwen P2, \faceroutef{} at $\alpha=1.5$ improves
$\simgt$ over Base by a paired $+0.0262$ [$+0.0212,+0.0313$]
(Table~\ref{tab:paired}) and has lower CP than \faceroutew{} at the same
strength (paired \faceroutew{}$-$\faceroutef{} $\Delta\copygeo=+0.0115$
[$+0.0036,+0.0196$]); this paired reduction also holds on Qwen P3
(Table~\ref{tab:key-scope-paired}).

\paragraph{System context.}
Table~\ref{tab:main} also includes XVerse, MOSAIC, WithAnyone, and PAF as
system context; they are not controlled comparisons
(Section~\ref{sec:setup}). Qwen \faceroutef{} at $\alpha=2.5$ reaches P2
identity scores close to WithAnyone's, $(\simref,\simgt)=(0.6359,0.4362)$
versus $(0.6397,0.4423)$, without training, while WithAnyone has lower CP
($0.2235$ vs.\ $0.2473$).

\subsection{Identity and Face Count on MultiHuman-Testbench}
\label{sec:multihuman}

Does stronger reference access still help when the editor must retain as many
as five people? We use all 1,125 three-, four-, and five-person cases from
MultiHuman-Testbench~\citep{borse2026multihumantestbenchbenchmarkingimagegeneration}.
We run FLUX at guidance scale 4 and keep $\alpha=1.5$ without retuning.
Base, \faceroutef{}, and \faceroutew{} share the benchmark prompts,
reference images, and seed, giving 3,375 outputs.

\begin{table}[!ht]
\centering
\caption{MultiHuman-Testbench, three to five people only. Official identity
and count metrics on the same cases, scaled by 100 (higher is better).
F and W denote face-local and whole-image routing, respectively. Bold marks
the largest mean in each group, not a significance test.}
\label{tab:multihuman-official}
\small
\begin{tabular*}{\linewidth}{@{\extracolsep{\fill}}lr rrr rrr@{}}
\toprule
 & & \multicolumn{3}{c}{Multi-ID similarity} & \multicolumn{3}{c}{Count accuracy (\%)} \\
\cmidrule(lr){3-5}\cmidrule(l){6-8}
People & Cases & Base & F & W & Base & F & W \\
\midrule
3 & 375 & 33.2 & 36.7 & \textbf{39.7} & \textbf{91.5} & 90.9 & 90.4 \\
4 & 375 & 26.7 & 29.3 & \textbf{32.5} & 82.9 & 81.6 & \textbf{84.8} \\
5 & 375 & 23.7 & 26.9 & \textbf{30.7} & \textbf{80.5} & 77.9 & 79.5 \\
\midrule
3--5 & 1,125 & 27.9 & 31.0 & \textbf{34.3} & \textbf{85.0} & 83.5 & 84.9 \\
\bottomrule
\end{tabular*}
\end{table}

We use the benchmark's official scoring functions for two metrics. Count
accuracy is the fraction of images with exactly the requested number of
detected faces. Multi-ID sums cosine similarities under the best one-to-one
assignment between generated and reference faces and divides by the number
of references. An unmatched reference contributes zero. Thus a method
cannot raise the score simply by dropping hard cases from the denominator.
Unlike MultiID-Bench, this benchmark provides no held-out photograph for
measuring \simgt{} or CP.

Both variants improve Multi-ID at every group size (Table~\ref{tab:multihuman-official}).
Across all 1,125 cases, \faceroutew{} gains $6.39$ points $[5.99,6.78]$
over Base. The count difference is $-0.09$ percentage points
$[-1.78,1.60]$, so the data do not establish a change in count accuracy.
\faceroutef{} gains $3.07$ Multi-ID points $[2.75,3.39]$ but loses $1.51$
percentage points of count accuracy (difference $-1.51$ $[-3.02,-0.09]$).
Differences and paired 95\% bootstrap intervals use unrounded per-case
scores and 10,000 resamples. These results concern identity and face count,
not the full benchmark's action or image-quality evaluation.

\subsection{Transfer to Subject Masks}
\label{sec:xverse-generalization}

Replacing face boxes with SAM3~\citep{sam3} subject masks transfers the same
key-selection rule beyond faces. On all 300 XVerseBench
prompts~\citep{chen2025xverse}, covering human, animal, and object subjects,
on FLUX with the settings of Section~\ref{sec:setup} and seed 42,
$\alpha=1.5$ raises non-human subject similarity (IP) from $66.59$ to
$68.11$ and human identity (ID) from $50.12$ to $54.68$, maintains DPG
($94.42\to94.93$), and slightly lowers AES ($62.92\to62.44$). At
$\alpha=2.5$, IP and ID rise further ($69.65$, $60.09$) while DPG and AES
decrease, following the identity--quality trade-off observed on
MultiID-Bench. XVerse and MOSAIC scores, per-subject-count breakdowns, and
decay schedules appear in Appendix~\ref{sec:xverse-appendix}.

\FloatBarrier
\section{Ablation Studies}
\label{sec:ablations}

Strength sensitivity is reported in Section~\ref{sec:global-routing}. Here
we ablate reference scope, seed stability, and pathway controls.

\subsection{Effect of Routing Scope}
\label{sec:scope-ablation}

We test whether restricting the bias to face keys changes the outcome. Paired comparisons use 194 P2 and 33 P3 examples.

\begin{table}[t]
\centering
\caption{\faceroutew{} minus \faceroutef{} paired effects at $\alpha=1.5$.
Positive values favor whole-image scope. Intervals are 95\% percentile-bootstrap CIs
(10,000 resamples) on untrimmed exact-ID paired differences
($n=194$ for P2 and $n=33$ for P3; Appendix~\ref{sec:key-scope-paired}).}
\label{tab:scope-main}
\small
\setlength{\tabcolsep}{4pt}
\begin{tabular}{lcc}
\toprule
Backbone / split & $\Delta\simref$ $\uparrow$ & $\Delta\simgt$ $\uparrow$ \\
\midrule
Qwen / P2 & $+0.0113$ [+0.0031, +0.0202] & $+0.0043$ [-0.00004, +0.0087] \\
Qwen / P3 & $+0.0147$ [-0.0022, +0.0306] & $-0.0027$ [-0.0112, +0.0050] \\
FLUX / P2 & $+0.0077$ [+0.0029, +0.0126] & $+0.0074$ [+0.0035, +0.0114] \\
FLUX / P3 & $+0.0033$ [-0.0098, +0.0161] & $-0.0009$ [-0.0100, +0.0076] \\
\bottomrule
\end{tabular}
\end{table}

\paragraph{Ordinary references.}
On Qwen P2, detected face boxes cover $16.35\%$ of the reference canvas on
average. At this scale, \faceroutew{} holds a small edge: the paired
$\Delta\simref$ is $+0.011$ for Qwen and $+0.008$ for FLUX, with
$\Delta\simgt$ differences of $+0.004$ and $+0.007$ respectively
(Table~\ref{tab:scope-main}). When faces occupy a substantial fraction of the image, whole-image routing
applies the bias to more reference keys while still covering the face region.

\begin{figure}[t]
\centering
\includegraphics[width=0.88\textwidth]{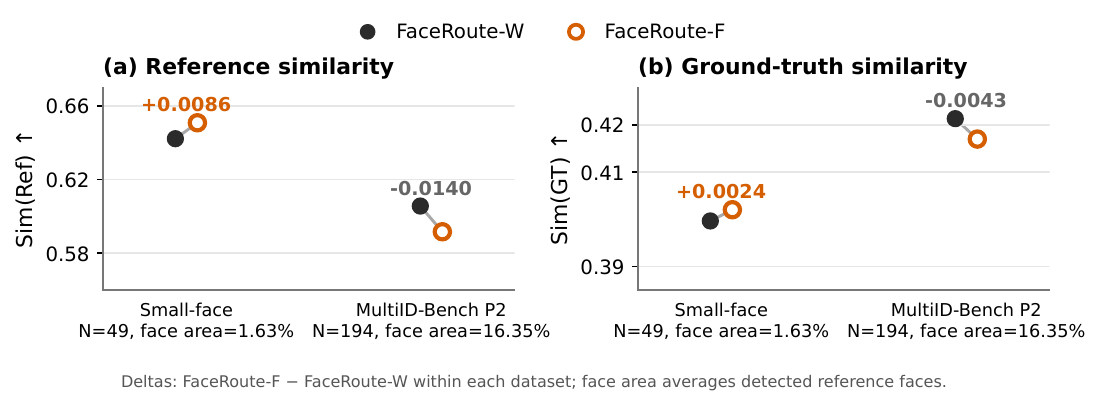}
\caption[Scope comparison on Qwen]{Scope comparison on Qwen at $\alpha=1.5$.
Point estimates
favor \faceroutef{} on the 49-example small-face stress test and
\faceroutew{} on ordinary P2; the paired small-face intervals include zero
(Table~\ref{tab:supp-smallface-ci}). Labels give sample
counts and mean detected face area. Both datasets use method-wise pooled
encoder scores with metric-wise IQR filtering. Deltas are
\faceroutef{} minus \faceroutew{} within each dataset
(Appendix~\ref{sec:smallface-49-protocol}).}
\label{fig:smallface-vs-p2}
\end{figure}

\paragraph{Small reference faces.}
Point estimates favor \faceroutef{} on the small-face stress set. On this 49-example
set where face boxes occupy only $1.63\%$ of the reference canvas,
\faceroutef{} has higher scores than \faceroutew{} on both identity metrics: $+0.0086$
in $\simref$ and $+0.0024$ in $\simgt$ on Qwen
(Figure~\ref{fig:smallface-vs-p2}; Appendix~\ref{sec:smallface-49-protocol}).
These pooled scores carry no intervals; the unfiltered paired intervals
all include zero (Table~\ref{tab:supp-smallface-ci}).

The aligned 31-example cross-backbone subset shows the same
\faceroutef{}-over-\faceroutew{} ordering:
$+0.0083/+0.0035$ in $\simref/\simgt$ for Qwen and $+0.0046/+0.0075$
for FLUX. CP is lower by $0.0072$ and $0.0061$, and the aesthetic score is
higher by $0.041$ and $0.085$, respectively
(Tables~\ref{tab:smallface}--\ref{tab:smallface-flux}).

\paragraph{Reference-background transfer.}
We randomly sampled 80 eligible P2 pairs and included 31 P3 pairs for a
blinded, single-rater comparison of prompt-unrequested reference-background
transfer at $\alpha=1.5$. Among the 16 of 111 pairs for which the rater
identified a direction, \faceroutew{} showed more transfer in 14 and
\faceroutef{} in 2. Figure~\ref{fig:background-transfer} shows three selected
P2 cases; the rating protocol and full counts are in
Appendix~\ref{sec:background-transfer-audit}.

\subsection{Multi-Seed Replication}
\label{sec:seed-ablation}

At $\alpha=1.5$, \faceroutef{}--Base paired effects on P2 replicate across
three generation seeds on both backbones
(Tables~\ref{tab:three-seed} and~\ref{tab:flux-three-seed}): $\Delta\simref$
ranges from $+0.039$ to $+0.045$ and $\Delta\simgt$ from $+0.020$ to
$+0.026$, with every per-seed interval above zero. Per-seed CP results,
including CP-specific encoders and valid counts, appear in
Appendix~\ref{sec:paired-stats}.

\subsection{Pathway and Attention-Mass Controls}

Applying the same $\log 1.5$ offset to text keys instead of reference keys
\emph{decreases} identity similarity on Qwen P2
($\Delta\simref{=}-0.048$, $\Delta\simgt{=}-0.022$), whereas face-key
routing raises both ($+0.045$ and $+0.026$). The gain therefore depends on
the reference pathway rather than on a positive logit offset alone
(Appendix~\ref{sec:text-key-control}).

A mass-matched control on ordinary P2 adjusts whole-image bias strength to
match the reference attention mass of face-local routing at fixed logits,
per query and head. The mass-matched--minus--face-local differences are
unresolved on both backbones
($\Delta\simref$: $-0.0025$ for Qwen, $-0.0027$ for FLUX; $\Delta\simgt$:
$-0.0014$ and $-0.0010$; all intervals span zero), while
whole-image routing at fixed $\alpha$ retains a significant identity advantage over
the mass-matched arm (Appendix~\ref{sec:mass-matched}). This links the equal-$\alpha$ scope difference on ordinary P2 references
to injected reference mass. The small-face point estimates would be consistent with concentrating the bias on
identity-bearing tokens, but the difference is unresolved (Section~\ref{sec:scope-ablation}). Additional controls on detector-box
margins, reference isolation, and layer schedules appear in
Appendix~\ref{sec:ablations-app}; identity-separation, completeness,
position-binding, and copy audits appear in
Appendices~\ref{sec:identity-blending-audit}, \ref{sec:completeness-audit},
\ref{sec:position-binding-audit}, \ref{sec:geometry-diagnostic},
and~\ref{sec:appearance-copy-audit}.

\FloatBarrier

\paragraph{Additional controlled comparisons.}
Appendix~\ref{sec:supp-knobs} compares temperature, reference resolution,
identity-emphasized prompts, CFG, K/V scaling, and a GRAG adaptation within
each backbone. On FLUX P3, temperature $0.8/0.9$ gives no resolved identity
gain, whereas \faceroutef{} improves $\simgt$ by $+0.0258$
[$+0.0194,+0.0327$] over Base. On 50 new five-person groups with fixed
$\alpha=1.5$, its $\simgt$ gain is $+0.0248$ [$+0.0153,+0.0348$] at CFG1 and
$+0.0177$ [$+0.0080,+0.0266$] at CFG4, and both routing scopes retain positive
paired identity gains (Appendix~\ref{sec:supp-five-person}).
Appendix~\ref{sec:supp-scope} adds unfiltered paired intervals and
same-reference scale and attention-mass controls for the scope comparison.

\FloatBarrier
\section{What Does Routing Add Beyond Attention Strength?}
\label{sec:matched-similarity}

A fixed $\alpha$ is not a fixed amount of reference information. Whole-image
routing increases the weights of many more keys than face-local routing.
Section~\ref{sec:ablations} matches the extra attention mass to test the
role of key selection. Here we match an observable property of the outputs:
\emph{how much more closely do the generated faces resemble the input faces?}
This lets us compare changes in scope, schedule, and allocation across people
using the same criterion.

\subsection{Measuring Gains Beyond the Strength Sweep}
\label{sec:collapse}

For each backbone and split, we use the face-local $\alpha$ sweep as a
baseline that changes only strength. At a variant's mean $\Delta\simref$,
we interpolate the sweep's expected $\Delta\simgt$ and subtract it from the
observed gain (Eq.~\ref{eq:collapse-residual}). Matching is between
configuration means on common examples, not between individual images.
A positive residual means better agreement with the unseen photograph at the
same gain in reference resemblance. For CP the desired sign is negative.

\paragraph{An example on Qwen P2.}
Whole-image routing at $\alpha=1.5$ gains $0.0566$ in \simref{} and
$0.0305$ in \simgt{} over Base on 191 common images. At that same
$\Delta\simref$, the face-local sweep predicts a gain of about $0.0313$.
The residual is therefore $-0.0008$ $[-0.0046,+0.0033]$
(Table~\ref{tab:collapse-runs}). The gain over Base is substantial, but this
comparison gives no evidence that broadening the key set improves identity
beyond adjusting strength.

\paragraph{Coverage and uncertainty.}
Across 43 comparisons, 37 fall inside the sweep for \simgt{} and 36 for CP;
the sets differ because CP requires additional valid matches. We exclude
extrapolations from the main inference. All in-range residual intervals
include zero after Bonferroni correction within each backbone--split block.
These are comparisons of existing runs, some of them reruns, not 43
independent trials. The result neither establishes equivalence nor rules out
improvements from other routing mechanisms.

\begin{figure}[t]
\centering
\includegraphics[width=\textwidth]{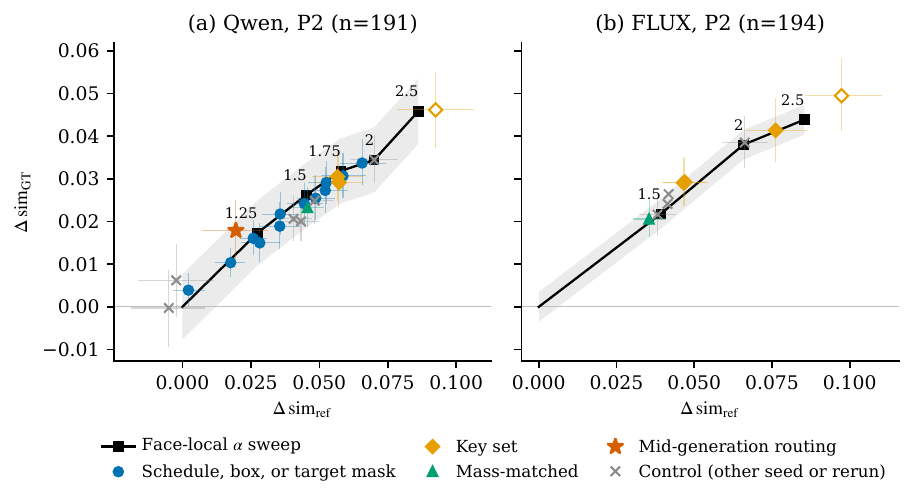}
\caption{Reweighting variants against the face-local $\alpha$ sweep (black;
labels give $\alpha$). Each point is a mean paired change from the unrouted
baseline, with 95\% bootstrap intervals; hollow points lie outside the sweep.
The gray band spans the largest control deviation from the curve, $\pm0.0076$
for Qwen and $\pm0.0035$ for FLUX. The Qwen text-key control, at
$(-0.048,-0.022)$, is outside the axes.}
\label{fig:collapse-plane}
\end{figure}

\paragraph{Two-person results.}
We test 18 runs on Qwen P2 and five on FLUX P2. They cover layer and step
schedules, detector-box margins, attention-derived target masks, other key
sets, mass matching, and per-person routing that starts mid-generation.
Figure~\ref{fig:collapse-plane} plots them with the $\alpha$ sweep;
Appendix~\ref{sec:matched-similarity-app} lists every run and seven more on
smaller cohorts.

On Qwen P2, 16 of the 18 runs fall within the swept \simref{} range. For 15 of
them, the 95\% residual interval lies within $\pm0.007$. The exception is
mid-generation per-person routing, with a residual of $+0.0056$
[$-0.0011,+0.0118$]; a second seed gives $+0.0003$ [$-0.0061,+0.0066$]. On
FLUX P2, four of the five runs are in range, with intervals within $\pm0.006$.
Two in-range intervals narrowly exclude zero, one on each side of the curve,
but all in-range intervals include zero after Bonferroni correction within
each backbone. Among these variants, we observe no resolved gain in \simgt{}
at matched \simref{}.

\paragraph{The same pattern on P3.}
We repeat the comparison with 17 Qwen runs ($n=31$) and three FLUX runs
($n=33$) on P3. Of these, 15 and two fall within the swept range, and all 17
intervals include zero (Table~\ref{tab:collapse-p3}). For example, whole-image
routing at $\alpha=1.5$ has a residual of $-0.0053$ [$-0.0124,+0.0036$] on Qwen
and $-0.0027$ [$-0.0088,+0.0032$] on FLUX. The cohorts are small and the
intervals wide, so modest effects could go undetected.

\paragraph{CP at matched \simref{}.}
A variant could stay on the \simgt{} curve and still copy less from the
reference. We therefore replace \simgt{} with CP in
Eq.~\ref{eq:collapse-residual}; a negative residual is then better. Of 43
comparisons across both backbones and splits, 36 are in range. All 36 intervals
include zero after Bonferroni correction within each block
(Table~\ref{tab:collapse-cp}). Two exclude zero before correction, both on Qwen
P2. The mass-matched control is barely above the curve, at $+0.0031$
[$+0.0000,+0.0060$]. Mid-generation per-person routing is below it, at
$-0.0093$ [$-0.0154,-0.0033$].

The second result does not replicate. On the 159 images with CP in both seeds,
the residual is $-0.0096$ [$-0.0159,-0.0034$] with the first seed and $-0.0021$
[$-0.0090,+0.0052$] with the second. Nor does the reduction come from routing
itself, which stays on the curve in both seeds; it comes mainly from isolating
the references, where $f$ is extrapolated (Table~\ref{tab:midstep-cp}). We
therefore do not claim that mid-generation routing reduces copying.

\paragraph{A possible explanation.}
One explanation is that these variants change how strongly target queries read
the references, but not what the references contain: the keys and values still
come from the frozen backbone. Scope, schedule, and strength would then be
different ways to reach a point on the same curve, as the mass-matched control
also suggests (Appendix~\ref{sec:mass-matched}). We have not tested this
explanation directly, and it does not cover every control. Temperature, K/V
scaling, and lower reference resolution do not raise \simgt{} in
Figure~\ref{fig:supp-knob-plane}. On P2, isolating the references from each
other lowers \simref{} below the swept range
(Appendix~\ref{sec:matched-similarity-app}).

\subsection{Redistributing the Bias Across People}
\label{sec:redistribution}

A small residual for an average face can hide a large redistribution between
people. We therefore change the unit of analysis from a configuration mean
to the individual identities within each image.

\paragraph{Image averages can hide individual losses.}
We compare Base with \faceroutef{} at $\alpha=1.5$ on Qwen and score each
person separately, averaging the three encoders. All encoders match every
person in both outputs for 168 of 194 P2 images and 21 of 33 P3 images. We
count a conflict when one person's \simgt{} rises by more than $0.02$ while
another person's \simgt{} does not rise, but that second person's \simref{}
increases and their CP rises by more than $0.02$. This occurs in 30 of 168 P2
images and 6 of 21 P3 images.

\paragraph{A rule that needs no ground truth.}
Can a different $\alpha$ for each person help? We apply $\alpha=1.5$ to the
face keys of the person with the lower Base \simref{} and keep $\alpha=1$ for
the other. The test uses 24 Qwen P2 images, chosen by reference face size and
Base \simref{} without ground truth, and two seeds. The first-seed baseline
fixes the choice for both seeds. The reverse assignment boosts the other
person instead. On the 21 images with complete scores in every run, the rule
raises the lowest \simgt{} in the image by $+0.0233$ [$+0.0049,+0.0408$] over
the reverse assignment (Table~\ref{tab:redistribution}). The difference is
$+0.0320$ [$+0.0078,+0.0569$] for the first seed and $+0.0147$
[$-0.0090,+0.0345$] for the second, which did not inform the choice. CP follows
the bias: relative to Base, it changes by $+0.0387$ [$+0.0219,+0.0562$] for the
boosted person and by $-0.0175$ [$-0.0299,-0.0050$] for the other.

\begin{table}[t]
\centering
\small
\caption{Per-person strength on Qwen P2: paired differences in the lowest
\simgt{} in each image and in image-mean CP, with 95\% bootstrap intervals.
The rule boosts the person with the lower Base \simref{}; the reverse boosts
the other. Higher \simgt{} and lower CP are better.}
\label{tab:redistribution}
\begin{tabular}{lccc}
\toprule
Comparison & $n$ & $\Delta$ lowest \simgt{} & $\Delta$ mean CP \\
\midrule
\multicolumn{4}{l}{\emph{Mean of two seeds}} \\
Rule $-$ Base & 21 & $+0.0211$ [$+0.0027,+0.0365$] & $+0.0106$ [$-0.0004,+0.0224$] \\
Reverse $-$ Base & 21 & $-0.0022$ [$-0.0137,+0.0091$] & $+0.0135$ [$+0.0020,+0.0249$] \\
Rule $-$ reverse & 21 & $+0.0233$ [$+0.0049,+0.0408$] & $-0.0030$ [$-0.0153,+0.0097$] \\
\midrule
\multicolumn{4}{l}{\emph{First seed only}} \\
Rule $-$ shared $\alpha=1.25$ & 22 & $+0.0006$ [$-0.0145,+0.0156$] & $-0.0058$ [$-0.0215,+0.0095$] \\
Rule $-$ shared $\alpha=1.5$ & 22 & $-0.0133$ [$-0.0236,-0.0038$] & $-0.0074$ [$-0.0200,+0.0068$] \\
\bottomrule
\end{tabular}
\end{table}

\paragraph{No resolved gain over a shared strength.}
Against a shared $\alpha=1.25$, the rule shows no resolved difference in the
lowest \simgt{}; against a shared $\alpha=1.5$, it is lower by $0.0133$
[$0.0038,0.0236$]. For the boosted person, $\Delta\simgt/\Delta\simref$ is
$0.0430/0.0796=0.54$, inside the $0.49$--$0.63$ range of the Qwen $\alpha$
sweep. Per-person strength thus selects who receives stronger reference
access. In this small test, it gives no resolved identity gain over sharing
that strength.

\section{Discussion}

Under default attention allocation, both tested editors under-use reference
evidence that helps identity: a training-free logit bias toward reference
VAE keys raises identity similarity on both backbones, whereas the same
offset on text keys lowers it on Qwen P2. Our evidence suggests that
spatial selection mainly changes how much reference mass is injected. On ordinary P2 references, no
resolved identity difference remains once \faceroutew{} is rescaled to
inject the same reference attention mass as \faceroutef{}; on the
small-face stress set, point estimates favor
\faceroutef{}, but the paired intervals include zero
(Section~\ref{sec:scope-ablation}). The other
reweighting variants follow the same pattern: at matched \simref{}, none
shows a resolved \simgt{} gain over changing $\alpha$ on P2 or P3, and the one
apparent CP reduction does not replicate
(Section~\ref{sec:matched-similarity}). Going beyond this curve may require
changing what the references contribute, not only how strongly they are
read.

The intervention changes only attention logits between existing tokens. It
needs no training, weight changes, or target-side layout masks;
\faceroutef{} additionally needs only reference face boxes. It therefore
applies to editors that expose compatible target-to-reference
joint-attention logits. Routing strength sets an identity--quality
trade-off: for \faceroutew{}, raising $\alpha$ from $1.5$ to $2.5$
increases identity similarity and CP and lowers Aes on both backbones and
splits (Table~\ref{tab:main}).

\paragraph{Future directions.}
The fixed scalar could be replaced by a lightweight learned bias module
trained with the backbone frozen. As a first step beyond image editing, a
two-pass, trajectory-guided adaptation to the MiniMax-H3 image-to-video
model~\citep{minimaxh3} raises video-mean ArcFace similarity by $+0.0268$
and last-frame similarity by $+0.0434$ on ten single-person inputs
(Appendix~\ref{sec:h3-extension}).

\section{Limitations}
\label{sec:limitations}

\method{} operates on keys the backbone has already encoded; it cannot
recover identity detail absent from the reference representation or
guarantee correct identity-to-position binding when the backbone confuses
target persons. Increasing $\alpha$ can improve identity similarity at an
aesthetic cost (Table~\ref{tab:main}), and the current method offers no
automatic way to select the optimum.

On the small-face stress set, the face-local advantage is a point
estimate whose paired intervals include zero
(Table~\ref{tab:supp-smallface-ci}).
On ordinary P2, whole-image routing has higher paired $\simref$ on both
backbones, while P3 identity-scope intervals span zero
(Table~\ref{tab:scope-main}). A face-area threshold for choosing between
the scopes remains to be determined.

The matched-\simref{} comparison is retrospective. It does not test
equivalence, and some runs repeat a configuration. The P3 cohorts are small:
31 and 33 images for \simgt{}, and 18--26 for CP. Among the variants, only
mid-generation routing was rerun with a second seed. The per-person test uses
24 Qwen images and two seeds.

Our identity evaluation relies on embedding-based metrics. Image experiments
cover two backbones; the video extension evaluates ten single-person H3 inputs
under a face-visible, two-pass protocol (Appendix~\ref{sec:h3-extension}).
Generalization to other architectures and broader motion conditions remains
to be evaluated.

\section{Conclusion}

A single attention offset lets frozen editors use more of the identity
information in their reference images. On MultiID-Bench, stronger reference
access improves similarity to photographs the editor never sees, but also
increases copy-paste preference and slightly lowers aesthetic scores. On the
three- to five-person subset of MultiHuman-Testbench, whole-image routing
raises Multi-ID by 6.39 points without a statistically clear change in count
accuracy.

The gain over an unrouted editor and the gain over a tuned strength are
different claims. At matched reference similarity, none of the in-range
comparisons shows a reliable improvement in held-out identity or copy-paste
preference over the face-local sweep after correction. This makes the sweep
a useful baseline for testing new routing rules. The per-person analysis
also identifies a limitation of that baseline: the same average score can
hide different outcomes for the people in a scene. A useful next test is
whether a routing rule can improve the least well-preserved face without
increasing reference preference for the others.

\subsection*{AI use statement}
Large language models assisted with literature discovery, drafting and revising
text, implementing and debugging code, experiment planning, and interpreting
results and reviewer feedback. The core research idea originated with the
authors, who retain responsibility for the implementation, source verification,
experimental evidence, and all claims. AI assistance is not an independent
validation of those claims.

\subsection*{Ethics statement}
Identity-preserving editing can support creative and assistive work but also
facilitate impersonation, non-consensual editing, and deceptive media.
Deployments should require rights or consent for references, preserve provenance
where possible, and restrict high-risk identity use. Face encoders may carry
demographic bias, so aggregate similarity does not imply uniform performance.
MultiID-Bench is used under its non-commercial research license; we do not
redistribute source images. Public availability does not establish subject
consent, and the benchmark lacks demographic labels for responsible subgroup
analysis. The video extension carries the same identity-misuse risks.

\subsection*{Reproducibility statement}
The method, inference settings, metric definitions, valid-set rules, and paired
analyses are specified in the main text and appendices. The appendix includes
per-seed results and the two-pass H3 protocol. Code, evaluation scripts, and
experiment configurations are planned for release;
Appendix~\ref{sec:reproducibility-scope} distinguishes recorded details from
remaining immutable-artifact gaps. No public code release is claimed here.

\bibliography{references}
\bibliographystyle{preprint}

\clearpage
\appendix
\clearpage
\section{Dataset Examples}
\label{sec:dataset-examples}
\suppressfloats[t]
\FloatBarrier

\begin{figure}[!ht]
\centering
\vspace{-0.5em}
\includegraphics[width=\textwidth,height=0.85\textheight,keepaspectratio]
{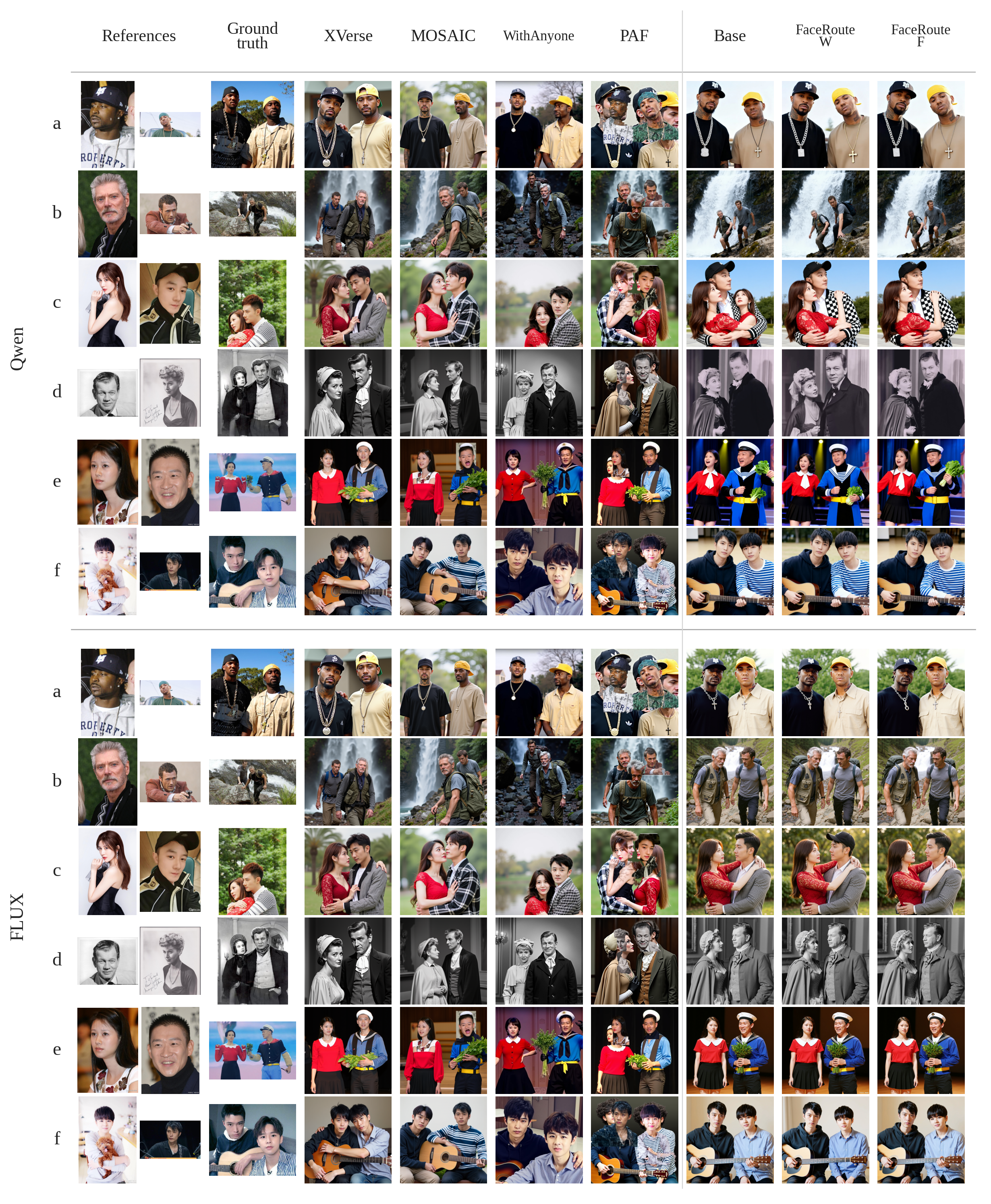}
\vspace{-1.5em}
\caption{MultiID-Bench two-person examples. Each group shows two identity
references, ground truth, and generated outputs from baseline,
\faceroutew{}, and \faceroutef{} ($\alpha=1.5$, \backbone{}, 40 steps).}
\label{fig:multiid-examples}
\end{figure}

\begin{figure}[!ht]
\centering
\vspace{-0.5em}
\includegraphics[width=\textwidth,height=0.82\textheight,keepaspectratio]
{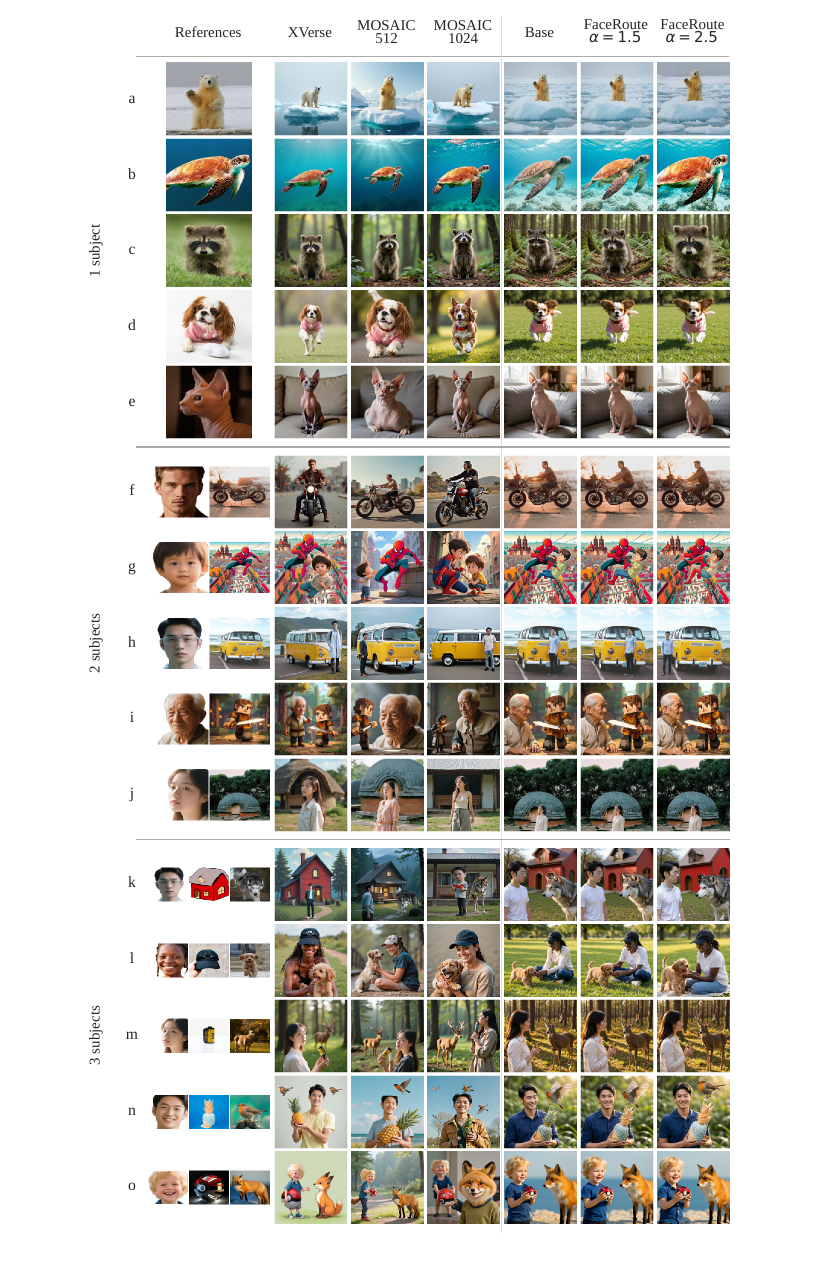}
\vspace{-0.25em}
\caption{XVerseBench examples. Each group shows subject references and
generated outputs from the \fluxbackbone{} baseline and \method{}
(mask) variant.}
\label{fig:xverse-examples}
\end{figure}

\section{Data Alignment Audit}
\label{sec:alignment-audit}

The canonical 40-step Qwen and FLUX.2-klein comparisons on the MultiID-Bench
two-person (p2) and three-/four-person (p3) splits are aligned by split,
prompt, evaluator, resolution, and fixed seed. Table~\ref{tab:main} reports
completed Qwen and FLUX evaluations on all 194 p2 and 33 p3 inputs.
The two historical p3 exclusions lacked \texttt{ori.jpg} in evaluation
staging, not in the source benchmark: their ground truths were stored as
\texttt{gt.webp} and \texttt{gt.png} and missed by JPG-only staging.
Reevaluation uses these original files and the existing generated outputs.
The key-scope and Whole--Base comparisons use the completed 33-ID P3 cohort
from the same original generation arms. CP pair counts remain metric-specific.
The Qwen small-face scope comparison uses 49 examples: the original aligned
31 plus 18 supplementary examples, pooled before IQR filtering
(Appendix~\ref{sec:smallface-49-protocol}).
The Qwen and FLUX small-face tables use the same aligned 31-example source
manifest, excluding the corrupted samples \texttt{0021} and \texttt{0030}
and the prompt-invalid \texttt{0032} from the original local collection. All
full-reference rows retain 31 evaluator-valid outputs; the FLUX crop baseline
retains 30 after validity filtering. These are within-backbone stress tests,
not an official benchmark, and no cross-backbone absolute ranking is claimed.

The 4-step p3 baseline, constant all-target \faceroutef{} routing, and layer-decay rows share
31 valid IDs and have complete identity, CP, Aesthetic, CLIP-I, CLIP-T, and FID
summaries. For p2, the original DMDR-4 generation directory and official
evaluation summary are traceable and report 171/194 valid examples. We restore
its identity, ArcFace, CP, non-match, Aesthetic, and FID fields in
Table~\ref{tab:fourstep}. CLIP-I/T are backfilled separately on exactly these
171 successful IDs, without recomputing the other metrics. Because the baseline
and routed successful-ID sets have not been intersected, the p2 comparison
remains descriptive rather than paired. A machine-readable audit is kept
alongside the draft source.

\paragraph{Evaluator aggregates versus paired statistics.}
The benchmark evaluator computes summary statistics separately for each
method and metric. Its default IQR filter retains scores in
$[Q_1-1.5\,\mathrm{IQR},\;Q_3+1.5\,\mathrm{IQR}]$, where
$\mathrm{IQR}=Q_3-Q_1$. The implementation falls back to robust statistics
if filtering would discard more than half the values. Consequently,
processed-record counts, metric-valid counts, and retained counts after
outlier removal are distinct. Qwen at $\alpha=2.5$ now retains all 194
two-person records after evaluation retries and a null-handling fix.
Undefined values remain null and do not enter numeric IQR filtering;
available metrics from the same record still contribute. Processed/Total
therefore reports coverage, not complete metric availability or correct
person counts. Archived runs retain their recorded populations.

Paired analyses instead intersect successful IDs and use untrimmed per-sample
scores, averaging available face-encoder scores as specified by each audit.
Metric-specific intersections are retained rather than imputed. The Qwen three-seed
CP table uses one common 177-ID intersection across all six generation arms;
the Qwen single-seed CP comparison uses its own 187-ID intersection. Their S0
effects therefore differ ($+0.0271$ versus $+0.0263$) without inconsistency.
On the completed 33-ID Qwen scope cohort, whole-reference minus face-local
reference-similarity aggregates give $-0.0006$, whereas the untrimmed paired
difference is $+0.0147$ (Tables~\ref{tab:main} and~\ref{tab:scope-main}).

The FLUX three-seed study uses 194 identity pairs per seed and ArcFace-only
CP on seed-specific intersections of 176, 175, and 174 IDs. It does not use
the Qwen common-177 protocol or the main table's three-encoder CP aggregate
(Appendix~\ref{sec:flux-three-seed}).

\section{Official Key-Scope Paired Analysis}
\label{sec:key-scope-paired}

For the face-local and whole-reference rows in
Table~\ref{tab:official-key-scope}, we intersect successful sample IDs and
compute an untrimmed per-sample mean over ArcFace, FaceNet, and AdaFace. We
report whole-reference minus face-local deltas, paired percentile-bootstrap
95\% intervals (10,000 replicates), and two-sided sign-flip tests (100,000
replicates; seed 20260814). The common-ID counts are 194 for P2 and 33 for P3.
CP uses 22 Qwen and 27 FLUX P3 pairs with defined scores in both arms. These paired values can
differ from the main table's configured method-wise aggregation and are used to
judge scope differences rather than compare rounded aggregate means.
Table~\ref{tab:key-scope-paired} reports the full set.

\begin{table}[ht]
\centering
\caption{Exact-common-ID paired key-scope analysis at \(\alpha=1.5\).
Deltas are whole-reference minus face-local; positive \(\Delta\copygeo\) is
a cost. Identity comparisons use 194 P2 and 33 P3 pairs; CP counts are metric-specific.
A confidence interval crossing zero is treated as unresolved.}
\label{tab:key-scope-paired}
\small
\setlength{\tabcolsep}{4pt}
\begin{tabular}{lllccc}
\toprule
Backbone & Split & Metric & \(n\) & \(\Delta\) [95\% CI] & \(p\) \\
\midrule
\backbone{} & p2 & \(\Delta\simref\) & 194 &
\(+0.0113\) [\(+0.0031,+0.0202\)] & 0.00775 \\
\backbone{} & p2 & \(\Delta\simgt\) & 194 &
\(+0.0043\) [\(-0.00004,+0.0087\)] & 0.0574 \\
\backbone{} & p2 & \(\Delta\copygeo\) & 187 &
\(+0.0115\) [\(+0.0036,+0.0196\)] & 0.00363 \\
\midrule
\backbone{} & p3 & \(\Delta\simref\) & 33 &
\(+0.0147\) [\(-0.0022,+0.0306\)] & 0.0954 \\
\backbone{} & p3 & \(\Delta\simgt\) & 33 &
\(-0.0027\) [\(-0.0112,+0.0050\)] & 0.5180 \\
\backbone{} & p3 & \(\Delta\copygeo\) & 22 &
\(+0.0283\) [\(+0.0093,+0.0467\)] & 0.0104 \\
\midrule
\fluxbackbone{} & p2 & \(\Delta\simref\) & 194 &
\(+0.0077\) [\(+0.0029,+0.0126\)] & 0.0020 \\
\fluxbackbone{} & p2 & \(\Delta\simgt\) & 194 &
\(+0.0074\) [\(+0.0035,+0.0114\)] & 0.00033 \\
\fluxbackbone{} & p2 & \(\Delta\copygeo\) & 178 &
\(+0.0028\) [\(-0.0016,+0.0074\)] & 0.2357 \\
\midrule
\fluxbackbone{} & p3 & \(\Delta\simref\) & 33 &
\(+0.0033\) [\(-0.0098,+0.0161\)] & 0.6367 \\
\fluxbackbone{} & p3 & \(\Delta\simgt\) & 33 &
\(-0.0009\) [\(-0.0100,+0.0076\)] & 0.8551 \\
\fluxbackbone{} & p3 & \(\Delta\copygeo\) & 27 &
\(+0.0014\) [\(-0.0072,+0.0112\)] & 0.7770 \\
\bottomrule
\end{tabular}
\end{table}

The only resolved FLUX identity-scope difference is the small p2 advantage for
whole-reference routing; FLUX p3 does not distinguish the scopes. Qwen p2
resolves both a whole-reference \(\simref\) advantage and a higher CP cost,
whereas Qwen p3 does not resolve an identity difference but shows a higher CP
cost for whole-reference routing. The data therefore support reference
reweighting as the cross-backbone effect and face localization as a
backbone- and split-dependent regularizer, not a universal source of stronger
identity similarity.

The FLUX three-/four-person paired mean ordering---higher $\simref$, lower
$\simgt$, and higher CP for whole-reference routing---is descriptive, not
three independent pieces of evidence for copying. For a fixed matched face
triplet, CP increases algebraically with higher reference similarity and lower
ground-truth similarity (Eq.~\ref{eq:copygeo}); it does not measure background
transfer. Its paired $+0.0014$ estimate uses 27 common CP-valid samples, not
the difference of arm means with different valid sets. Neither these
unresolved contrasts nor the corresponding reward trend establishes that
localization becomes more beneficial with additional people.

\section{Identity-Consistent Matching Audit}
\label{sec:identity-matching-audit}

The released evaluator independently optimizes generated-to-GT and
generated-to-reference assignments. A generated face can consequently be
paired with GT identity A and reference identity B in one CP triplet. We retain
that protocol in the main tables for direct MultiID-Bench comparability and run
a stricter reference-anchored audit as a robustness check. In this audit,
generated and GT faces are independently assigned one-to-one to the same set of
reference identities, and triplets $(g_i,t_i,r_i)$ are then constructed by
reference identity. Samples require equal, nonzero generated, GT, and reference
face counts. Baseline and $\alpha=1.5$ use exact common IDs; statistics average
ArcFace, FaceNet, and AdaFace within each sample without outlier trimming.

Identity mismatch under independent assignment is empirically nonzero. For
baseline/method, FaceNet mismatch rates are 13.5\%/12.4\% on p2 and
27.1\%/30.0\% on p3; ArcFace rates are 0.55\%/0\% and 7.46\%/7.46\%; AdaFace
rates are 2.94\%/1.76\% and 12.9\%/4.29\%, respectively. Table
\ref{tab:identity-matching-audit} shows positive identity and CP changes
with intervals above zero after reference anchoring. The directions thus
persist on this stricter retained subset, rather than arising only under
independent assignment. Because eligibility also changes, the audit does not
isolate matching as the sole source of score differences. It neither makes
CP a geometry metric nor evaluates identity-to-position binding.

\begin{table}[ht]
\centering
\caption{Reference-anchored robustness audit for the 40-step Qwen base
configuration with $\alpha=1.5$ versus the unrouted baseline on exact common
IDs. Positive $\Delta\copygeo$ is a cost. Intervals
are paired-bootstrap 95\% CIs (10,000 replicates); $p$ is a two-sided sign-flip
test (100,000 replicates; seed 20260812).}
\label{tab:identity-matching-audit}
\begin{tabular}{lcccc}
\toprule
Split & Metric & $n$ & $\Delta$ [95\% CI] & $p$ \\
\midrule
p2 & $\Delta\simref$ & 168 & $+0.0450$ [$+0.0378,+0.0522$] & $\leq10^{-5}$ \\
p2 & $\Delta\simgt$ & 168 & $+0.0256$ [$+0.0200,+0.0312$] & $\leq10^{-5}$ \\
p2 & $\Delta\copygeo$ & 168 & $+0.0263$ [$+0.0197,+0.0331$] & $\leq10^{-5}$ \\
\midrule
p3 & $\Delta\simref$ & 21 & $+0.0610$ [$+0.0442,+0.0798$] & $\leq10^{-5}$ \\
p3 & $\Delta\simgt$ & 21 & $+0.0317$ [$+0.0195,+0.0451$] & $6.0\!\times\!10^{-5}$ \\
p3 & $\Delta\copygeo$ & 21 & $+0.0420$ [$+0.0253,+0.0592$] & $1.9\!\times\!10^{-4}$ \\
\bottomrule
\end{tabular}
\end{table}

\section{Position-Partitioned Query-Scope Control}
\label{sec:position-control}

As a diagnostic, we tested a two-person position-partitioned control
(\halves{}) that divides target tokens by packed-grid column into
$\mathcal{T}_L$ and $\mathcal{T}_R$. Its bias is
\begin{equation}
 B_{qk} = \log\alpha\;
 \big(\mathbb{1}[q\in\mathcal{T}_L,\, k\in\mathcal{F}_1]
     + \mathbb{1}[q\in\mathcal{T}_R,\, k\in\mathcal{F}_2]\big).
\end{equation}
Thus each target partition is biased toward one reference face. Table
\ref{tab:scope} compares this control with all-target \faceroutef{} at matched strength.
All-target \faceroutef{} gives higher overall matched identity similarities and lower
FID, while the position-partitioned control gives lower non-matched similarity
and CP. Because evaluation uses optimal matching, this experiment
does not establish which method better follows a requested spatial assignment.

\begin{table}[ht]
\centering
\caption{4-step LoRA p2 query-scope diagnostic at $\alpha=2$. The recorded
artifact provides identity/copy, Aesthetic, and FID values; ArcFace and CLIP
values are not available for every row and are shown as unavailable here.
Table~\ref{tab:fourstep} lists the available baseline ArcFace and CLIP-I/T
values and the \globalroute{} CLIP-I/T values.
\globalroute{} denotes all-target queries; the routed row uses \faceroutef{}.}
\label{tab:scope}
\small
\setlength{\tabcolsep}{2.5pt}
\begin{tabular}{lcccccccccc}
\toprule
Method & Valid & $\simref$ & $\simgt$ & Arc-ref & Arc-GT & $\copygeo$ & $\simmis$ & Aes. & CLIP-I/T & FID \\
\midrule
Baseline & 171/194 & 0.5658 & 0.4022 & -- & -- & \best{0.1936} & 0.2293 & 5.6495 & -- & 122.24 \\
\halves{} & 172/194 & 0.6465 & 0.4374 & -- & -- & 0.2653 & \best{0.1546} & 5.6350 & -- & 121.14 \\
\globalroute{} & 171/194 & \best{0.6623} & \best{0.4458} & -- & -- & 0.2739 & 0.1683 & 5.6317 & -- & \best{118.79} \\
\bottomrule
\end{tabular}
\end{table}

\section{Reproducibility Scope}
\label{sec:reproducibility-scope}

Table~\ref{tab:reproducibility-scope} separates the protocol documented here
from local integrity records and remaining release requirements. Local
manifests are not a public, immutable artifact.

\begin{table}[htbp]
\centering
\small
\caption{Recorded protocol and remaining reproducibility gaps.}
\label{tab:reproducibility-scope}
\begin{tabular}{p{0.28\columnwidth}p{0.64\columnwidth}}
\toprule
Item & Information available \\
\midrule
Method & Attention rule, fixed-logit mass relation, SCRFD-to-packed-VAE mapping, scopes, and default strength \\
Image backbones & Qwen-Image-Edit-2511 and FLUX.2-klein-base-9B; 40 steps, CFG 4, $1024^2$, bfloat16 \\
Randomness & Three generation seeds per backbone on the two-person split; other studies use the seeds specified in their protocols \\
Evaluation & Metric-specific valid sets, IQR-filtered aggregates versus untrimmed paired effects, and bootstrap settings \\
Video extension & Ten single-person MiniMax-H3 FL2VA inputs, two-pass tracking, seed 42, 124 frames at 24 fps; protocol in Appendix~\ref{sec:h3-extension} \\
Integrity records & Local ledgers retain canonical run IDs and SHA-256 hashes of core code and results; they are not a public release \\
Runtime & Five-sample H100 image measurements; no controlled peak-memory study \\
Remaining artifacts & A public code snapshot, complete upstream checkpoint revisions or weight hashes, and a redistributable benchmark manifest are not yet available \\
\bottomrule
\end{tabular}
\end{table}

We plan to release the implementation, evaluation scripts,
experiment configurations, and artifact manifests, with pinned code and model
revisions. Source-image redistribution remains subject to dataset licenses.
The present results should not be read as already accompanied by that release.

\subsection{Numerical Copy-Paste Implementation}
\label{sec:copygeo-implementation}

For each face encoder $\phi$, the evaluator uses $\varepsilon=10^{-6}$ and
\begin{equation}
 \widehat\phi_\varepsilon(a)=
 \frac{\phi(a)}{\lVert\phi(a)\rVert_2+\varepsilon},\qquad
 \theta_\varepsilon(a,b)=\arccos\!\left(
 \operatorname{clip}_{[-1,1]}\!\left[
 \widehat\phi_\varepsilon(a)^\top\widehat\phi_\varepsilon(b)\right]\right).
\end{equation}
The normalized dot product is clipped before $\arccos$.
Equation~\ref{eq:copygeo} returns zero when
$\theta_\varepsilon(t,r)<\varepsilon$ and otherwise divides by the computed
$\theta_\varepsilon(t,r)$; this branch is not a
$\max(\theta_\varepsilon(t,r),\varepsilon)$ denominator. ArcFace, FaceNet,
and AdaFace use the same numerical routine.

\section{Paired Statistical Analysis}
\label{sec:paired-stats}

For the 40-step Qwen baseline versus \faceroutef{} with all-target queries (\globalroute{}) at $\alpha=1.5$, we intersected successful
IDs before computing the untrimmed per-sample average of ArcFace, FaceNet, and
AdaFace. Table~\ref{tab:paired} reports paired mean changes, percentile 95\% bootstrap
intervals (10,000 replicates), and two-sided Monte Carlo sign-flip tests
(100,000 replicates; seed 20260818). Metric-level $n$ can be below the common
ID count when the evaluator did not emit that metric for a sample. These values
are intentionally distinct from the main table's method-wise evaluator
aggregate so that every paired comparison uses exactly the same successful IDs.
For p2, the baseline is the 194-example 40-step Qwen alpha-sweep matrix baseline,
not the older 178-example artifact retained for qualitative comparisons.

\begin{table}[ht]
\centering
\caption{Common-ID paired results for the 40-step Qwen base configuration
with \faceroutef{}, all-target queries (\globalroute{}), and $\alpha=1.5$
versus the unrouted baseline. P3 uses the historical 31-ID cohort. Positive
$\Delta\copygeo$ is a cost. CIs are paired bootstrap 95\%
intervals; $p$ is two-sided sign-flip.}
\label{tab:paired}
\small
\setlength{\tabcolsep}{4pt}
\begin{tabular}{lcccc}
\toprule
Split & Metric & $n$ & $\Delta$ [95\% CI] & $p$ \\
\midrule
p2 & $\Delta\simref$ & 194 & $+0.0451$ [$+0.0384,+0.0521$] & $\leq10^{-5}$ \\
p2 & $\Delta\simgt$ & 194 & $+0.0262$ [$+0.0212,+0.0313$] & $\leq10^{-5}$ \\
p2 & $\Delta\copygeo$ & 187 & $+0.0263$ [$+0.0203,+0.0325$] & $\leq10^{-5}$ \\
\midrule
p3 & $\Delta\simref$ & 31 & $+0.0605$ [$+0.0424,+0.0807$] & $\leq10^{-5}$ \\
p3 & $\Delta\simgt$ & 31 & $+0.0277$ [$+0.0177,+0.0390$] & $\leq10^{-5}$ \\
p3 & $\Delta\copygeo$ & 20 & $+0.0465$ [$+0.0315,+0.0628$] & $4.0\!\times\!10^{-5}$ \\
\bottomrule
\end{tabular}
\end{table}

\subsection{Qwen Three-Seed Two-Person Replication}

The three-seed study uses the full 194-ID p2 split for both methods at every
seed. The generation-seed mapping is S0 = 1091359629774735,
S1 = 123456789, and S2 = 987654321, shared by the two methods within each
seed. S0 uses the same alpha-sweep matrix baseline and $\alpha=1.5$ run as
Table~\ref{tab:main}; it does not use the older 178-valid qualitative artifact.
S1 and S2 use the final seed-fixed runs. For all seeds we recompute exact-common-
ID statistics with 10,000 bootstrap replicates and 100,000 sign flips using
analysis seed 20260818, independently of the generation seeds. The
three-encoder CP results use the same 177-ID
intersection on which CP is available for both methods at all three seeds.
Table~\ref{tab:three-seed} reports the three-encoder
means; Table~\ref{tab:three-seed-arcface} gives the ArcFace-only check.

\begin{table}[ht]
\centering
\caption{Three-seed replication on the two-person split. Deltas are
\faceroutef{} at $\alpha=1.5$ minus the seed-matched baseline; brackets are
paired-bootstrap 95\% CIs. Identity uses 194 pairs per seed; CP uses the same
177-ID intersection across all six arms. Both identity and CP average
ArcFace, FaceNet, and AdaFace; positive $\Delta\copygeo$ is a cost.
All per-seed sign-flip $p\leq10^{-5}$.}
\label{tab:three-seed}
\small
\setlength{\tabcolsep}{4pt}
\renewcommand{\arraystretch}{1.15}
\begin{tabular}{lccc}
\toprule
Seed & $\Delta\simref$ & $\Delta\simgt$ & $\Delta\copygeo$ \\
\midrule
S0 & \shortstack{$+0.0451$\\\small $[+0.0384,+0.0521]$} & \shortstack{$+0.0262$\\\small $[+0.0212,+0.0313]$} & \shortstack{$+0.0271$\\\small $[+0.0212,+0.0333]$} \\
\addlinespace[2pt]
S1 & \shortstack{$+0.0405$\\\small $[+0.0340,+0.0472]$} & \shortstack{$+0.0207$\\\small $[+0.0155,+0.0259]$} & \shortstack{$+0.0265$\\\small $[+0.0207,+0.0322]$} \\
\addlinespace[2pt]
S2 & \shortstack{$+0.0435$\\\small $[+0.0372,+0.0503]$} & \shortstack{$+0.0203$\\\small $[+0.0155,+0.0250]$} & \shortstack{$+0.0346$\\\small $[+0.0276,+0.0418]$} \\
\addlinespace[2pt]
\midrule
Mean$\pm$SD & $+0.0431\pm0.0023$ & $+0.0224\pm0.0033$ & $+0.0294\pm0.0045$ \\
\bottomrule
\end{tabular}
\end{table}

\begin{table}[ht]
\centering
\caption{ArcFace-only three-seed p2 replication. Deltas are \faceroutef{} minus
the seed-matched baseline; positive $\Delta\copygeo$ is a cost.}
\label{tab:three-seed-arcface}
\small
\setlength{\tabcolsep}{3pt}
\begin{tabular}{lcccc}
\toprule
Seed & $n_{\rm id}/n_{\rm CP}$ & $\Delta\simref$ [95\% CI] & $\Delta\simgt$ [95\% CI] & $\Delta\copygeo$ [95\% CI] \\
\midrule
S0 & 194/180 & \shortstack{$+0.0576$\\$[+0.0500,+0.0653]$} & \shortstack{$+0.0395$\\$[+0.0334,+0.0459]$} & \shortstack{$+0.0319$\\$[+0.0251,+0.0387]$} \\
\addlinespace[2pt]
S1 & 194/183 & \shortstack{$+0.0523$\\$[+0.0444,+0.0601]$} & \shortstack{$+0.0332$\\$[+0.0272,+0.0391]$} & \shortstack{$+0.0298$\\$[+0.0233,+0.0364]$} \\
\addlinespace[2pt]
S2 & 194/174 & \shortstack{$+0.0602$\\$[+0.0528,+0.0681]$} & \shortstack{$+0.0354$\\$[+0.0301,+0.0408]$} & \shortstack{$+0.0422$\\$[+0.0350,+0.0495]$} \\
\addlinespace[2pt]
\midrule
Mean$\pm$SD & -- & $+0.0567\pm0.0040$ & $+0.0360\pm0.0032$ & $+0.0346\pm0.0066$ \\
\bottomrule
\end{tabular}
\end{table}

Table~\ref{tab:three-seed-quality} lists the corresponding per-seed quality
metrics, which are descriptive and are not pooled into a paired test.

\begin{table}[ht]
\centering
\caption{Descriptive p2 quality metrics for the three seed-matched runs.
These method-wise values are not pooled into an inferential test.}
\label{tab:three-seed-quality}
\begin{tabular}{llcccc}
\toprule
Seed & Method & Aes. $\uparrowm$ & CLIP-I $\uparrowm$ & CLIP-T $\uparrowm$ & FID $\downarrowm$ \\
\midrule
S0 & Baseline & 5.5301 & 0.7766 & 0.3310 & 115.18 \\
S0 & \faceroutef{} & 5.5003 & 0.7768 & 0.3318 & 114.92 \\
S1 & Baseline & 5.5495 & 0.7772 & 0.3298 & 116.44 \\
S1 & \faceroutef{} & 5.5067 & 0.7793 & 0.3291 & 115.74 \\
S2 & Baseline & 5.5074 & 0.7779 & 0.3294 & 116.87 \\
S2 & \faceroutef{} & 5.4990 & 0.7810 & 0.3296 & 115.07 \\
\bottomrule
\end{tabular}
\end{table}

\subsection{FLUX Three-Seed Two-Person Replication}
\label{sec:flux-three-seed}

We repeat the two-person comparison with FLUX.2-klein-base-9B at generation
seeds 42, 123, and 2026, using 40 steps, CFG 4, $1024^2$ outputs, and
$\alpha=1.5$. Each arm generates all 194 inputs. For each seed, paired
identity effects average the three face encoders on the same 194 IDs; 10,000
paired-bootstrap resamples quantify sample-level uncertainty. The bootstrap
analysis uses base RNG seeds 20260919, 20261000, and 20261100, respectively,
with deterministic per-metric offsets; these are distinct from generation
seeds. Across-seed
mean and sample SD summarize three effects, not 582 independent examples.

\begin{table}[htbp]
\centering
\small
\setlength{\tabcolsep}{4pt}
\caption{FLUX seed-matched effects, routed minus baseline. Brackets are
paired-bootstrap 95\% intervals. Identity uses 194 examples per seed;
CP here is ArcFace-only and uses seed-specific valid intersections.}
\label{tab:flux-three-seed}
\begin{tabular}{lcccc}
\toprule
Seed & $n_{\rm CP}$ & $\Delta\simref$ & $\Delta\simgt$ & $\Delta\mathrm{CP}_{\rm Arc}$ \\
\midrule
42 & 176 & \shortstack{$+0.0393$\\$[0.0338,0.0448]$} & \shortstack{$+0.0218$\\$[0.0174,0.0264]$} & \shortstack{$+0.0297$\\$[0.0250,0.0344]$} \\
\addlinespace[3pt]
123 & 175 & \shortstack{$+0.0414$\\$[0.0360,0.0475]$} & \shortstack{$+0.0241$\\$[0.0200,0.0283]$} & \shortstack{$+0.0344$\\$[0.0285,0.0405]$} \\
\addlinespace[3pt]
2026 & 174 & \shortstack{$+0.0417$\\$[0.0362,0.0475]$} & \shortstack{$+0.0264$\\$[0.0223,0.0306]$} & \shortstack{$+0.0295$\\$[0.0239,0.0352]$} \\
\midrule
Mean$\pm$SD & -- & $+0.0408\pm0.0014$ & $+0.0241\pm0.0023$ & $+0.0312\pm0.0028$ \\
\bottomrule
\end{tabular}
\end{table}

Table~\ref{tab:flux-three-seed} and Table~\ref{tab:flux-three-seed-quality} report per-seed effects. Both identity measures improve at every seed, with all six intervals above
zero. Their across-seed baseline and routed means are $0.4344\to0.4752$
for reference similarity and $0.3497\to0.3738$ for ground-truth similarity.
These untrimmed paired results differ from method-wise IQR-filtered
aggregates. ArcFace CP also increases at every seed ($0.1423\to0.1735$
on average). Its denominator and encoder differ from the Qwen 177-ID,
three-encoder CP study and the main aggregate table; neither CP levels nor
effect magnitudes are directly comparable across these protocols.

\begin{table}[htbp]
\centering
\small
\caption{FLUX three-seed quality effects. Mean$\pm$SD summarizes the three
seed-matched paired changes, not pooled per-image scores.}
\label{tab:flux-three-seed-quality}
\begin{tabular}{lrrrr}
\toprule
Metric & Seed 42 & Seed 123 & Seed 2026 & Mean$\pm$SD \\
\midrule
Aesthetic & $-0.0151$ & $-0.0112$ & $-0.0048$ & $-0.0104\pm0.0052$ \\
CLIP-I & $+0.0025$ & $+0.0040$ & $+0.0019$ & $+0.0028\pm0.0011$ \\
CLIP-T & $-0.0001$ & $-0.0007$ & $+0.0001$ & $-0.0003\pm0.0004$ \\
\bottomrule
\end{tabular}
\end{table}

Each per-seed Aesthetic interval spans zero; this does not establish
non-inferiority or absence of quality cost. The replication supports the
identity-gain direction across seeds for the tested two-person FLUX protocol.
It does not supply multi-seed evidence for the smaller splits, XVerseBench,
or video extension.

\section{Position-Binding Scope and GT-Relative Identity Order}
\label{sec:position-binding-audit}

The position-partitioned control in Sec.~\ref{sec:position-control} is a
diagnostic for query scope, not a position-aware evaluation, and the primary
evaluator uses optimal matching and therefore measures unordered identity-set
retention. Because routing raises attention to all reference-face keys at once,
a natural concern is whether identity gains also change spatial assignment.
We measure correspondence with the ground-truth (GT) identity order. This is
not a direct test of instruction-conditioned binding: a prompt can permit
compositions other than the GT layout.

\paragraph{Protocol.} For each benchmark example we detect faces in the
generated image and in the ground-truth image with InsightFace
(\texttt{buffalo\_l}, detection threshold $0.45$, $1.5\times$ padded canvas),
assign detections to references by maximum-cosine Hungarian matching, and order
the assigned identities left to right by bounding-box centre. An example counts
as an \emph{order disagreement} when the generated left-to-right identity order differs from
the ground-truth order. Examples are scored only when both images resolve every
reference exactly once, which makes the comparison paired by construction. We
report the McNemar contingency table and a paired bootstrap interval over
$10{,}000$ resamples (seed $20260918$).

\paragraph{Result.} On Qwen-Image-Edit-2511 two-person inputs, all $194$ examples are
eligible under both arms. The baseline disagrees with GT order in $69$ examples ($35.6\%$) and
\globalroute{} at $\alpha=1.5$ in $68$ ($35.1\%$); the discordant cells are
small and nearly symmetric ($4$ baseline-only, $3$ routed-only, $65$ both,
$122$ neither), giving a paired change of $-0.0052$ with a $95\%$ interval of
$[-0.0309,+0.0206]$. On three-/four-person inputs, $26$ of $33$ examples are eligible; the baseline
disagrees in $21/26$ ($80.8\%$) and routing in $18/26$ ($69.2\%$), a paired change
of $-0.1154$ with interval $[-0.2692,0.0000]$, which touches zero and is
therefore unresolved. All three discordant examples on this split have
agreement only under routing.

\paragraph{Interpretation.} The two-person disagreement-rate change is unresolved:
the interval permits either a reduction of 3.09 percentage points or an
increase of 2.06 points. The smaller split also does not resolve a change.
All 194 two-person examples satisfy the audit's face-count and assignment
criteria under both arms, but this eligibility does not establish correct
identity-to-position binding. The results show that improved identity-set
retention can coexist with different GT-relative arrangements. When the
prompt does not specify the GT order, these are not necessarily generation
errors. The results neither establish non-inferiority in order disagreement
nor show that routing solves position binding; that claim would require
explicit identity-to-position instructions and a corresponding evaluator.

\section{Controlled Inference Throughput}
\label{sec:efficiency}

We measure denoising-loop throughput for the 40-step Qwen base configuration
on one H100 80GB GPU using p2 inputs with two references, $1024\times1024$
outputs, batch size one, 40 steps,
true CFG 4, and the fixed seed used elsewhere. The three variants process the
same six examples sequentially on the same device. We exclude the first example
of each variant as warm-up; for FlexAttention this also excludes its first-use
\texttt{torch.compile} cost. Each reported denoising step includes the two
transformer forward passes required by true CFG. Timing covers the denoising
loop only and excludes model loading, reference preprocessing, and VAE decoding.

\begin{table}[t]
\centering
\caption{Controlled true-CFG inference throughput. A denoising step/s includes
two transformer forwards. Values average five matched post-warm-up examples.}
\label{tab:efficiency}
\begin{tabular}{lccc}
\toprule
Method & Seconds/image $\downarrowm$ & Steps/s $\uparrowm$ & Rel. throughput $\uparrowm$ \\
\midrule
Baseline & 65.2 & 0.614 & 100.0\% \\
\globalroute{} $\alpha=1.5$ (dense) & 120.2 & 0.333 & 54.2\% \\
\globalroute{} $\alpha=1.5$ + FlexAttention & 76.8 & 0.521 & 84.9\% \\
\bottomrule
\end{tabular}
\end{table}

\begin{figure}[t]
\centering
\includegraphics[width=0.98\textwidth]{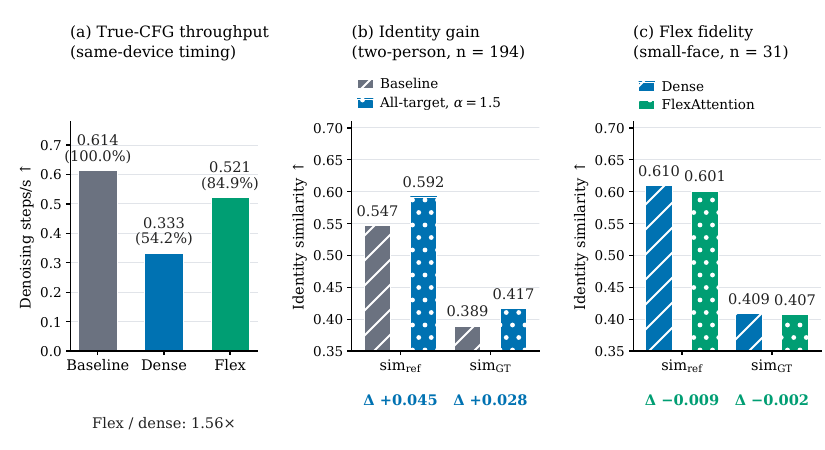}
\caption{Runtime and identity comparison. (a) Controlled p2 true-CFG timing on
one H100; percentages are throughput relative to baseline, and one denoising
step includes two transformer forwards. (b) Identity improvement of dense
\globalroute{} at $\alpha=1.5$ over baseline on the complete p2 evaluation
($n=194$). (c) Dense-versus-FlexAttention fidelity on the separate matched
31-example \texttt{smallface\_flux} manifest. Panels (b) and (c) use different
manifests and isolate different comparisons; their absolute SIM values should
not be interpreted as a three-method same-set ranking.}
\label{fig:efficiency-identity}
\end{figure}

Dense routing is not negligible in this implementation: it retains 54.2\% of
baseline throughput. FlexAttention is $1.56\times$ faster than dense routing
and recovers throughput to 84.9\% of baseline, while remaining 15.1\% slower
than the unmodified model. This is a single-device runtime measurement rather
than a general efficiency claim; peak memory is not measured.
Figure~\ref{fig:efficiency-identity} shows the timing and identity panels.

\section{FlexAttention Fidelity Check}
\label{sec:flex-fidelity}

We also test whether a block-sparse FlexAttention implementation changes the
behavior of the final routing configuration. This is an implementation
comparison, rather than an ablation of the routing method: both rows use the
40-step Qwen base configuration, all-target face-key routing with
$\alpha=1.5$, no reference isolation, and the same fixed generator seed. We
evaluate the complete 31-example converted small-face manifest (whose artifact directory is named
\texttt{smallface\_flux}).
Table~\ref{tab:flex-fidelity} shows that FlexAttention
is close to, but not exactly interchangeable with, the dense implementation.
The average reference-identity score decreases by $0.0092$, while the other
aggregate differences are also small. Because iterative denoising can amplify
small attention-level numerical differences, we do not describe the sparse
implementation as output-identical or lossless. Together with the controlled
timing result in Table~\ref{tab:efficiency}, these results support treating
FlexAttention as a measured acceleration implementation: it is $1.56\times$
faster than dense routing in that protocol, with a modest fidelity trade-off
that should be revalidated when changing the inference stack.

\begin{table}[t]
\centering
\caption{Dense versus FlexAttention implementation check for the final
all-target face-key routing configuration evaluated with the 40-step Qwen base
configuration on the 31-example converted small-face manifest. Both implementations use the same seed and
inference settings. This table is descriptive: it reports one paired
generation per example, not a multi-seed significance test.}
\label{tab:flex-fidelity}
\small
\setlength{\tabcolsep}{4pt}
\begin{tabular}{lcccc}
\toprule
Implementation & $\simref$ $\uparrowm$ & $\simgt$ $\uparrowm$ & $\copygeo$ $\downarrowm$ & Aes. $\uparrowm$ \\
\midrule
Dense attention & 0.6099 & 0.4088 & 0.2279 & 5.2177 \\
FlexAttention & 0.6007 & 0.4070 & 0.2333 & 5.2016 \\
\bottomrule
\end{tabular}
\end{table}

\section{Qualitative Results and Failure Cases}

\begin{figure}[t]
\centering
\includegraphics[width=0.98\textwidth]{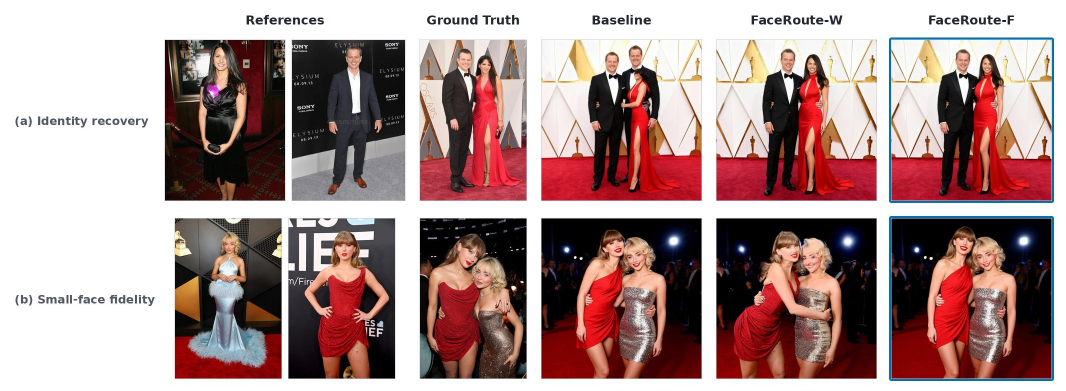}
\caption{Selected qualitative comparisons from the 49-example Qwen small-face
stress test using identical seeds and the 40-step setting. Each row shows the
two identity references, ground truth, baseline, \faceroutew{} at
$\alpha=1.5$, and \faceroutef{} (all-target queries) at $\alpha=1.5$. Blue outlines
mark the \faceroutef{} outputs discussed in the text. The examples are selected
for visual inspection only; quantitative scope comparisons use all
49 examples (Figure~\ref{fig:smallface-vs-p2}).}
\label{fig:qualitative-smallface}
\end{figure}

The two-person qualitative comparison is presented in Figure~\ref{fig:qualitative}.
Figure~\ref{fig:qualitative-smallface} shows selected small-face examples.
These are illustrations,
not estimates of success or failure frequency. Quantitative examples of
worsened competing-identity similarity and face collapse are reported in
Appendix~\ref{sec:identity-blending-audit}; they demonstrate that individual
failures remain despite the aggregate identity gains.

\section{Supporting Tables and Figures from the Main Text}
\label{sec:body-extras}
\paragraph{Full FLUX metrics.}
Table~\ref{tab:flux-full} reports additional metrics for the FLUX.2 baseline
and \faceroutef{}. Its baseline and $\alpha=1.5$ rows are the FLUX.2 Base and
\faceroutef{}~$1.5$ runs of Table~\ref{tab:main}, with unchanged values and
evaluator aggregation; $\alpha=2.0$ is an additional strength not shown there.
The two panels separate identity diagnostics from global-quality proxies for
readability.

\begin{table}[t]
\centering
\caption{Full FLUX.2 results for the unrouted baseline and \faceroutef{}. The
baseline and $\alpha=1.5$ rows are the FLUX.2 Base and \faceroutef{}~$1.5$ rows
of Table~\ref{tab:main}; $\alpha=2.0$ is an additional strength. Each row uses the same
40-step, CFG-4, seed-42 protocol, with 194 two-person and 33 three-/four-person
records. Identity scores pool three encoders before metric-wise IQR
filtering; Arc-ref and Arc-GT use ArcFace alone. The missing two-person
$\simmis$ summary at $\alpha=1.5$ is not imputed. Here $\simmis$ measures
non-matched reference similarity, not the GT-based Bld in Table~\ref{tab:main}.
Values are descriptive method-wise aggregates.}
\label{tab:flux-full}
\small
\setlength{\tabcolsep}{4pt}
\textbf{(a) Identity diagnostics}\par\smallskip
\begin{tabular}{llcccccc}
\toprule
Split & $\alpha$ & $n_{\rm proc}$ & $\simref$ & $\simgt$ & Arc-ref & Arc-GT & $\simmis$ \\
\midrule
2-person & 1 (baseline) & 194 & 0.4388 & 0.3465 & 0.4321 & 0.3062 & 0.0739 \\
 & 1.5 & 194 & 0.4789 & 0.3684 & 0.4891 & 0.3433 & -- \\
 & 2.0 & 194 & 0.5069 & 0.3867 & 0.5267 & 0.3670 & 0.0750 \\
\midrule
3--4-person & 1 (baseline) & 33 & 0.3626 & 0.3044 & 0.2847 & 0.2045 & 0.0220 \\
 & 1.5 & 33 & 0.4215 & 0.3391 & 0.3608 & 0.2561 & 0.0227 \\
 & 2.0 & 33 & 0.4552 & 0.3580 & 0.4081 & 0.2824 & 0.0328 \\
\bottomrule
\end{tabular}

\medskip
\textbf{(b) Reference preference and global quality}\par\smallskip
\begin{tabular}{llccccc}
\toprule
Split & $\alpha$ & $\copygeo$ & Aesthetic & CLIP-I & CLIP-T & FID \\
\midrule
2-person & 1 (baseline) & 0.1044 & 5.8342 & 0.7527 & 0.3365 & 118.35 \\
 & 1.5 & 0.1204 & 5.8098 & 0.7553 & 0.3359 & 117.73 \\
 & 2.0 & 0.1398 & 5.8137 & 0.7584 & 0.3353 & 118.16 \\
\midrule
3--4-person & 1 (baseline) & 0.0759 & 6.4927 & 0.7128 & 0.3388 & 195.34 \\
 & 1.5 & 0.1014 & 6.4741 & 0.7157 & 0.3402 & 195.44 \\
 & 2.0 & 0.1093 & 6.4094 & 0.7208 & 0.3378 & 191.97 \\
\bottomrule
\end{tabular}
\end{table}

\paragraph{Four-step LoRA configuration.}
As a supplementary transfer experiment, we evaluate \backbone{} with its
few-step LoRA scheduler branch using four denoising steps, true CFG 1,
$1024\times1024$ resolution, and one fixed seed per comparison. These results
are reported separately because their absolute scores are not directly
comparable to those of the 40-step base configuration.

\begin{table}[t]
\centering
\caption{4-step LoRA results, reported separately from the 40-step stack. All
routed rows use \globalroute{} with no reference isolation. The p3 rows share
31 valid IDs. The p2 baseline is the traceable official DMDR-4 evaluation;
its CLIP-I/T values are backfilled on the same 171 successful IDs. The two p2
rows are descriptive and non-paired because their successful-ID sets have not
been intersected.}
\label{tab:fourstep}
\small
\setlength{\tabcolsep}{4pt}
\textbf{(a) Identity diagnostics}\par\smallskip
\begin{tabular}{lllcccc}
\toprule
Split & Method & Valid & $\simref$ \uparrowm & $\simgt$ \uparrowm & Arc-ref \uparrowm & Arc-GT \uparrowm \\
\midrule
p2 & Baseline & 171/194 & 0.5658 & 0.4022 & 0.5533 & 0.3799 \\
p2 & $\alpha=2.0$ & 171/194 & 0.6623 & 0.4458 & -- & -- \\
\midrule
p3 & Baseline & 31/33 & 0.6540 & 0.4294 & 0.5694 & 0.3674 \\
p3 & $\alpha=2.0$ & 31/33 & 0.7010 & 0.4529 & 0.6628 & 0.4063 \\
p3 & Layer $2\!\rightarrow\!1.5$ & 31/33 & 0.6860 & 0.4485 & 0.6231 & 0.3947 \\
\bottomrule
\end{tabular}

\medskip
\textbf{(b) Reference preference and global quality}\par\smallskip
\begin{tabular}{llcccccc}
\toprule
Split & Method & $\copygeo$ \downarrowm & $\simmis$ \downarrowm & Aes. \uparrowm & CLIP-I \uparrowm & CLIP-T \uparrowm & FID \downarrowm \\
\midrule
p2 & Baseline & 0.1936 & 0.2293 & 5.6495 & 0.7773 & 0.3254 & 122.24 \\
p2 & $\alpha=2.0$ & 0.2739 & 0.1683 & 5.6317 & 0.7846 & 0.3254 & 118.79 \\
\midrule
p3 & Baseline & 0.2644 & 0.1204 & 5.7323 & 0.7400 & 0.3170 & 194.72 \\
p3 & $\alpha=2.0$ & 0.3410 & 0.1141 & 5.6729 & 0.7420 & 0.3139 & 208.37 \\
p3 & Layer $2\!\rightarrow\!1.5$ & 0.3106 & 0.1126 & 5.6708 & 0.7365 & 0.3130 & 200.01 \\
\bottomrule
\end{tabular}
\end{table}

\begin{table}[t]
\centering
\caption{Retrospective cross-split alpha diagnostic for the 40-step Qwen base
configuration on the historical 31-ID p3 cohort, not the completed
33-record Table~\ref{tab:main} cohort. The criterion
was formulated after completing the sweep; this is a consistency check, not
held-out hyperparameter validation.}
\label{tab:alpha-selection}
\small
\setlength{\tabcolsep}{5pt}
\renewcommand{\arraystretch}{0.95}
\begin{tabular}{lcccc}
\toprule
Selection split & Chosen $\alpha$ & Test split & $\Delta\simref$ & $\Delta$ FID \\
\midrule
p2 & 1.5 & p3 & $+0.0824$ & $-2.05$ \\
\bottomrule
\end{tabular}
\end{table}

\begin{table}[t]
\centering
\caption{Constant-$\alpha$ sweep on \backbone{} with 40 steps. All rows use
\globalroute{} and no reference isolation. For each of p2 and p3, two panels report the same
complete evaluator metric set: three-backend identity means, ArcFace reference
and GT scores, \copygeo{}, non-match similarity, Aesthetic, CLIP-I, CLIP-T, and
FID. This archived sweep retains its original evaluated sets (31 p3 IDs);
completed Table~\ref{tab:main} rows are not substituted at selected strengths.
Bold marks the best method-wise aggregate in each panel; because p2 valid
sets differ across $\alpha$, it is not a paired ranking.}
\label{tab:alpha}
\small
\setlength{\tabcolsep}{4pt}
\textbf{(a) MultiID-Bench p2: identity diagnostics}\par\smallskip
\begin{tabular}{@{}ccccccc@{}}
\toprule
$\alpha$ & Valid & $\simref$ & $\simgt$ & Arc-ref & Arc-GT & $\simmis$ \\
\midrule
1.00 & 194/194 & 0.5466 & 0.3892 & 0.5257 & 0.3630 & 0.1427 \\
1.25 & 193/194 & 0.5741 & 0.4072 & 0.5645 & 0.3935 & 0.1389 \\
1.50 & 194/194 & 0.5916 & 0.4170 & 0.5881 & 0.4057 & 0.1406 \\
1.75 & 193/194 & 0.6094 & 0.4228 & 0.6065 & 0.4165 & 0.1394 \\
2.00 & 193/194 & 0.6207 & 0.4254 & 0.6234 & 0.4211 & 0.1390 \\
2.50 & 191/194 & \best{0.6352} & \best{0.4356} & \best{0.6448} & \best{0.4325} & \best{0.1354} \\
\bottomrule
\end{tabular}

\medskip
\textbf{(b) MultiID-Bench p2: reference preference and global quality}\par\smallskip
\begin{tabular}{@{}cccccc@{}}
\toprule
$\alpha$ & $\copygeo$ & Aes. & CLIP-I & CLIP-T & FID \\
\midrule
1.00 & \best{0.1848} & \best{5.5301} & 0.7766 & 0.3310 & 115.18 \\
1.25 & 0.2037 & 5.5113 & 0.7774 & 0.3306 & 117.10 \\
1.50 & 0.2129 & 5.5003 & 0.7768 & 0.3318 & 114.92 \\
1.75 & 0.2253 & 5.4931 & 0.7792 & 0.3318 & 116.54 \\
2.00 & 0.2379 & 5.5010 & 0.7771 & \best{0.3322} & 116.18 \\
2.50 & 0.2475 & 5.4806 & \best{0.7792} & 0.3298 & 116.37 \\
\bottomrule
\end{tabular}

\medskip
\textbf{(c) MultiID-Bench p3: identity diagnostics}\par\smallskip
\begin{tabular}{@{}ccccccc@{}}
\toprule
$\alpha$ & Valid & $\simref$ & $\simgt$ & Arc-ref & Arc-GT & $\simmis$ \\
\midrule
1.00 & 31/33 & 0.5353 & 0.3787 & 0.4635 & 0.3089 & 0.1079 \\
1.25 & 31/33 & 0.5950 & 0.3956 & 0.5484 & 0.3368 & 0.1016 \\
1.50 & 31/33 & 0.6177 & 0.4064 & 0.5499 & 0.3506 & 0.1021 \\
1.75 & 31/33 & 0.6269 & 0.4095 & 0.5751 & 0.3553 & 0.1070 \\
2.00 & 31/33 & 0.6345 & 0.4090 & 0.5876 & 0.3598 & 0.1067 \\
2.50 & 31/33 & \best{0.6640} & \best{0.4178} & \best{0.6204} & \best{0.3726} & \best{0.1014} \\
\bottomrule
\end{tabular}

\medskip
\textbf{(d) MultiID-Bench p3: reference preference and global quality}\par\smallskip
\begin{tabular}{@{}cccccc@{}}
\toprule
$\alpha$ & $\copygeo$ & Aes. & CLIP-I & CLIP-T & FID \\
\midrule
1.00 & \best{0.2046} & \best{5.5431} & 0.7649 & \best{0.3191} & 186.92 \\
1.25 & 0.2347 & 5.4506 & 0.7640 & 0.3167 & 185.33 \\
1.50 & 0.2497 & 5.4435 & \best{0.7692} & 0.3159 & 184.87 \\
1.75 & 0.2643 & 5.4828 & 0.7657 & 0.3181 & 185.91 \\
2.00 & 0.2761 & 5.3730 & 0.7613 & 0.3163 & 187.39 \\
2.50 & 0.3133 & 5.4177 & 0.7671 & 0.3147 & 194.85 \\
\bottomrule
\end{tabular}
\end{table}

\begin{figure}[t]
\centering
\includegraphics[width=0.94\textwidth]{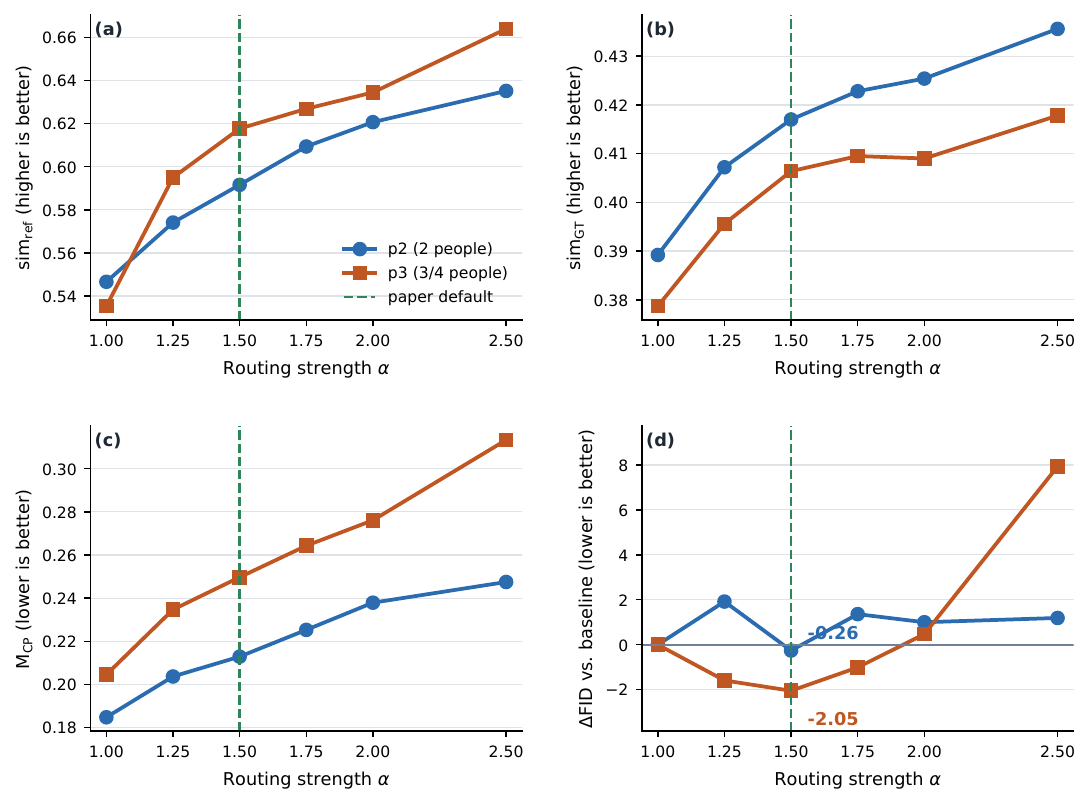}
\caption{Constant-strength sweep on the 40-step \backbone{} stack.
$\simref$ and $\simgt$ generally rise with $\alpha$, while CP reference
preference also increases. FID is plotted as a signed change from each split's
baseline; differences are interpreted within each split. The dashed line
marks the paper default $\alpha=1.5$.}
\label{fig:alpha-sweep}
\end{figure}

\begin{figure}[t]
\centering
\includegraphics[width=0.94\textwidth]{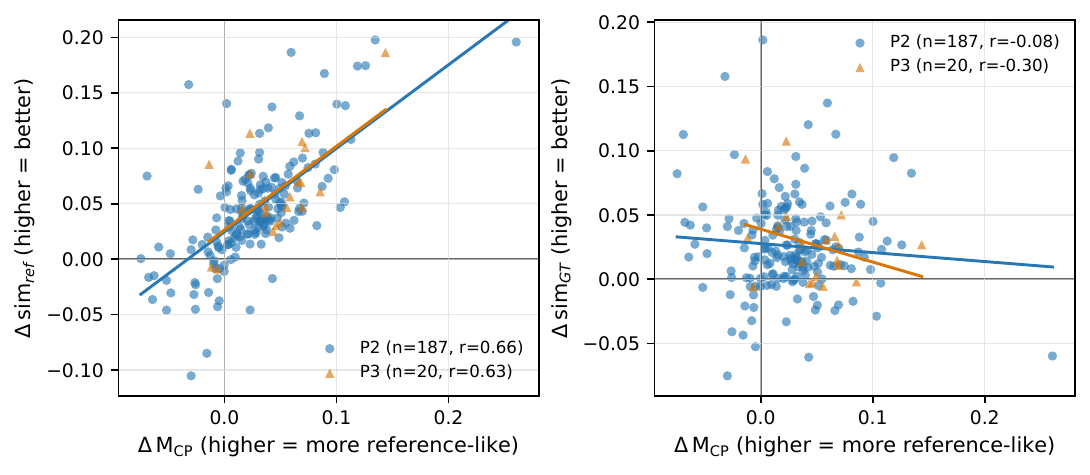}
\caption{Paired per-sample changes for \globalroute{} at $\alpha=1.5$
relative to the same-split unrouted 40-step Qwen baseline. Lines are ordinary
least-squares fits and $r$
is Pearson correlation. Reference similarity and $\copygeo$ rise together
(left), while the ground-truth identity gain is not positively proportional to
the reference-preference increase (right). Because $\copygeo$ is constructed from overlapping
face-embedding angles (Eq.~\ref{eq:copygeo}), this plot characterizes the
observed trade-off and does not establish causality.}
\label{fig:identity-copy-scatter}
\end{figure}

\begin{table}[t]
\centering
\caption{Small-face stress test on \backbone{} at 40 steps using our local,
non-official two-person benchmark, not MultiID-Bench p3. Every row uses the same
aligned 31-example source manifest, prompts, and fixed seed. Source IDs
\texttt{0021}, \texttt{0030}, and prompt-invalid \texttt{0032} are excluded.
This is the aligned cross-backbone subset; the main-text Qwen analysis uses
the larger 49-example cohort (Figure~\ref{fig:smallface-vs-p2}).
Identity scores pool available encoder values without IQR filtering.
\emph{Face keys} is \faceroutef{}: only
face-local reference keys receive an increased prior from all target queries.
\emph{Whole-ref keys} is \faceroutew{} and biases all keys in each natural full reference. Crop rows
replace the model input with resized face crops. Bold marks the better of the
two routing scopes on natural full references; arrows indicate metric direction.}
\label{tab:smallface}
\small
\setlength{\tabcolsep}{4pt}
\textbf{(a) Identity diagnostics}\par\smallskip
\begin{tabular}{@{}lccccc@{}}
\toprule
Reference input / biased keys & Valid & $\simref$ \uparrowm & $\simgt$ \uparrowm & Arc-ref \uparrowm & Arc-GT \uparrowm \\
\midrule
Full / none (baseline) & 31 & 0.5453 & 0.3825 & 0.4598 & 0.2837 \\
Full / face keys (\faceroutef{}) & 31 & \best{0.6099} & \best{0.4088} & \best{0.5331} & 0.3164 \\
Full / whole-ref keys & 31 & 0.6016 & 0.4053 & 0.5266 & \best{0.3214} \\
Crop / none & 31 & 0.2077 & 0.1958 & 0.1132 & 0.0997 \\
Crop / all crop keys & 31 & 0.2545 & 0.2197 & 0.1719 & 0.1267 \\
\bottomrule
\end{tabular}

\medskip
\textbf{(b) Reference preference and global quality}\par\smallskip
\begin{tabular}{@{}lcccc@{}}
\toprule
Reference input / biased keys & $\copygeo$ \downarrowm & Aes. \uparrowm & CLIP-I \uparrowm & CLIP-T \uparrowm \\
\midrule
Full / none (baseline) & 0.1875 & 5.2621 & 0.7945 & 0.3368 \\
Full / face keys (\faceroutef{}) & \best{0.2279} & \best{5.2177} & 0.7948 & 0.3357 \\
Full / whole-ref keys & 0.2351 & 5.1764 & \best{0.7970} & \best{0.3363} \\
Crop / none & 0.0321 & 4.8337 & 0.7583 & 0.3302 \\
Crop / all crop keys & 0.0597 & 4.8231 & 0.7656 & 0.3285 \\
\bottomrule
\end{tabular}
\end{table}

\begin{table}[t]
\centering
\caption{Small-face stress test on \fluxbackbone{} using the same aligned
31-example source manifest as Table~\ref{tab:smallface}. All rows use the same
fixed seed and the same unfiltered aggregation as Table~\ref{tab:smallface}.
The full-reference rows retain all 31
examples; the crop baseline has 30 outputs after evaluator validity filtering.
Source IDs \texttt{0021}, \texttt{0030}, and prompt-invalid \texttt{0032} are
excluded. Bold compares only the two routing scopes on natural full references;
absolute scores are not compared across backbones.}
\label{tab:smallface-flux}
\small
\setlength{\tabcolsep}{4pt}
\begin{tabular}{@{}lccccccc@{}}
\toprule
Reference input / biased keys & Valid & $\simref$ \uparrowm & $\simgt$ \uparrowm & $\copygeo$ \downarrowm & Aes. \uparrowm & CLIP-I \uparrowm & CLIP-T \uparrowm \\
\midrule
Full / none (baseline) & 31 & 0.3000 & 0.2660 & 0.0283 & 5.8498 & 0.7585 & 0.3308 \\
Full / face keys (\faceroutef{}) & 31 & \best{0.3254} & \best{0.2794} & \best{0.0336} & \best{5.8417} & \best{0.7654} & 0.3295 \\
Full / whole-ref keys & 31 & 0.3208 & 0.2719 & 0.0397 & 5.7571 & 0.7630 & \best{0.3324} \\
Crop / none & 30 & 0.3017 & 0.2603 & 0.0494 & 5.5292 & 0.7600 & 0.3351 \\
\bottomrule
\end{tabular}
\end{table}

\begin{table}[t]
\centering
\caption{Matched key-scope control on official MultiID-Bench. \faceroutef{}
biases detected face keys, while \faceroutew{} biases every key in each natural
full reference; both use all target queries and \(\alpha=1.5\). Bold marks the
better aggregate within each scope pair and does not imply significance.
Both scopes use 194 p2 and 33 p3 inputs, with method-wise pooled,
IQR-filtered scores as in Table~\ref{tab:main}.
Paired confidence intervals are reported in
Appendix~\ref{sec:key-scope-paired}.}
\label{tab:official-key-scope}
\small
\setlength{\tabcolsep}{4pt}
\textbf{(a) Identity and reference preference}\par\smallskip
\begin{tabular}{@{}lllcccc@{}}
\toprule
Backbone & Split & Key scope & Valid & $\simref$ \uparrowm & $\simgt$ \uparrowm & $\copygeo$ \downarrowm \\
\midrule
\backbone{} & p2 & \faceroutef{} & 194/194 & 0.5916 & 0.4170 & \best{0.2129} \\
\backbone{} & p2 & \faceroutew{} & 194/194 & \best{0.6056} & \best{0.4214} & 0.2289 \\
\midrule
\backbone{} & p3 & \faceroutef{} & 33/33 & \best{0.6057} & \best{0.4049} & \best{0.2354} \\
\backbone{} & p3 & \faceroutew{} & 33/33 & 0.6051 & 0.4021 & 0.2550 \\
\midrule
\fluxbackbone{} & p2 & \faceroutef{} & 194/194 & 0.4789 & 0.3684 & \best{0.1204} \\
\fluxbackbone{} & p2 & \faceroutew{} & 194/194 & \best{0.4866} & \best{0.3766} & 0.1236 \\
\midrule
\fluxbackbone{} & p3 & \faceroutef{} & 33/33 & 0.4215 & \best{0.3391} & 0.1014 \\
\fluxbackbone{} & p3 & \faceroutew{} & 33/33 & \best{0.4247} & 0.3383 & \best{0.0981} \\
\bottomrule
\end{tabular}

\medskip
\textbf{(b) Global quality}\par\smallskip
\begin{tabular}{@{}lllcccc@{}}
\toprule
Backbone & Split & Key scope & Aes. \uparrowm & CLIP-I \uparrowm & CLIP-T \uparrowm & FID \downarrowm \\
\midrule
\backbone{} & p2 & \faceroutef{} & \best{5.5003} & 0.7768 & \best{0.3318} & 114.92 \\
\backbone{} & p2 & \faceroutew{} & 5.4815 & \best{0.7804} & 0.3288 & \best{114.40} \\
\midrule
\backbone{} & p3 & \faceroutef{} & 5.4366 & \best{0.7748} & 0.3180 & \best{183.74} \\
\backbone{} & p3 & \faceroutew{} & \best{5.4556} & 0.7560 & \best{0.3207} & 186.82 \\
\midrule
\fluxbackbone{} & p2 & \faceroutef{} & \best{5.8098} & 0.7553 & \best{0.3359} & \best{117.73} \\
\fluxbackbone{} & p2 & \faceroutew{} & 5.7901 & \best{0.7611} & 0.3358 & 118.95 \\
\midrule
\fluxbackbone{} & p3 & \faceroutef{} & \best{6.4741} & 0.7157 & 0.3402 & 195.44 \\
\fluxbackbone{} & p3 & \faceroutew{} & 6.4198 & \best{0.7186} & \best{0.3404} & \best{192.73} \\
\bottomrule
\end{tabular}
\end{table}

\begin{table}[t]
\centering
\caption{Reference-isolation ablation on official MultiID-Bench p3 with the
40-step \backbone{} base configuration, \globalroute{}, $\alpha=2$, and the
same 31 valid IDs.
\emph{None (routing on)} applies routing without reference--reference masking
and is not the baseline; \emph{Face-only} blocks only cross-reference face-token
interactions; \emph{Full} blocks all cross-reference token interactions.}
\label{tab:isolation}
\small
\setlength{\tabcolsep}{4pt}
\textbf{(a) Identity diagnostics}\par\smallskip
\begin{tabular}{@{}lccccc@{}}
\toprule
Isolation & $\simref$ & $\simgt$ & Arc-ref & Arc-GT & $\simmis$ \\
\midrule
None (routing on) & \best{0.6345} & \best{0.4090} & \best{0.5876} & \best{0.3598} & \best{0.1067} \\
Face-only & 0.5770 & 0.3902 & 0.5246 & 0.3242 & 0.1292 \\
Full & 0.5164 & 0.3557 & 0.4579 & 0.2912 & 0.1536 \\
\bottomrule
\end{tabular}

\medskip
\textbf{(b) Reference preference and global quality}\par\smallskip
\begin{tabular}{@{}lccccc@{}}
\toprule
Isolation & $\copygeo$ & Aes. & CLIP-I & CLIP-T & FID \\
\midrule
None (routing on) & 0.2761 & \best{5.3730} & \best{0.7613} & 0.3163 & \best{187.39} \\
Face-only & 0.2294 & 5.3417 & 0.7594 & 0.3143 & 191.28 \\
Full & \best{0.2006} & 5.3669 & 0.7534 & \best{0.3208} & 189.48 \\
\bottomrule
\end{tabular}
\end{table}

\begin{figure}[t]
\centering
\includegraphics[width=0.94\textwidth]{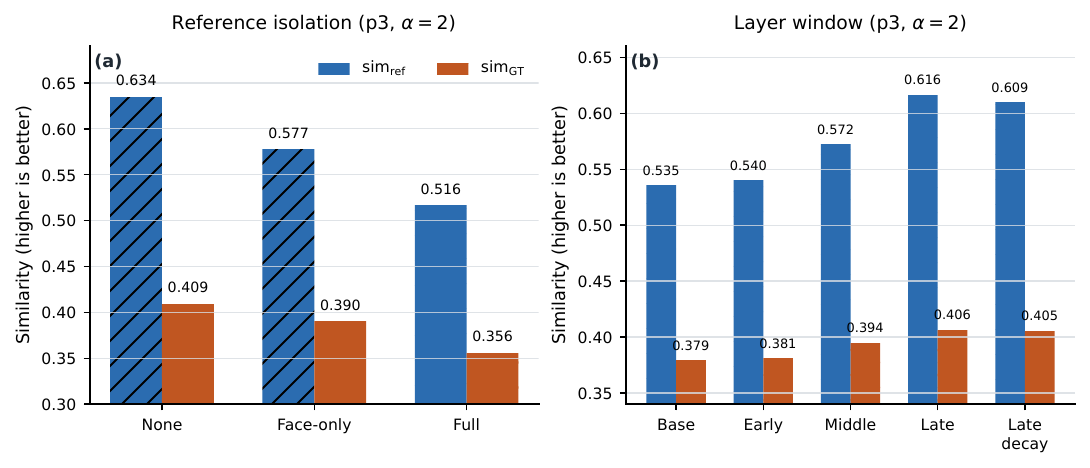}
\caption{Core routing ablations on the 40-step p3 setting. (a)\ Hard
reference isolation reduces both $\simref$ and $\simgt$ under all-target
routing. No isolation means routing remains active without a cross-reference
mask. (b)\ Identity retention strengthens when routing moves from early to
later transformer blocks; late decay preserves most of this gain.}
\label{fig:core-ablations}
\end{figure}

\paragraph{Scheduling ablation.} Table~\ref{tab:schedule} reports the layer
and step schedules referenced in Section~\ref{sec:ablations}, separating
identity diagnostics from quality metrics on both splits.

\begin{table}[t]
\centering
\caption{Scheduling ablation on \backbone{} with 40 steps. Constant and
single-axis rows start at $\alpha=2$; joint applies both a layer and a step
$2\rightarrow1$ decay multiplicatively. The four panels preserve all metrics while separating benchmark subsets
and metric groups.}
\label{tab:schedule}
\small
\setlength{\tabcolsep}{4pt}
\textbf{(a) Two-person subset: identity diagnostics}\par\smallskip
\begin{tabular}{@{}lccccc@{}}
\toprule
Schedule & $\simref$ \uparrowm & $\simgt$ \uparrowm & Arc-ref \uparrowm & Arc-GT \uparrowm & $\simmis$ \downarrowm \\
\midrule
Constant 2.0 & 0.6207 & 0.4254 & 0.6234 & 0.4211 & 0.1390 \\
Layer $2\rightarrow1.75$ & 0.6153 & 0.4253 & 0.6162 & 0.4184 & 0.1389 \\
Layer $2\rightarrow1.5$ & 0.6016 & 0.4195 & 0.5993 & 0.4082 & 0.1399 \\
Layer $2\rightarrow1.0$ & 0.5748 & 0.4053 & 0.5646 & 0.3880 & 0.1428 \\
Step $2\rightarrow1.0$ & 0.5824 & 0.4095 & 0.5723 & 0.3915 & 0.1405 \\
Joint layer$\times$step & 0.5502 & 0.3937 & -- & -- & -- \\
\bottomrule
\end{tabular}

\medskip
\textbf{(b) Two-person subset: reference preference and global quality}\par\smallskip
\begin{tabular}{@{}lccccc@{}}
\toprule
Schedule & $\copygeo$ \downarrowm & Aes. \uparrowm & CLIP-I \uparrowm & CLIP-T \uparrowm & FID \downarrowm \\
\midrule
Constant 2.0 & 0.2379 & 5.5010 & 0.7771 & 0.3322 & 116.18 \\
Layer $2\rightarrow1.75$ & 0.2330 & 5.4984 & 0.7804 & 0.3317 & 114.97 \\
Layer $2\rightarrow1.5$ & 0.2212 & 5.5010 & 0.7783 & 0.3315 & 115.45 \\
Layer $2\rightarrow1.0$ & 0.2046 & 5.5276 & 0.7823 & 0.3316 & 115.83 \\
Step $2\rightarrow1.0$ & 0.2078 & 5.5182 & 0.7786 & 0.3320 & 115.74 \\
Joint layer$\times$step & 0.1880 & -- & -- & -- & 115.43 \\
\bottomrule
\end{tabular}

\medskip
\textbf{(c) Three-/four-person subset: identity diagnostics}\par\smallskip
\begin{tabular}{@{}lccccc@{}}
\toprule
Schedule & $\simref$ \uparrowm & $\simgt$ \uparrowm & Arc-ref \uparrowm & Arc-GT \uparrowm & $\simmis$ \downarrowm \\
\midrule
Constant 2.0 & 0.6345 & 0.4090 & 0.5876 & 0.3598 & 0.1067 \\
Layer $2\rightarrow1.75$ & 0.6229 & 0.4087 & 0.5547 & 0.3586 & 0.1077 \\
Layer $2\rightarrow1.5$ & 0.6128 & 0.4033 & 0.5524 & 0.3474 & 0.1062 \\
Layer $2\rightarrow1.0$ & 0.5570 & 0.3881 & 0.4946 & 0.3234 & 0.0987 \\
Step $2\rightarrow1.0$ & 0.6047 & 0.4042 & 0.5538 & 0.3488 & 0.1041 \\
Joint layer$\times$step & 0.5436 & 0.3832 & -- & -- & -- \\
\bottomrule
\end{tabular}

\medskip
\textbf{(d) Three-/four-person subset: reference preference and global quality}\par\smallskip
\begin{tabular}{@{}lccccc@{}}
\toprule
Schedule & $\copygeo$ \downarrowm & Aes. \uparrowm & CLIP-I \uparrowm & CLIP-T \uparrowm & FID \downarrowm \\
\midrule
Constant 2.0 & 0.2761 & 5.3730 & 0.7613 & 0.3163 & 187.39 \\
Layer $2\rightarrow1.75$ & 0.2778 & 5.3589 & 0.7723 & 0.3164 & 186.13 \\
Layer $2\rightarrow1.5$ & 0.2757 & 5.4321 & 0.7696 & 0.3159 & 186.14 \\
Layer $2\rightarrow1.0$ & 0.2260 & 5.4667 & 0.7650 & 0.3193 & 184.94 \\
Step $2\rightarrow1.0$ & 0.2626 & 5.3962 & 0.7654 & 0.3182 & 184.86 \\
Joint layer$\times$step & 0.1938 & -- & -- & -- & 187.70 \\
\bottomrule
\end{tabular}
\end{table}

\section{Ablation Studies}
\label{sec:ablations-app}

\subsection{Routing Strength}

Figure~\ref{fig:alpha-sweep} and Table~\ref{tab:alpha} summarize the complete
constant-strength sweep. Identity similarity generally increases with $\alpha$
on both splits. $\copygeo$ rises at the same time, exposing a
retention--preference trade-off. The observed FID is non-monotonic; without FID uncertainty we use it
only as a descriptive warning, most notably for the larger p3 value at
$\alpha=2.5$, rather than as evidence that small differences rank image quality.

\subsection{Retrospective Split-Half Sensitivity of Routing Strength}
\label{sec:alpha-selection}

The default $\alpha=1.5$ was chosen after inspecting the complete sweep.
We therefore use split-half resampling to describe its within-benchmark
stability, not as independent validation. The selection rule chooses the
smallest swept $\alpha$ whose paired $\Delta\simref$ reaches $0.04$.
Both the rule and threshold are retrospective. We draw $1000$ random balanced
splits of benchmark examples (seed $20260918$), select on one half, and
measure the selected arm on the other. Scoring both fold orders gives $2000$
measurements, which reuse the same examples and are not independent trials.

On the two-person split ($n=191$ common examples), the rule selects
$\alpha=1.5$ in $93.9\%$ of folds and $\alpha=1.75$ in $6.1\%$.
The evaluation-half gains average $+0.0460$ in $\simref$ (SD $0.0052$,
minimum $+0.0335$) and $+0.0266$ in $\simgt$ (SD $0.0032$, minimum
$+0.0175$). Both gains are positive in every fold. Their proximity to the
full-split gains ($+0.0453$ and $+0.0263$) describes stability under this
resampling scheme; it does not rule out selection bias from inspecting the
benchmark before specifying the rule.

On the smaller three-/four-person split ($n=31$), selections vary more:
$\alpha=1.25$ accounts for $47.2\%$ of folds and $\alpha=1.5$ for $51.5\%$.
Evaluation-half gains average $+0.0510$ in $\simref$ and $+0.0227$ in
$\simgt$, again positive in every fold. Applying the two-person default also
gives an observed FID change of $-2.05$ on this split
(Table~\ref{tab:alpha-selection}), reported descriptively rather than used
for selection. These repeated measurements support the direction of the
within-benchmark effect, but do not identify a universally optimal strength
or replace validation on new data.

\subsection{Per-Sample Identity--Copy Coupling}
\label{sec:identity-copy-coupling}

Figure~\ref{fig:identity-copy-scatter} compares paired per-sample changes from
the same-split baseline to \globalroute{} with $\alpha=1.5$. On p2 ($n=187$ samples
with all three metrics available), $\Delta\simref$ is strongly associated with
$\Delta\copygeo$ (Pearson $r=0.662$), whereas $\Delta\simgt$ is nearly
uncorrelated with it ($r=-0.081$). The mean changes are $+0.0444$, $+0.0259$,
and $+0.0263$ for $\simref$, $\simgt$, and $\copygeo$, respectively. Thus, the
gain against the benchmark ground truth does not simply scale with increased
reference likeness, even though stronger reference similarity and the copy
metric are coupled. These are per-sample relations with CP.
Section~\ref{sec:matched-similarity} instead compares configuration means,
where $\simref$ and $\simgt$ rise together along the $\alpha$ sweep. The p3 subset shows the same positive
$\Delta\simref$--$\Delta\copygeo$ association ($r=0.631$), but its
$\Delta\simgt$ correlation ($r=-0.305$) is descriptive only because just 20
samples have every required metric. These correlations should not be read as
causal because Eq.~\ref{eq:copygeo} shares embedding quantities with both
identity measures.

\subsection{The 49-Example Small-Face Summary}
\label{sec:smallface-49-protocol}

The expanded Qwen stress test in Figure~\ref{fig:smallface-vs-p2} contains
49 examples with natural full references: the aligned 31-example set and
18 supplementary examples. Both routing scopes use all 49 examples.
The stress test follows the construction methodology of
MultiID-Bench~\citep{withanyone}.
For each method and metric, we pool the available ArcFace, FaceNet, and
AdaFace scores across all 49 examples, apply the evaluator's $1.5\times$IQR
filter once to the pooled values, and average the retained scores.
Each identity metric has 147 encoder scores before filtering.
For $\simref/\simgt$, \faceroutew{} retains 147/146 scores and
\faceroutef{} retains 145/146. Ordinary P2 values in the figure use
the same pooled, metric-wise IQR aggregation rule.
The 31-example cross-backbone controls in Tables~\ref{tab:smallface} and
\ref{tab:smallface-flux} retain their simple means of available encoder
scores without IQR filtering.

For \faceroutew{} and \faceroutef{}, respectively, the 49-example scores are
$0.6421304507/0.6507770095$ in $\simref$ and
$0.3996590532/0.4020397444$ in $\simgt$. Differences are computed before
display rounding. Face area is computed independently: each detector-valid
box area is divided by its VAE-aligned reference-canvas area, then averaged
over detected reference images. This yields $1.6276\%$ for 96 of 98
small-face references and $16.3481\%$ for 381 of 388 ordinary P2 references.
Undetected references are counted but excluded from the area mean. Box area
is not a measure of facial clarity or an exact packed-token fraction. The
cross-dataset comparison also varies content and is not a controlled
face-scale intervention.

\subsection{Reference-Background Transfer Audit}
\label{sec:background-transfer-audit}

We randomly sampled 80 eligible P2 IDs (sampling seed 20260924) with both
Qwen routing outputs and included the 31 P3 IDs in the aligned scope set.
Both outputs for each ID use the same sample prompt and full references;
\faceroutew{} and \faceroutef{} use $\alpha=1.5$. One rater viewed the
prompt, references, and an anonymized, randomized A/B pair, then chose which
output more visibly transferred reference-background elements not requested
by the prompt. People, clothing, and general image quality were excluded
from this judgment. All 111 pairs received one rating.

On P2, the counts were 9 for \faceroutew{} more transfer, 1 for
\faceroutef{} more transfer, 2 for both at similar levels, 3 for neither,
and 65 for no discernible direction. The corresponding P3 counts were
5, 1, 1, 0, and 24. Thus, 14 of the 16 directionally resolved pairs were
rated as showing more transfer under \faceroutew{}; the remaining 95 ratings
retain their separate categories (3 both, 3 neither, 89 undecidable).

\begin{figure}[t]
\centering
\includegraphics[width=\textwidth]{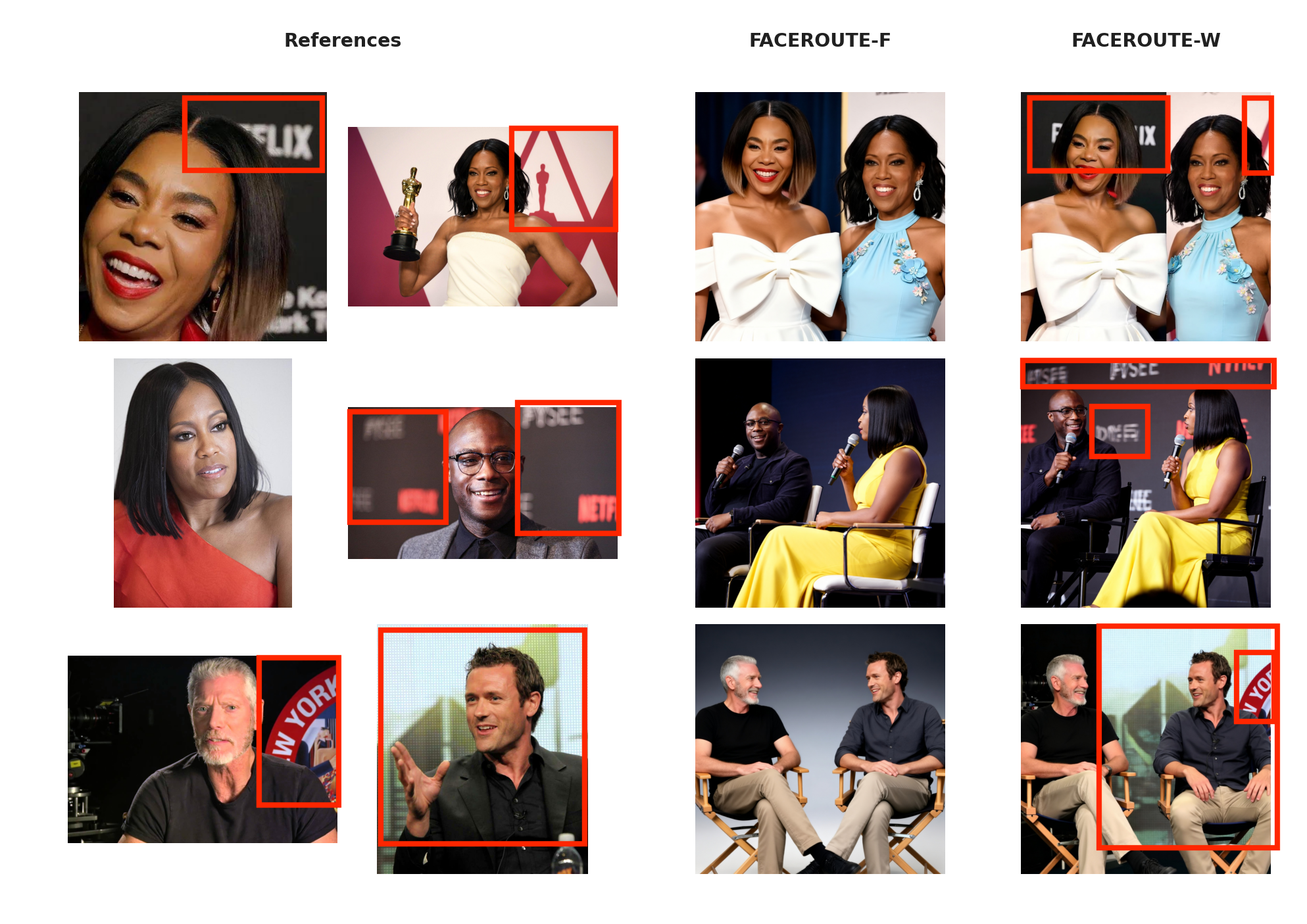}
\caption{Three selected P2 comparisons on Qwen at $\alpha=1.5$.
Each row shows two full references, \faceroutef{}, and \faceroutew{}.
Red boxes mark reference-background cues and their appearance in the
\faceroutew{} output; these cues are not required by the target prompts.
The examples illustrate the background-transfer ratings, not their frequency.}
\label{fig:background-transfer}
\end{figure}

\subsection{Face-Local Keys versus Cropped Inputs and Whole-Reference Keys}
\label{sec:key-scope}

Table~\ref{tab:smallface} tests which part of the routing design produces the
identity gain on the aligned 31-example small-face subset. The baseline consumes the natural
full references without routing. Our setting retains those references and
applies an increased prior from every target query only to the detected face
keys (all-target queries, \globalroute{},
$\alpha=1.5$). The \emph{whole-reference} control keeps the same target-query
scope and strength but expands the biased key set from face tokens to all
reference-image tokens. The two crop controls instead replace each full
reference with its resized face crop, either without routing or with all keys
of that cropped reference biased.

Relative to the full-reference baseline, face-local routing raises \simref{}
by 0.0646, \simgt{} by 0.0263, ArcFace reference similarity by 0.0733, and
ArcFace ground-truth similarity by 0.0327. CLIP-I changes by $+0.0003$,
while Aesthetic decreases by 0.0444. These aggregate differences describe
the measured trade-off; without paired uncertainty or a non-inferiority
margin, they do not establish preservation of global image quality.

Face-local routing does not dominate whole-reference routing on every metric.
It is better on the paper's primary reference-identity measures
($+0.0083$ \simref{} and $+0.0064$ ArcFace-ref), slightly better on \simgt{}
($+0.0034$), and reduces CP by 0.0072. Whole-reference routing is better on
ArcFace-GT ($+0.0050$), CLIP-I ($+0.0022$), and CLIP-T ($+0.0005$), while
face-local routing is better on Aesthetic ($+0.0413$).

These are point estimates, and the paired intervals in
Table~\ref{tab:supp-smallface-ci} include zero. They do not establish that
restricting the biased \emph{key scope} to faces gives a better trade-off
than whole-reference routing.

Input cropping is not an equivalent implementation of face routing. The crop
controls use the same detector-derived face box and crop construction used by
the inference preprocessing; the distinction is that they replace the complete
reference image, whereas \faceroutef{} keeps the complete reference and changes
only the attention prior on its face keys. Replacing the natural references
with enlarged face crops causes the baseline \simref{}
to fall by 0.3377 and ArcFace-ref by 0.3466; CLIP-I falls by 0.0361 and
Aesthetic by 0.4284. Routing the cropped references recovers some identity
(e.g., $+0.0468$ \simref{} over crop-only) but remains far below
either full-reference method. A likely explanation is the combination of
information removal and conditioning shift: tight crops discard hairstyle
extent, body shape, clothing, pose, and scene cues, while resizing a face to
the full reference canvas changes its scale and VAE-token statistics relative
to the natural images consumed by the editing backbone. The CLIP-I and Aesthetic decreases show that the measured changes extend
beyond face similarity, but do not isolate which preprocessing change causes
them. The crop rows' low \copygeo{} accompanies much lower identity
similarity and should not be interpreted as favorable identity preservation.

We repeat this stress test with \fluxbackbone{} using a FLUX conversion of the
same aligned 31-example source manifest (Table~\ref{tab:smallface-flux}).
Relative to the FLUX baseline,
face-local routing raises \simref{} by 0.0255 and \simgt{} by 0.0134. At matched
$\alpha=1.5$, it also exceeds whole-reference routing by 0.0046 in \simref{}
and 0.0075 in \simgt{}, while reducing CP by 0.0060 and improving Aesthetic by
0.0847; CLIP-I changes by $+0.0024$ and CLIP-T by $-0.0029$.
These are fixed-seed aggregate differences without paired uncertainty and are
therefore descriptive, not evidence of statistical significance.

On the full 49-example Qwen small-face stress set, \faceroutef{} exceeds
\faceroutew{} by $+0.0086$ in $\simref$ and $+0.0024$ in $\simgt$ under
the pooled, metric-wise IQR aggregation used in Figure~\ref{fig:smallface-vs-p2}.
With detected faces occupying $1.63\%$ of the reference canvas on average,
these point estimates favor face-local reweighting, but the paired
intervals include zero (Table~\ref{tab:supp-smallface-ci}).

The ordering differs from ordinary Qwen P2, but the two datasets also
differ in content, so this contrast does not isolate the effect of face size.

\paragraph{Official key-scope control.}
The local stress test does not establish that face-local keys are the best
scope on the official benchmark or on another backbone. We therefore hold the
backbone, split, target-query scope, strength (\(\alpha=1.5\)), seed, and valid
IDs fixed and change only the biased reference-key set. Table
\ref{tab:official-key-scope} reports the official MultiID-Bench aggregates;
Appendix~\ref{sec:key-scope-paired} gives exact-common-ID paired uncertainty.

The scope effect is not universal. On Qwen p2, whole-reference routing gives a
resolved paired gain in \(\simref\) (\(+0.0113\), 95\% CI
\([+0.0031,+0.0202]\)) and a resolved higher CP cost (\(+0.0115\),
\([+0.0036,+0.0196]\)). Its \(\simgt\) gain (\(+0.0043\),
\([-0.00004,+0.0087]\)) is unresolved. The aggregate FID is 0.52 lower and
CLIP-I is 0.0036 higher for whole-reference routing, while Aesthetic and CLIP-T
are lower; these non-paired quality differences are descriptive. On FLUX p2,
whole-reference routing gives small but resolved paired gains over face-local
routing in \(\simref\) (\(+0.0077\), 95\% CI \([+0.0029,+0.0126]\)) and
\(\simgt\) (\(+0.0074\), \([+0.0035,+0.0114]\)); its CP difference
(\(+0.0028\), \([-0.0016,+0.0074]\)) is unresolved. On FLUX p3, all three
paired intervals cross zero. For Qwen p3, the configured benchmark aggregate
favors face-local routing in both identity measures, but the untrimmed paired
identity differences are unresolved. In contrast, whole-reference routing has
a resolved higher CP cost (\(+0.0283\), \([+0.0093,+0.0467]\); 22 CP-valid pairs).
Accordingly, the cross-backbone evidence supports a general
\emph{reference-access} effect.
At matched $\simref$ within the swept range, whole-reference routing shows
no resolved difference in $\simgt$ or CP from the face-local strength curve
after Bonferroni correction (Appendix~\ref{sec:matched-similarity-app}). The
key scope mainly changes how strongly the references are read, and these tests
do not identify a best scope.

\subsection{Detector-Box Margin Sensitivity}
\label{sec:bbox-sensitivity}

The default method maps the unmodified SCRFD box (scale $1.0$) to packed VAE
tokens. To test sensitivity to the box margin, we isotropically scale every
detected box about its center by $0.8$ or $1.2$, clip the result to the VAE
canvas, and regenerate the complete Qwen two-person split. All other settings
match the default 40-step, all-target, face-local configuration with
$\alpha=1.5$ and the same seed. We compare exact common sample IDs without IQR
trimming and obtain 95\% confidence intervals from $10{,}000$ paired bootstrap
replicates.

\begin{table}[!htbp]
\centering
\small
\setlength{\tabcolsep}{4pt}
\caption{Sensitivity to the detector-box margin on Qwen MultiID-Bench p2.
Each entry is the paired change from the default box scale $1.0$; brackets give
95\% bootstrap confidence intervals. Higher is better for identity and AES,
whereas lower is better for $\copygeo$.}
\label{tab:bbox-sensitivity}
\begin{tabular}{@{}cccccc@{}}
\toprule
Box scale & $n$ & $\Delta\simref$ & $\Delta\simgt$ & $\Delta\copygeo$ & $\Delta$AES \\
\midrule
$0.8$ & 194 & \shortstack{$-0.0006$\\$[-0.0053,0.0050]$}
              & \shortstack{$-0.0012$\\$[-0.0052,0.0030]$}
              & \shortstack{$+0.0028$\\$[-0.0017,0.0073]$}
              & \shortstack{$-0.0077$\\$[-0.0294,0.0141]$} \\
$1.2$ & 193 & \shortstack{$+0.0038$\\$[-0.0019,0.0094]$}
              & \shortstack{$-0.0006$\\$[-0.0044,0.0032]$}
              & \shortstack{$+0.0075$\\$[+0.0017,+0.0135]$}
              & \shortstack{$-0.0040$\\$[-0.0234,0.0158]$} \\
\bottomrule
\end{tabular}
\end{table}

Relative to the unrouted backbone, scales $0.8$, $1.0$, and $1.2$ improve
\simref{} by $+0.0446$, $+0.0451$, and $+0.0494$, respectively, and improve
\simgt{} by $+0.0250$, $+0.0262$, and $+0.0259$. The identity intervals in
Table~\ref{tab:bbox-sensitivity} all cross zero, as do the AES, CLIP-I, and
CLIP-T contrasts (the latter two omitted for compactness). Expanding the box to
$1.2$ slightly increases $\copygeo$ relative to scale $1.0$; this is a small
preference-cost change without a resolved additional \simgt{} gain. Overall,
the primary identity improvement is stable within the tested $\pm20\%$ margin
range. Because all variants start from the same SCRFD detections, this
experiment measures box-margin sensitivity rather than robustness to detector
choice, false detections, or missed faces.

\subsection{Reference Isolation}

Figure~\ref{fig:core-ablations}(a) and Table~\ref{tab:isolation} compare
reference-isolation variants on the 40-step p3 setting with \globalroute{} and
$\alpha=2$ fixed.
Here ``none'' means \emph{routing without isolation}, not the baseline.
Full isolation reduces $\simref$ from 0.6345 to 0.5164. Restricting isolation to
face tokens recovers part of the loss, reaching 0.5770, but still underperforms
no isolation and worsens $\simmis$. Lower $\copygeo$ under isolation is therefore
obtained by suppressing useful identity transfer rather than by improving the
overall trade-off.

\subsection{Layer and Step Scheduling}

Single-axis schedules
give intermediate operating points, and their preferred
endpoint varies by split and inference stack. At matched $\simref$, none
of the tested P2 or P3 schedules shows a resolved $\simgt$ gain over a constant
$\alpha$ (Appendix~\ref{sec:matched-similarity-app}). Under the 40-step Qwen base
configuration with $\alpha=2$, p2 layer $2\rightarrow1.75$ retains most of
the constant identity score with a lower
observed FID. On p3, step $2\rightarrow1$ has the lowest observed FID among the
listed single-axis schedules while retaining a substantial identity gain. These
within-table FID rankings are descriptive. By contrast,
the multiplicative joint layer--step schedule nearly returns to baseline on
both splits ($\simref$ 0.5502 and 0.5436). The two simultaneous decays make the
effective bias weak over most layer/step pairs.

\subsection{Where Does Routing Matter?}

Figure~\ref{fig:core-ablations}(b) shows that, on the 40-step p3 setting at
$\alpha=2$, early-only, middle-only, and late-only routing obtain \simref{}
scores of 0.5400, 0.5721, and 0.6163, respectively. This ordering suggests
that later transformer blocks carry most of the measured identity benefit from
late identity routing. This analysis uses the same 31 valid p3 examples and
should be read as a mechanistic observation rather than a universal claim about
transformer depth.

\subsection{Qualitative Comparison}

Figure~\ref{fig:qualitative} shows three selected p2 examples
at matched seeds. They compare the unmodified editor with whole-reference and face-local
routing at $\alpha=1.5$. Face-local routing retains full-reference access
while increasing the attention prior only on face keys; it does not prevent
target queries from reading other parts of the reference image.
The examples are selected for visual clarity only; all quantitative
comparisons use the complete aligned p2 benchmark.

Figure~\ref{fig:qualitative-smallface} shows two selected examples from the
49-example Qwen small-face stress test. In both cases, face-local routing improves
visible facial identity rendering relative to the unmodified baseline. These
examples are illustrative only; quantitative scope comparisons use all
49 examples (Figure~\ref{fig:smallface-vs-p2}).

\section{Geometry-Based Reference-Preference Diagnostic}
\label{sec:geometry-diagnostic}

For each assigned generated, ground-truth, and reference face triplet
$(g,t,r)$, we compute 106-point landmark distances after similarity-Procrustes
alignment and distances between head-pose vectors
$\boldsymbol\theta=(\theta_{\rm pitch},\theta_{\rm yaw},\theta_{\rm roll})^\top$.
For either distance $d$, reference preference is
\begin{equation}
 \rho_d=\frac{d(g,t)-d(g,r)}{d(g,t)+d(g,r)}.
\end{equation}
Positive values indicate geometry closer to the reference than to the ground
truth. This replaces the recognition-similarity descriptor, not the learned
detection and face-assignment stages. Intervals spanning zero indicate an
unresolved difference, not equivalence or proof that copying is absent.

Table~\ref{tab:landmark-copy} reports the paired landmark and pose
reference-preference changes versus the unrouted 40-step Qwen baseline.

\begin{table}[t]
\centering
\caption{Landmark and pose reference-preference changes versus
the unrouted 40-step Qwen baseline. Higher positive values indicate more reference-like geometry;
brackets are unadjusted paired-bootstrap 95\% CIs. Although three intervals at
$\alpha=2.5$ exclude zero before correction, none of the corresponding tests
survive Holm correction.}
\label{tab:landmark-copy}
\small
\setlength{\tabcolsep}{3pt}
\begin{tabular}{lrrcc}
\toprule
Split & $\alpha$ & $n$ & $\Delta$ landmark pref. & $\Delta$ pose pref. \\
\midrule
p2 & 1.5 & 187 & \shortstack{$+0.0121$\\$[-0.0036,+0.0290]$} & \shortstack{$+0.0136$\\$[-0.0018,+0.0318]$} \\
\addlinespace[2pt]
p2 & 2.5 & 186 & \shortstack{$+0.0238$\\$[+0.0015,+0.0458]$} & \shortstack{$+0.0190$\\$[-0.0020,+0.0398]$} \\
\addlinespace[2pt]
p3 & 1.5 & 26 & \shortstack{$+0.0206$\\$[-0.0229,+0.0696]$} & \shortstack{$+0.0103$\\$[-0.0301,+0.0568]$} \\
\addlinespace[2pt]
p3 & 2.5 & 27 & \shortstack{$+0.0705$\\$[+0.0119,+0.1335]$} & \shortstack{$+0.0603$\\$[+0.0067,+0.1180]$} \\
\addlinespace[2pt]
\bottomrule
\end{tabular}
\end{table}

\section{Identity-Blending and Face-Collapse Audit}
\label{sec:identity-blending-audit}

This appendix reports identity separability (the margin between the
assigned and the closest wrong reference), face collapse, and image-level
ambiguity, together with per-sample worst cases.

\paragraph{Metrics.} For each generated face we form a set-level one-to-one
(Hungarian) match between generated and reference faces. Let $s_i^{+}$ be the
similarity to the matched identity and $s_i^{-}=\max_{j\neq i}\mathrm{sim}(g_i,r_j)$
the largest wrong-reference similarity for face $i$. At image level, we report
(i) the mean \emph{identity margin}
$\bar m=K^{-1}\sum_i(s_i^{+}-s_i^{-})$ (higher is better); (ii) the worst competing-identity similarity
$s^{-}_{\max}=\max_i s_i^{-}$ (lower is better); and (iii) a
\emph{collapse excess} $e=\max_{i\neq j}\mathrm{sim}(g_i,g_j)-c^{\mathrm{ref}}$,
where $c^{\mathrm{ref}}$ is the analogous maximum among the reference faces,
providing a reference-similarity offset rather than a binary collapse test; and
(iv) an \emph{image-level ambiguity rate}. We first calibrate a per-panel
threshold as the $10$th percentile of all baseline face margins, mark an image
as ambiguous if at least one generated face falls below that threshold, and
report the fraction of ambiguous images. The threshold is calibrated on the
retained baseline faces and held fixed during bootstrap resampling, so these
intervals do not include calibration uncertainty. Ambiguity is a
data-adaptive diagnostic, not an externally calibrated failure probability.
All quantities use ArcFace on strict samples with equal, nonzero generated and
reference face counts; baseline and $\alpha=1.5$ are paired on exact common IDs.
Reference faces are reindexed according to the Hungarian assignment in each
arm; this set-level assignment is not an identity-to-position check. For a
given sample, $c^{\mathrm{ref}}$ is shared between arms and cancels in the
paired difference. Hence $\Delta e$ equals the change in raw maximum
generated-face similarity, not an independent collapse result.

\paragraph{Retained and excluded samples.}
The strict intersection retains 182 of 194 Qwen two-person samples, 20 of 31
Qwen three-/four-person samples, 180 of 194 FLUX two-person samples, and 25 of
31 FLUX three-/four-person samples. Thus 12, 11, 14, and 6 samples,
respectively, are excluded because at least one arm fails the face-count
criterion. A mismatch can reflect generation or detection failure; this audit
does not distinguish the two or estimate the effect on missing-face frequency.
Results below are conditional on the common retained subset.

\begin{table}[!ht]
\centering
\caption{Identity-blending audit for \faceroutef{} with all-target queries
at $\alpha=1.5$ versus the unrouted baseline (ArcFace, sample-paired on exact
common IDs). Higher mean identity margin and lower worst competing-identity similarity,
collapse excess, and ambiguity are better. Intervals are paired-bootstrap
$95\%$ CIs ($10{,}000$ replicates; seed $20260901$). Ambiguity is reported as a
percentage-point change in the image-level rate.}
\label{tab:identity-blending-audit}
\small
\setlength{\tabcolsep}{3pt}
\begin{tabular}{llccc}
\toprule
Backbone & Split & $n$ & $\Delta\bar m$ [95\% CI] & $\Delta s^{-}_{\max}$ [95\% CI] \\
\midrule
Qwen & 2-person & 182 & \shortstack{$+0.0598$\\$[+0.0495,+0.0707]$} & \shortstack{$-0.0031$\\$[-0.0115,+0.0050]$} \\
\addlinespace[2pt]
Qwen & 3--4-person & 20  & \shortstack{$+0.0681$\\$[+0.0461,+0.0886]$} & \shortstack{$+0.0196$\\$[-0.0037,+0.0503]$} \\
\addlinespace[2pt]
FLUX & 2-person & 180 & \shortstack{$+0.0551$\\$[+0.0474,+0.0633]$} & \shortstack{$-0.0015$\\$[-0.0067,+0.0036]$} \\
\addlinespace[2pt]
FLUX & 3--4-person & 25  & \shortstack{$+0.0893$\\$[+0.0753,+0.1033]$} & \shortstack{$-0.0037$\\$[-0.0155,+0.0083]$} \\
\addlinespace[2pt]
\bottomrule
\end{tabular}

\vspace{0.6em}

\small
\setlength{\tabcolsep}{3pt}
\begin{tabular}{llccc}
\toprule
Backbone & Split & $n$ & $\Delta e$ [95\% CI] & $\Delta$ ambiguity (pp) [95\% CI] \\
\midrule
Qwen & 2-person & 182 & \shortstack{$-0.0309$\\$[-0.0406,-0.0213]$} & \shortstack{$-4.95$\\$[-9.89,-0.55]$} \\
\addlinespace[2pt]
Qwen & 3--4-person & 20  & \shortstack{$-0.0059$\\$[-0.0419,+0.0351]$} & \shortstack{$-5.00$\\$[-25.00,+15.00]$} \\
\addlinespace[2pt]
FLUX & 2-person & 180 & \shortstack{$-0.0203$\\$[-0.0284,-0.0122]$} & \shortstack{$-7.22$\\$[-11.67,-2.78]$} \\
\addlinespace[2pt]
FLUX & 3--4-person & 25  & \shortstack{$-0.0347$\\$[-0.0523,-0.0161]$} & \shortstack{$-12.00$\\$[-24.00,+0.00]$} \\
\addlinespace[2pt]
\bottomrule
\end{tabular}
\end{table}
\FloatBarrier

\paragraph{Result.} Across all four panels the mean identity margin rises with
paired intervals excluding zero. The change in worst competing-identity
similarity is unresolved in every panel: intervals include both zero and
positive values. This is not an equivalence or non-inferiority result and
does not rule out a meaningful increase, particularly in the Qwen
three-/four-person panel, whose upper limit is $+0.0503$. Collapse excess
decreases on three of four panels and is inconclusive only on the smallest
(Qwen three-/four-person, $n=20$). Image-level ambiguity drops on both
two-person panels.
Table~\ref{tab:identity-blending-audit} summarizes the deltas. In words,
\faceroutef{} increases average separation between assigned and competing
identities on the retained subset. Increased margins alone do not certify
that a face is perceptually unmixed: assigned-reference similarity can rise
even when competing similarity also rises. These single-seed ArcFace results
therefore neither establish population-level immunity to blending nor replace
human judgments of hybrid facial appearance.

\paragraph{Worst cases.} Qwen three-/four-person sample \texttt{9fa7bb8f}
degrades on all three diagnostics
($\Delta(\min_i m_i)=-0.288$, $\Delta s^{-}_{\max}=+0.249$, and
$\Delta e=+0.248$). Collapse also rises in individual two-person
cases (e.g., Qwen
\texttt{47e931c2}, $\Delta e=+0.156$; FLUX \texttt{cb8be432},
$\Delta e=+0.224$). These failures coexist with the aggregate margin gain;
face localization is not uniformly protective.

\section{XVerseBench Protocols and Retention--Quality Trade-offs}
\label{sec:xverse-appendix}

\paragraph{Same-backbone setup.} We evaluate all $300$ XVerseBench examples
($90$ single-, $120$ two-, and $90$ three-subject) using non-distilled
\textsc{FLUX.2-klein-base-9B}, no LoRA, Diffusers 0.37.0, bfloat16, and CPU
model offload. The routed arms use \method{} with SAM3 subject-mask key
selection. Baseline and all five routed arms use $1024\times1024$
outputs, 40 steps, CFG $4.0$, and seed $42$ reset per prompt. Official
prompts and reference order are unchanged. Full RGB references undergo
standard resizing and VAE-grid alignment, without subject cropping or
background removal.

\paragraph{Mask-to-key mapping.} All routed arms reuse $134$ SAM3 masks
($45$ animal, $20$ human, $69$ object), with three accessory corrections.
We select a token when foreground covers at least half of its
$16\times16$ pixel footprint on the aligned reference grid. The additive
logit bias is
$B_{qk}(s)=b(s)\mathbb{1}[q\in\mathcal{T},k\in\mathcal{F}]$,
applied at all $32$ layers and both CFG branches. Fixed-strength arms use
$b(s)=\log\alpha$, $\alpha\in\{1.5,2.0,2.5\}$, at every step. No negative
bias or token-count normalization is used.

\paragraph{Time-varying bias.} With one-based inference step $s=1,\ldots,40$
(not the scheduler timestep), the two exploratory schedules are
\begin{align}
b_{\mathrm P}(s)&=
\begin{cases}
1-\dfrac{s-10}{15}+\dfrac{14}{135}(s-10)^2, &1\leq s\leq10,\\[3pt]
\left(\dfrac{40-s}{30}\right)^2, &10<s\leq40,
\end{cases}
\label{eq:xverse-piecewise}\\
b_{\mathrm Q}(s)&=5\left(\frac{40-s}{39}\right)^2.
\label{eq:xverse-quadratic}
\end{align}
Piecewise decay has $b_{\mathrm P}(1)=10$, $b_{\mathrm P}(10)=1$,
and $b_{\mathrm P}(40)=0$; quadratic decay starts at $5$ and ends at $0$.
These values are logit biases, not multipliers: the initial attention-odds
multipliers are $e^{10}$ and $e^5$. Although quadratic decay starts lower,
it exceeds the piecewise bias at some later steps. The schedules do not
match integrated bias or attention mass, so their comparison cannot
separate strength from timing.

\paragraph{Cross-model reproductions.} XVerse~\citep{chen2025xverse} uses
FLUX.1-dev~\citep{flux1dev} with its released adapters, $1024^2$ outputs, 28 steps, and
guidance $3.5$. Original RGB sources pass through native square padding
and the CLIP $224$-pixel and VAE $256$-pixel reference branches.
Both MOSAIC~\citep{mosaic} runs use FLUX.1-dev and the same released
\texttt{subject\_512} LoRA at scale $1.0$. The $512^2$ run uses 28 steps,
guidance $3.5$, and SAM3 foregrounds composited on white, cropped, and
padded. The $1024^2$ run uses 40 steps, guidance $4$, and original RGB
sources through MOSAIC's native preprocessing. Reference size equals
output size and reference scale is $0.9$ in both. Thus this pair is not
an isolated resolution ablation, and the second run does not use a
separately trained $1024$-pixel adapter. All nine configurations share
the same prompts, ordered reference identities, and numerical seed;
the latter does not imply identical initial noise across models.

\paragraph{Evaluation protocol.} Released XVerse inference uses segmented
references and four generated images per prompt, saved as a $2\times2$ grid
and split for evaluation. Our shared adapter uses original references and
one output per prompt with the released metric algorithms. Scores are not
directly comparable to published XVerse results.

\paragraph{Measures and denominators.} For non-human references, IP uses
Florence-2 detection and SAM2 segmentation, retaining up to three generated
candidates. Square-padded crops are resized to $256$ and center-cropped to
$224$ for DINO ViT-S/16 cosine similarity. Human ID uses
RetinaFace-ResNet50, $1.3\times$ box expansion, the released alignment,
and IR-SE-50 cosine similarity. Each reference takes its highest candidate
similarity, scaled by $100$, without one-to-one assignment. DPG uses
mPLUG VQA with the released dependency rule on the original task questions.
AES uses Aesthetic Predictor V2.5 with a SigLIP encoder in bfloat16,
multiplying its output by $10$; it is a learned proxy, not a human rating
or accuracy. IP and ID average $400$ non-human and $200$ human reference
occurrences, respectively; DPG and AES average $300$ images. The single-,
two-, and three-subject IP counts are $70$, $160$, and $170$; ID counts
are $20$, $80$, and $100$.

\begin{table}[!htbp]
\centering
\caption{XVerseBench local reproductions and same-backbone \method{} (mask) comparisons,
300 prompts per row. All metrics are higher-is-better; IP/ID average 400/200
reference occurrences and DPG/AES average 300 images, with missing detections
scored as zero. \method{} (mask) uses SAM3 subject-mask keys. Cross-system backbones, sampling, and preprocessing differ;
these are not published leaderboard scores.}
\label{tab:xverse-cross}
\small
\setlength{\tabcolsep}{5pt}
\begin{tabular}{lcccc}
\toprule
Method & IP \uparrowm & ID \uparrowm & DPG \uparrowm & AES \uparrowm \\
\midrule
\multicolumn{5}{l}{\emph{FLUX.1-dev with learned personalization modules}} \\
XVerse, $1024^2$ & 62.40 & 63.38 & 92.21 & 62.47 \\ 
MOSAIC, $512^2$, masked refs. & 63.61 & 38.51 & 92.05 & 59.65 \\ 
MOSAIC, $1024^2$, original refs. & 56.26 & 34.99 & 88.99 & 60.11 \\ 
\midrule
\multicolumn{5}{l}{\emph{FLUX.2-klein-base-9B without extra training, $1024^2$}} \\
Unmodified backbone & 66.59 & 50.12 & 94.42 & 62.92 \\ 
\method{} (mask), $\alpha=1.5$ & 68.11 & 54.68 & 94.93 & 62.44 \\ 
\method{} (mask), $\alpha=2.5$ & 69.65 & 60.09 & 93.93 & 61.76 \\ 
\bottomrule
\end{tabular}
\end{table}

\paragraph{Detector accounting.} Missing detections remain as zero scores,
keeping identical denominators. In the order baseline, $\alpha=1.5$, $2.0$,
$2.5$, piecewise decay, quadratic decay, XVerse, MOSAIC $512^2$, and
MOSAIC $1024^2$ (Tables~\ref{tab:xverse-cross} and~\ref{tab:xverse-schedules}), IP no-detection counts
are $(4,4,3,5,2,3,0,0,3)$ and ID counts are $(2,2,2,2,5,4,3,3,4)$. These count zero detected candidates, not all
possible alignment failures. Evaluation always uses original RGB
references, including for the masked-input MOSAIC run. Generation SAM3
masks and evaluation SAM2 masks are obtained independently.
Table~\ref{tab:xverse-abs} breaks the same-backbone scores out by subject
count.

\paragraph{Cross-model comparison.} Table~\ref{tab:xverse-cross} lists the
local XVerse and MOSAIC reproductions on the same $300$ prompts and evaluator.
Their FLUX.1-dev backbones, learned adapters, and generation settings differ
from our controlled arms, and the two MOSAIC configurations also differ in
reference preprocessing and sampling, not just resolution. These rows are
therefore neither a routing ablation nor published leaderboard results.

\paragraph{Additional routing settings.} Table~\ref{tab:xverse-schedules}
completes the same-backbone sweep. Exploratory decay schedules produce
larger ID gains but lower DPG and AES; quadratic decay barely changes IP.
Because both strength and timing change, these runs do not isolate a
timing advantage.

\begin{table}[!htbp]
\centering
\caption{Additional same-backbone \method{} (mask) settings on all 300 XVerseBench prompts,
using the FLUX.2-klein-base-9B protocol and evaluator of
Table~\ref{tab:xverse-cross}, which also reports Baseline and
$\alpha\in\{1.5,2.5\}$. All metrics are higher-is-better.}
\label{tab:xverse-schedules}
\small
\setlength{\tabcolsep}{5pt}
\begin{tabular}{lcccc}
\toprule
Method & IP \uparrowm & ID \uparrowm & DPG \uparrowm & AES \uparrowm \\
\midrule
\method{} (mask), $\alpha=2.0$ & 69.52 & 58.10 & 94.28 & 61.92 \\ 
\method{} (mask), piecewise decay & 69.02 & 67.64 & 90.88 & 58.44 \\ 
\method{} (mask), quadratic decay & 66.78 & 76.65 & 88.57 & 56.24 \\ 
\bottomrule
\end{tabular}
\end{table}

\begin{table}[!htbp]
\centering
\caption{Same-backbone XVerseBench \method{} (mask) scores by subject count, including both
dynamic schedules. All metrics are higher-is-better; parentheses count
images. IP/ID denominators differ from image counts as specified above.
Full-set scores are in Tables~\ref{tab:xverse-cross} and~\ref{tab:xverse-schedules}.}
\label{tab:xverse-abs}
\small
\setlength{\tabcolsep}{5pt}
\begin{tabular}{llcccc}
\toprule
Group & Method & IP \uparrowm & ID \uparrowm & DPG \uparrowm & AES \uparrowm \\
\midrule
Single (90) & Unmodified backbone & 69.96 & 63.07 & 97.50 & 63.43 \\ 
 & \method{} (mask), $\alpha=1.5$ & 71.78 & 64.58 & 97.22 & 62.89 \\ 
 & \method{} (mask), $\alpha=2.0$ & 72.71 & 69.40 & 97.50 & 62.34 \\ 
 & \method{} (mask), $\alpha=2.5$ & 72.98 & 70.18 & 97.22 & 62.42 \\ 
 & \method{} (mask), piecewise decay & 78.73 & 82.45 & 94.07 & 60.61 \\ 
 & \method{} (mask), quadratic decay & 80.74 & 88.56 & 93.80 & 60.61 \\ 
\midrule
Two (120) & Unmodified backbone & 69.28 & 53.70 & 93.60 & 62.84 \\ 
 & \method{} (mask), $\alpha=1.5$ & 69.85 & 58.80 & 93.89 & 62.19 \\ 
 & \method{} (mask), $\alpha=2.0$ & 71.09 & 62.70 & 93.58 & 61.76 \\ 
 & \method{} (mask), $\alpha=2.5$ & 71.54 & 64.56 & 92.93 & 61.66 \\ 
 & \method{} (mask), piecewise decay & 68.41 & 68.56 & 90.40 & 58.12 \\ 
 & \method{} (mask), quadratic decay & 65.22 & 81.38 & 89.03 & 55.42 \\ 
\midrule
Three (90) & Unmodified backbone & 62.68 & 44.67 & 92.42 & 62.51 \\ 
 & \method{} (mask), $\alpha=1.5$ & 64.97 & 49.41 & 94.04 & 62.33 \\ 
 & \method{} (mask), $\alpha=2.0$ & 66.74 & 52.16 & 92.01 & 61.70 \\ 
 & \method{} (mask), $\alpha=2.5$ & 66.49 & 54.49 & 91.98 & 61.23 \\ 
 & \method{} (mask), piecewise decay & 65.58 & 63.93 & 88.33 & 56.70 \\ 
 & \method{} (mask), quadratic decay & 62.49 & 70.48 & 82.74 & 52.96 \\ 
\bottomrule
\end{tabular}
\end{table}

\paragraph{Subject-count dependence.} Every fixed-strength arm improves
IP and ID over baseline in each subject-count group; this does not hold
for dynamic routing. Piecewise decay reduces two-subject IP from $69.28$
to $68.41$, and quadratic decay reduces it to $65.22$, despite larger ID
gains. Quadratic decay also lowers three-subject DPG from $92.42$ to
$82.74$ and AES from $62.51$ to $52.96$. These group differences caution
against judging a schedule by aggregate ID alone. The study is single-seed,
without held-out schedule selection or significance testing;
$\alpha=1.5$ remains the default.

\paragraph{Null check.} One single-subject smoke test at $\alpha=1$ matches
the native baseline in pixels and PNG checksum; this is not a full-set audit.

\paragraph{Interpretation limits.} Best-candidate similarity does not establish
separation or accessory fidelity: an inspected output omitted an accessory
included in its mask. Without a copy-paste diagnostic or blinded human
evaluation, these gains do not establish fine-detail preservation or absence
of copying.

\section{Exploratory Quality-Guidance Smoke Tests}
\label{sec:quality-guidance-smoke}

\paragraph{Scope and control.} We test whether quality-oriented text
conditioning can improve AES without lowering subject similarity or
original-task DPG. Three successive, adaptively designed rounds reuse the
same previously inspected XVerseBench prompts: a polar bear
(\texttt{xverse\_single\_00000}), a man riding a motorcycle
(\texttt{xverse\_multi\_00000}), and a man, house, and wolf
(\texttt{xverse\_multi\_00120}). Control A is \method{} with subject-mask
routing at $\alpha=1.5$,
not the unmodified backbone. All arms retain original RGB references,
SAM3 masks, all-target routing at every layer and step in both CFG
branches, 40 steps, CFG 4, seed 42, and $1024^2$ outputs. Control images
and main metrics are reused after hash checks, not independently
regenerated. The nine treatments add 27 images, not 27 independent
prompts; these tests are hypothesis-generating only.

\paragraph{Quality text and negative CFG.} B appends the following suffix
to the original positive prompt:
\begin{quote}\small
Coherent natural lighting across the scene, consistent light direction,
realistic contact shadows, physically plausible relative scale, and
seamless integration of the subjects with their surroundings.
\end{quote}
C retains the original positive prompt and replaces the empty negative
text with:
\begin{quote}\small
Inconsistent lighting, conflicting light directions, missing contact
shadows, implausible relative scale, pasted-on subjects, visible cutout
edges, disconnected foreground and background.
\end{quote}
D combines B and C. Both CFG branches retain the same reference images
and routing. No explicit pose or camera-framing intervention is tested.

\paragraph{Light-only conditioning and timing.} E--J use empty negative
text and the shorter positive suffix:
\begin{quote}\small
Coherent natural lighting with a consistent light direction and realistic
contact shadows.
\end{quote}
Let $p_0$ and $p_L$ be the padded conditional embeddings of the original
and light-suffixed prompts. E uses $p_L$ at all steps; F uses
$\tfrac12p_0+\tfrac12p_L$ throughout. With zero-based step $s=0,\ldots,39$,
G, H, and I switch from $p_0$ to $p_L$ at steps 20, 25, and 30,
respectively. J uses $p_0$ through step 19, then
$(1-w_s)p_0+w_sp_L$, where
$w_s=[1-\cos(\pi(s-20)/19)]/2$. Embedding interpolation is performed in
bfloat16 and is not assumed linear in image content or model velocity.
Runtime audits check the positive and negative embeddings at every CFG
call; DPG continues to evaluate the original task questions.

\paragraph{Joint screen.} Each round fixes its treatments and decision
rule before its new generations. A candidate passes on an image only if
every applicable per-reference ID/IP score and DPG are at least A's,
and AES strictly increases under both the main bfloat16 evaluator and a
float32 rescore of the same predictor. No improvement in one subject
compensates for a regression in another. This deterministic screen is
not a statistical non-inferiority test. Float32 is a precision diagnostic,
not an independent aesthetic measure or a human judgment.
Table~\ref{tab:quality-guidance-smoke} lists every treatment.

\begin{table}[!htbp]
\centering
\caption{All quality-guidance treatments on the same three selected prompts.
Means use four non-human references (IP), two human references (ID), and
three images (DPG/AES). AES here is bfloat16; the joint count additionally
requires float32 AES improvement and per-reference retention. Means do
not determine joint success. A is the reused routed control.}
\label{tab:quality-guidance-smoke}
\small
\setlength{\tabcolsep}{4pt}
\begin{tabular}{llccccc}
\toprule
Arm & Treatment & IP & ID & DPG & AES & Joint \\
\midrule
A & Original prompt & 65.95 & 46.95 & 100.00 & 68.65 & --- \\ 
B & Broad positive suffix & 60.21 & 60.44 & 86.67 & 70.62 & 0/3 \\ 
C & Negative text only & 61.55 & 36.82 & 100.00 & 66.56 & 0/3 \\ 
D & Positive + negative & 62.73 & 27.00 & 100.00 & 68.12 & 0/3 \\ 
\midrule
E & Light suffix, all steps & 59.75 & 43.85 & 86.67 & 71.35 & 0/3 \\ 
F & Half embedding blend & 68.75 & 34.63 & 100.00 & 70.00 & 0/3 \\ 
G & Light switch at step 20 & 66.26 & 48.77 & 100.00 & 69.48 & 1/3 \\ 
\midrule
H & Light switch at step 25 & 66.45 & 48.76 & 100.00 & 68.75 & 1/3 \\ 
I & Light switch at step 30 & 66.09 & 48.65 & 100.00 & 68.85 & 1/3 \\ 
J & Cosine ramp, steps 20--39 & 66.61 & 49.06 & 100.00 & 69.58 & 1/3 \\ 
\bottomrule
\end{tabular}
\end{table}

\paragraph{Findings and limits.} B--F produce no joint successes; C lowers
AES on all three images in both precisions. G--I pass only on the
man--house--wolf prompt, while J passes only on the polar bear. For G on
the three-subject prompt, ID rises by $3.98$, house/wolf IP by $1.76/0.22$,
and AES by $3.125$ (bfloat16) and $2.41$ (float32), with DPG unchanged.
However, no treatment passes on more than one prompt. H--J also fail the
prespecified follow-up criterion of passing at least two prompts or
weakly dominating G on all per-image subject scores, DPG, and both AES
precisions with a strict AES gain. The default remains A.

These selected, single-seed observations do not establish general AES
improvement, failure of negative prompting in general, or preservation
of pose and composition. DPG is already $100$ for A on every prompt,
and does not measure compliance with the added quality prose. Reusing
the same prompts across adaptive rounds precludes treating later rounds
as independent validation. The bundled wording does not causally isolate
lighting, scale, or integration as sources of low AES; blinded human
evaluation and fresh, stratified multi-seed tests remain necessary.

\section{All-Input Completeness Audit}
\label{sec:completeness-audit}
\newcommand{\WTwoCompletenessRows}{%
Qwen & 2-person (S0) & 194 & $+0.052$ {\scriptsize$[+0.023,+0.080]$} & $136\to152$ & $+0.082$ {\scriptsize$[+0.036,+0.129]$} \\
Qwen & 2-person (S1) & 194 & $+0.057$ {\scriptsize$[+0.031,+0.082]$} & $138\to156$ & $+0.093$ {\scriptsize$[+0.046,+0.139]$} \\
Qwen & 2-person (S2) & 194 & $+0.054$ {\scriptsize$[+0.028,+0.082]$} & $137\to153$ & $+0.082$ {\scriptsize$[+0.036,+0.129]$} \\
Qwen & 3--4-person & 33 & $+0.048$ {\scriptsize$[+0.005,+0.093]$} & $14\to17$ & $+0.091$ {\scriptsize$[-0.030,+0.242]$} \\
FLUX & 2-person & 194 & $+0.080$ {\scriptsize$[+0.049,+0.111]$} & $112\to139$ & $+0.139$ {\scriptsize$[+0.088,+0.191]$} \\
FLUX & 3--4-person & 33 & $+0.048$ {\scriptsize$[+0.008,+0.088]$} & $13\to15$ & $+0.061$ {\scriptsize$[+0.000,+0.152]$} \\
Qwen & small-face (face) & 31 & $+0.016$ {\scriptsize$[-0.032,+0.081]$} & $24\to25$ & $+0.032$ {\scriptsize$[-0.065,+0.161]$} \\
Qwen & small-face (whole) & 31 & $+0.048$ {\scriptsize$[+0.000,+0.097]$} & $24\to27$ & $+0.097$ {\scriptsize$[+0.000,+0.194]$} \\
FLUX & small-face (face) & 31 & $+0.129$ {\scriptsize$[+0.065,+0.210]$} & $2\to5$ & $+0.097$ {\scriptsize$[+0.000,+0.226]$} \\
FLUX & small-face (whole) & 31 & $+0.145$ {\scriptsize$[+0.048,+0.258]$} & $2\to6$ & $+0.129$ {\scriptsize$[+0.032,+0.258]$} \\
}

\newcommand{\WTwoIdentityRows}{%
Qwen & 2-person (S0) & $+0.057$ {\scriptsize$[+0.050,+0.065]$} & 19/3 & 26/6 \\
Qwen & 2-person (S1) & $+0.053$ {\scriptsize$[+0.045,+0.061]$} & 21/3 & 27/5 \\
Qwen & 2-person (S2) & $+0.063$ {\scriptsize$[+0.056,+0.072]$} & 19/3 & 25/4 \\
Qwen & 3--4-person & $+0.063$ {\scriptsize$[+0.037,+0.088]$} & 4/1 & 7/2 \\
FLUX & 2-person & $+0.054$ {\scriptsize$[+0.048,+0.061]$} & 28/1 & 35/4 \\
FLUX & 3--4-person & $+0.076$ {\scriptsize$[+0.063,+0.089]$} & 2/0 & 8/2 \\
Qwen & small-face (face) & $+0.075$ {\scriptsize$[+0.050,+0.102]$} & 2/1 & 3/2 \\
Qwen & small-face (whole) & $+0.071$ {\scriptsize$[+0.044,+0.102]$} & 3/0 & 3/0 \\
FLUX & small-face (face) & $+0.031$ {\scriptsize$[+0.019,+0.047]$} & 3/0 & 8/0 \\
FLUX & small-face (whole) & $+0.027$ {\scriptsize$[+0.011,+0.045]$} & 4/0 & 10/1 \\
}

\newcommand{\WTwoBackendRows}{%
FaceNet & $+5.99$ {\scriptsize$[+2.60,+9.38]$} & $32\to47$ & $+7.81$ {\scriptsize$[+3.65,+11.98]$} & $+0.024$ {\scriptsize$[+0.015,+0.034]$} \\
AdaFace & $+6.77$ {\scriptsize$[+3.65,+9.90]$} & $136\to159$ & $+11.98$ {\scriptsize$[+6.25,+17.71]$} & $+0.054$ {\scriptsize$[+0.046,+0.062]$} \\
}

\newcommand{\WTwoStrengthRows}{%
p2 & $1.25$ & $+4.12$ {\scriptsize$[+1.80,+6.44]$} & $136\to149$ & $+6.70$ {\scriptsize$[+2.58,+10.82]$} & $+0.036$ {\scriptsize$[+0.029,+0.044]$} \\
p2 & $1.75$ & $+5.93$ {\scriptsize$[+3.09,+8.76]$} & $136\to155$ & $+9.79$ {\scriptsize$[+5.15,+14.43]$} & $+0.074$ {\scriptsize$[+0.065,+0.083]$} \\
p2 & $2.00$ & $+7.99$ {\scriptsize$[+4.90,+11.08]$} & $136\to161$ & $+12.89$ {\scriptsize$[+7.73,+18.56]$} & $+0.090$ {\scriptsize$[+0.080,+0.101]$} \\
p2 & $2.50$ & $+11.60$ {\scriptsize$[+8.25,+14.95]$} & $136\to172$ & $+18.56$ {\scriptsize$[+12.89,+24.23]$} & $+0.111$ {\scriptsize$[+0.100,+0.122]$} \\
p3 & $1.25$ & $+4.55$ {\scriptsize$[+0.51,+9.09]$} & $14\to16$ & $+6.06$ {\scriptsize$[-6.06,+18.18]$} & $+0.038$ {\scriptsize$[+0.016,+0.057]$} \\
p3 & $1.75$ & $+3.79$ {\scriptsize$[-1.52,+9.34]$} & $14\to16$ & $+6.06$ {\scriptsize$[-9.09,+21.21]$} & $+0.086$ {\scriptsize$[+0.058,+0.112]$} \\
p3 & $2.00$ & $+4.04$ {\scriptsize$[-0.51,+9.09]$} & $14\to17$ & $+9.09$ {\scriptsize$[-3.03,+24.24]$} & $+0.098$ {\scriptsize$[+0.067,+0.127]$} \\
p3 & $2.50$ & $+7.83$ {\scriptsize$[+2.78,+13.38]$} & $14\to19$ & $+15.15$ {\scriptsize$[+3.03,+27.27]$} & $+0.137$ {\scriptsize$[+0.114,+0.162]$} \\
}

\newcommand{\WTwoFluxStrengthRows}{%
p2 & 194 & $+13.40$ {\scriptsize$[+10.05,+16.75]$} & $112\to152$ & $+20.62$ {\scriptsize$[+14.95,+26.80]$} & $+0.093$ {\scriptsize$[+0.084,+0.102]$} \\
p3 & 33 & $+13.64$ {\scriptsize$[+7.32,+20.71]$} & $13\to21$ & $+24.24$ {\scriptsize$[+12.12,+39.39]$} & $+0.118$ {\scriptsize$[+0.101,+0.136]$} \\
}

\newcommand{\WTwoQualityRows}{%
Qwen & p2 & $1.25$ & 191 & $-0.004$ {\scriptsize$[-0.025,+0.018]$} & $+3.93$ {\scriptsize$[+1.57,+6.28]$} & $+0.036$ {\scriptsize$[+0.029,+0.044]$} \\
Qwen & p2 & $1.5$ & 191 & $-0.020$ {\scriptsize$[-0.045,+0.006]$} & $+4.97$ {\scriptsize$[+2.36,+7.85]$} & $+0.057$ {\scriptsize$[+0.050,+0.065]$} \\
Qwen & p2 & $1.75$ & 191 & $-0.022$ {\scriptsize$[-0.048,+0.005]$} & $+5.76$ {\scriptsize$[+2.88,+8.64]$} & $+0.074$ {\scriptsize$[+0.065,+0.083]$} \\
Qwen & p2 & $2.0$ & 191 & $-0.036$ {\scriptsize$[-0.066,-0.006]$} & $+7.85$ {\scriptsize$[+4.71,+11.26]$} & $+0.090$ {\scriptsize$[+0.079,+0.100]$} \\
Qwen & p2 & $2.5$ & 191 & $-0.043$ {\scriptsize$[-0.071,-0.015]$} & $+11.52$ {\scriptsize$[+8.12,+14.92]$} & $+0.111$ {\scriptsize$[+0.099,+0.122]$} \\
Qwen & p3 & $1.25$ & 31 & $-0.007$ {\scriptsize$[-0.057,+0.045]$} & $+4.84$ {\scriptsize$[+0.54,+9.68]$} & $+0.040$ {\scriptsize$[+0.016,+0.060]$} \\
Qwen & p3 & $1.5$ & 31 & $-0.014$ {\scriptsize$[-0.082,+0.057]$} & $+5.11$ {\scriptsize$[+0.54,+9.95]$} & $+0.064$ {\scriptsize$[+0.035,+0.090]$} \\
Qwen & p3 & $1.75$ & 31 & $-0.056$ {\scriptsize$[-0.106,-0.003]$} & $+4.03$ {\scriptsize$[-1.61,+9.68]$} & $+0.086$ {\scriptsize$[+0.057,+0.114]$} \\
Qwen & p3 & $2.0$ & 31 & $-0.085$ {\scriptsize$[-0.157,-0.008]$} & $+4.30$ {\scriptsize$[-0.54,+9.41]$} & $+0.100$ {\scriptsize$[+0.066,+0.129]$} \\
Qwen & p3 & $2.5$ & 31 & $-0.092$ {\scriptsize$[-0.166,-0.017]$} & $+8.33$ {\scriptsize$[+2.96,+14.25]$} & $+0.140$ {\scriptsize$[+0.115,+0.166]$} \\
FLUX & p2 & $1.5$ & 194 & $-0.015$ {\scriptsize$[-0.035,+0.005]$} & $+7.99$ {\scriptsize$[+4.90,+11.08]$} & $+0.054$ {\scriptsize$[+0.048,+0.061]$} \\
FLUX & p2 & $2$ & 194 & $-0.011$ {\scriptsize$[-0.036,+0.015]$} & $+13.40$ {\scriptsize$[+10.05,+16.75]$} & $+0.093$ {\scriptsize$[+0.084,+0.102]$} \\
FLUX & p3 & $1.5$ & 31 & $-0.055$ {\scriptsize$[-0.112,-0.002]$} & $+5.11$ {\scriptsize$[+0.81,+9.41]$} & $+0.078$ {\scriptsize$[+0.065,+0.091]$} \\
FLUX & p3 & $2$ & 31 & $-0.068$ {\scriptsize$[-0.126,-0.011]$} & $+14.52$ {\scriptsize$[+8.06,+21.77]$} & $+0.120$ {\scriptsize$[+0.101,+0.139]$} \\
}

The identity-blending audit of
Appendix~\ref{sec:identity-blending-audit} conditions on samples whose
generated and reference face counts match in both arms, so it cannot count
subjects that are missing outright. This appendix scores every requested
subject in predefined eligible paired cohorts, without generated-face-count
filtering. It tests whether the direction of the identity-retention benefit
persists under an unconditional, detector-based outcome; it does not prove
that every conditional metric is free of selection bias.

\paragraph{Protocol.} For each sample we detect faces in the generated
image (InsightFace buffalo\_l, detection threshold $0.45$, detection size
$640$) and embed detected and reference faces with ArcFace. Both inputs are
center-padded to a black square of side $1.5\max(H,W)$ before detection.
A decision
threshold $\tau$ is calibrated per panel from within-sample cross-identity
reference impostor pairs at a target false-positive rate (primary
$\mathrm{FPR}=1\%$; ties excluded conservatively). Detected faces are
assigned to subjects by Hungarian matching on the cosine matrix. A subject
is \emph{covered} when its assigned face reaches $\tau$; otherwise the
failure is typed as \emph{confusion} (some detected face reaches $\tau$
for this subject but the one-to-one assignment does not), \emph{missing
face} (no face left to assign), or \emph{low similarity} (an assigned
face exists but no detected face reaches $\tau$). We report
\emph{subject recall} within each image, averaged equally across images,
and the \emph{image-complete} rate (all requested subjects covered), paired on
exact common IDs between the unrouted baseline and face routing at
$\alpha=1.5$ (all-target rows). Brackets are paired-bootstrap $95\%$ CIs
over images ($10{,}000$ replicates; seed $20260818$), retaining all subject
slots in each resampled image. Intervals are pointwise, untrimmed, and
conditional on the calibrated threshold; calibration uncertainty is not
resampled. The unconditional identity score is
$U_i=K_i^{-1}\sum_{k=1}^{K_i}\max(0,s_{ik}^{\mathrm{assigned}})$, with
unassigned slots zero, followed by an equal-weight image average. Unlike a
per-subject best match, this score respects one-to-one assignment.

\paragraph{Cohorts.} Each two-person panel contains $194$ images and $388$
subject slots. Each three--four-person panel contains $33$ images
($19$ three-person and $14$ four-person; $113$ slots). This audit needs no
ground-truth image and therefore retains the two samples excluded from the
original evaluator for missing staged \texttt{ori.jpg}; alternate-format
ground truths exist in the source benchmark
(Appendix~\ref{sec:alignment-audit}).
Small-face uses the fixed $31$-ID stress-test cohort for both backbones,
excluding $0021$, $0030$, and prompt-invalid $0032$, and recalibrates $\tau$
on these references. No reference-extraction or inference failures occurred
within these selected cohorts. The older $32$-image FLUX audit is retained
as a legacy artifact, not mixed into the table.

\begin{table}[!htbp]
\centering
\caption{All-input completeness audit at $\alpha=1.5$ versus baseline
(primary $\mathrm{FPR}=1\%$). $\Delta$recall is the mean paired change in
within-image subject recall, with equal image weights; complete counts are
images with every requested subject covered. All predefined eligible IDs
are retained without generated-face-count filtering.}
\label{tab:completeness-audit}
\footnotesize
\setlength{\tabcolsep}{2.5pt}
\renewcommand{\arraystretch}{1.15}
\begin{tabular}{llcccc}
\toprule
Backbone & Split & $n$ & $\Delta$recall [95\% CI] & Complete (B$\to$R) & $\Delta$complete [95\% CI] \\
\midrule
\WTwoCompletenessRows
\bottomrule
\end{tabular}
\end{table}

\paragraph{Results.} Recall and completeness have positive point estimates
in all ten panels (Table~\ref{tab:completeness-audit}); not all intervals
exclude zero. Qwen two-person recall increases by $0.052$--$0.057$ across
the three seeds. Respectively, $19/21/19$ images become complete and $3$
regress in each seed, giving net gains of $16/18/16$. On FLUX two-person,
$28$ become complete and $1$ regresses. On three--four-person, the
completeness interval crosses zero for Qwen and includes zero for FLUX.
Qwen's small-face recall and completeness effects also remain unresolved;
FLUX small-face recall increases for both scopes, but absolute completeness
remains low ($5/31$ and $6/31$ versus $2/31$).

\begin{table}[!htbp]
\centering
\caption{Unconditional assigned-identity score and paired transitions.
New/lost complete counts are images; new/lost coverage counts are subject
slots. Positive net effects do not exclude individual regressions.}
\label{tab:completeness-identity}
\footnotesize
\setlength{\tabcolsep}{4pt}
\begin{tabular}{llccc}
\toprule
Backbone & Split & $\Delta U$ [95\% CI] & New/lost complete & New/lost coverage \\
\midrule
\WTwoIdentityRows
\bottomrule
\end{tabular}
\end{table}

The assigned-identity change is positive with intervals above zero in all
ten panels (Table~\ref{tab:completeness-identity}), supporting improved
identity retention without face-count conditioning on these cohorts.
Individual coverage regressions remain. At the primary threshold, Qwen
three--four-person missing-face failures increase from $3$ to $6$ of $113$
slots, while low-similarity failures fall from $21$ to $14$ and confusion
from $4$ to $3$. A separate flag---at least two detected faces exceeding
$\tau$ for one reference---occurs in $15$ baseline and $16$ routed images
there; it is not a verified duplicate identity. Detector misses and actual
omissions cannot be distinguished by this audit.

\paragraph{Sensitivity and provenance.} On the six main two-/three--four-person
panels, recall and completeness point estimates remain positive at
$\mathrm{FPR}=0.5\%$ and $5\%$. Detection thresholds $0.35$ and $0.55$
were tested only on Qwen two-person S0 ($\Delta$recall $+0.052$, $+0.049$;
complete $136\to152$, $136\to151$). Pooled subject-weighted recall gives
$5/113=+0.044$ for Qwen three--four-person and $6/113=+0.053$ for FLUX,
versus the image-weighted $+0.048$ in both. Small-face has only $31$
reference impostor pairs, so $0.5\%$ and $1\%$ permit no passing pair and
yield the same threshold; they are not independent stability checks.
The v2 statistics script reconstructs $U$ from assignments and records
input hashes, sorted IDs, aggregation rules, and bootstrap settings. It
supersedes an earlier summary that mixed best-match and assigned scores;
the legacy file is preserved.

\paragraph{Backend-pipeline sensitivity.} FaceNet and AdaFace each fail to
extract a reference face in two of the $194$ Qwen S0 samples. We therefore
report the same $192$-image intersection separately, not as a complete
benchmark replication (Table~\ref{tab:completeness-backends}). FaceNet's
initial run also had three GPU-memory failures; a retry resolves those
infrastructure failures but not the two reference-extraction failures. Both
alternative pipelines use RetinaFace/FaceRestoreHelper detection and
alignment, so this check changes more than the embedding network. Their
absolute scores and thresholds are not comparable to ArcFace's. On this
subset, both pipelines retain positive recall, completeness, and $U$
changes, with pointwise intervals above zero.

\begin{table}[!htbp]
\centering
\caption{Backend-pipeline sensitivity on Qwen two-person S0, $n=192/194$,
$\alpha=1.5$. Recall and completeness changes are percentage points (pp);
$U$ remains on its original scale. Each pipeline calibrates its own
threshold at $\mathrm{FPR}=1\%$.}
\label{tab:completeness-backends}
\scriptsize
\setlength{\tabcolsep}{3pt}
\begin{tabular}{lcccc}
\toprule
Pipeline & $\Delta$recall (pp) & Complete (B$\to$R) & $\Delta$complete (pp) & $\Delta U$ \\
\midrule
\WTwoBackendRows
\bottomrule
\end{tabular}
\end{table}

\paragraph{Strength sensitivity.} Table~\ref{tab:completeness-strength}
rescores existing Qwen outputs at four additional strengths on all $194$
two-person and $33$ three--four-person inputs. The two-person recall and
completeness point estimates increase across these strengths, whereas
three--four-person recall is non-monotonic. At $\alpha=2.5$, the latter
has five newly complete images and no regressions ($14\to19$); despite
the positive percentile-bootstrap interval, the exact two-sided McNemar
test gives $p=0.0625$. These small-sample results do not establish a
universally preferable strength, improved aesthetics, or multiplicity-adjusted
significance.

\begin{table}[!htbp]
\centering
\caption{Qwen strength sensitivity versus baseline at $\mathrm{FPR}=1\%$.
p2: $194$ two-person images; p3: $33$ three--four-person images. Changes
in recall and completeness are pp. Brackets are pointwise paired-bootstrap
$95\%$ CIs; $\alpha=1.5$ is in Table~\ref{tab:completeness-audit}.}
\label{tab:completeness-strength}
\scriptsize
\setlength{\tabcolsep}{2pt}
\begin{tabular}{llcccc}
\toprule
Split & $\alpha$ & $\Delta$recall (pp) & Complete (B$\to$R) & $\Delta$complete (pp) & $\Delta U$ \\
\midrule
\WTwoStrengthRows
\bottomrule
\end{tabular}
\end{table}

The same existing-output audit at $\alpha=2$ on FLUX retains all $194/33$
inputs and exactly reproduces the baseline calibration thresholds
(Table~\ref{tab:completeness-flux-strength}). Two-person completeness has
$41$ gains and one regression; three--four-person completeness has eight
gains and no regressions (exact two-sided McNemar $p=0.0078125$ for the
latter). These are within-backbone strength checks, not cross-backbone
comparisons or evidence that the higher strength improves aesthetics.

\begin{table}[!htbp]
\centering
\caption{FLUX strength sensitivity at $\alpha=2$ versus baseline,
$\mathrm{FPR}=1\%$, with all predefined eligible inputs retained.
Recall and completeness changes are pp; brackets are pointwise $95\%$ CIs.}
\label{tab:completeness-flux-strength}
\scriptsize
\setlength{\tabcolsep}{3pt}
\begin{tabular}{lccccc}
\toprule
Split & $n$ & $\Delta$recall (pp) & Complete (B$\to$R) & $\Delta$complete (pp) & $\Delta U$ \\
\midrule
\WTwoFluxStrengthRows
\bottomrule
\end{tabular}
\end{table}

\paragraph{Quality and completeness on identical samples.}
Table~\ref{tab:completeness-quality} pairs the archived, untrimmed AES
scores with recall and $U$ on the same IDs, using the intersection with
valid AES in baseline and every tested strength within each backbone and
split. These AES-eligible cohorts are distinct from the all-input cohorts
above; the original calibration thresholds are held fixed. Stronger Qwen
routing shows negative AES intervals at $\alpha\geq2$ for two-person and
$\alpha\geq1.75$ for three--four-person images. FLUX three--four-person
AES decreases at both tested strengths, whereas its two-person intervals
cross zero. Thus identity retention and aesthetic quality need not improve
together. Intervals crossing zero do not establish aesthetic equivalence,
non-inferiority, or Pareto dominance.

\begin{table}[!htbp]
\centering
\caption{Paired AES and completeness changes versus baseline on the same
AES-eligible, across-strength common IDs. p2 denotes two-person and p3
three--four-person images. Recall changes are pp at $\mathrm{FPR}=1\%$;
AES and $U$ retain their original scales. Brackets are pointwise, untrimmed
paired-bootstrap $95\%$ CIs ($10{,}000$ image resamples, PCG64 seed
$20260818$), without multiplicity correction.}
\label{tab:completeness-quality}
\scriptsize
\setlength{\tabcolsep}{2pt}
\begin{tabular}{lllcccc}
\toprule
Backbone & Split & $\alpha$ & $n$ & $\Delta$AES & $\Delta$recall (pp) & $\Delta U$ \\
\midrule
\WTwoQualityRows
\bottomrule
\end{tabular}
\end{table}

A stricter intersection requiring all six quality measures (AES, CLIP-I,
CLIP-T, reference/ground-truth face similarity, and CP) retains only
$164/20$ Qwen and $169/24$ FLUX p2/p3 images. Face similarities and CP
average three backends only when all are available; missing values are not
imputed. Their changes have positive pointwise intervals on these smaller
cohorts, but AES conclusions are eligibility-sensitive: FLUX p2 at
$\alpha=1.5$ changes by $-0.023$ [$-0.045,-0.003$] on $169$ images, versus
$-0.015$ [$-0.035,+0.005$] on $194$. These face similarities are not
XVerseBench ID/IP scores. The archive retains metric-specific and joint
cohorts, verifies per-sample raw/merged agreement and current staging/output
byte identity, and checks source/data hashes before and after analysis.
This establishes current archive consistency, not historical generation or
evaluator-weight provenance.

\paragraph{Calibration diagnostics.} Re-extracting the reference
impostor distributions for Qwen two-person S0, three--four-person, and
small-face reproduces every saved threshold exactly. Their primary
thresholds are $0.3159$, $0.1662$, and $0.1902$, based on $194$, $141$, and
$31$ within-sample impostor pairs, respectively. The archived diagnostics
include raw similarities and $40$-bin histograms on $[-1,1]$ for impostors
and assigned generated-reference pairs, retaining negative similarities
and recording unassigned slots separately. Assigned pairs are
selection-dependent, not ground-truth genuine pairs; these diagnostics do
not rule out reference-to-generation domain shift or independently validate
the target false-positive rate on generated faces.

\paragraph{Discordant-case inspection.} A deterministic, regression-first
selection yields $20$ unique pairs from $117$ eligible discordant cases
($12$ completeness regressions and $8$ improvements). Non-blinded
AI-assisted inspection finds clear foreground face-visibility or subject-count
loss in two regressions; the other ten show no obvious such loss. None of
the eight improvements visibly restores an absent person. One improved
FLUX three--four-person case contains five visible people in both arms,
illustrating that requested-identity coverage is not exact-count accuracy.
Image hashes, selection rules, and descriptive observations are archived.
This targeted inspection is neither a random sample nor a human identity
study: its counts are not population rates and do not identify the cause
of embedding-score changes.

\section{Mass-Matched Key-Scope Control}
\label{sec:mass-matched}

\paragraph{Protocol.} Equal $\log\alpha$ on different key sets does not inject
equal attention mass, so the equal-$\alpha$ key-scope comparison in
Appendix~\ref{sec:key-scope-paired} confounds scope content with scope mass.
We therefore regenerate three arms under one pinned two-person protocol:
face-local routing at $\alpha=1.5$, fixed whole-reference routing at
$\alpha=1.5$, and a mass-matched whole-reference arm $D$. Writing $F_j$ and
$W_j$ for the unnormalized face and total mass of reference $j$ at a given
target query and head, $D$ scales whole-reference keys by
$1+(\alpha-1)F_j/W_j$. At these fixed logits, the normalized reference
totals equal those obtained by applying the face-local rule to the same
logits, while the selected scope remains whole-reference. Reference sets are
disjoint, so the match holds per reference. Each arm can subsequently follow
a different trajectory; this construction does not force their realized
attention statistics to agree throughout generation. This protocol regenerates all three arms and is
not pooled with the historical runs reported elsewhere; absolute values are
therefore not comparable across protocols, only within this table.

Paired statistics follow Appendix~\ref{sec:key-scope-paired}: exact common IDs,
untrimmed per-sample means over ArcFace, FaceNet, and AdaFace, percentile
bootstrap 95\% intervals (10{,}000 replicates) and two-sided sign-flip tests
(100{,}000 replicates, seed 20260913). Common-ID counts are 193 for Qwen and
194 for FLUX; CP denominators are smaller where a backend emits no CP.

\begin{table}[ht]
\centering
\caption{Mass-matched key-scope control on the two-person split under one
pinned protocol. Upper block: arm means. Lower block: paired deltas with 95\%
intervals. Positive $\Delta\copygeo$ is a cost. Intervals crossing zero are
unresolved and are not equivalence claims.}
\label{tab:mass-matched}
\small
\setlength{\tabcolsep}{4pt}
\begin{tabular}{llccc}
\toprule
Backbone & Arm & $\simref$ & $\simgt$ & $\copygeo$ \\
\midrule
\backbone{} & face-local ($\alpha=1.5$) & 0.5945 & 0.4147 & 0.2165 \\
\backbone{} & whole-reference ($\alpha=1.5$) & 0.6033 & 0.4190 & 0.2232 \\
\backbone{} & $D$ (mass-matched) & 0.5920 & 0.4133 & 0.2146 \\
\midrule
\fluxbackbone{} & face-local ($\alpha=1.5$) & 0.4770 & 0.3719 & 0.1208 \\
\fluxbackbone{} & whole-reference ($\alpha=1.5$) & 0.4853 & 0.3794 & 0.1232 \\
\fluxbackbone{} & $D$ (mass-matched) & 0.4743 & 0.3709 & 0.1183 \\
\bottomrule
\end{tabular}

\vspace{0.6em}

\begin{tabular}{lllccc}
\toprule
Backbone & Contrast & Metric & $n$ & $\Delta$ [95\% CI] & $p$ \\
\midrule
\backbone{} & whole $-$ face & $\Delta\simref$ & 193 & $+0.0088$ [$+0.0013,+0.0166$] & 0.0254 \\
\backbone{} & whole $-$ face & $\Delta\simgt$ & 193 & $+0.0043$ [$-0.0008,+0.0094$] & 0.1000 \\
\backbone{} & whole $-$ face & $\Delta\copygeo$ & 186 & $+0.0082$ [$+0.0009,+0.0157$] & 0.0322 \\
\midrule
\backbone{} & $D$ $-$ face & $\Delta\simref$ & 193 & $-0.0025$ [$-0.0068,+0.0018$] & 0.2550 \\
\backbone{} & $D$ $-$ face & $\Delta\simgt$ & 193 & $-0.0014$ [$-0.0053,+0.0022$] & 0.4618 \\
\backbone{} & $D$ $-$ face & $\Delta\copygeo$ & 186 & $-0.0026$ [$-0.0068,+0.0016$] & 0.2248 \\
\midrule
\backbone{} & whole $-$ $D$ & $\Delta\simref$ & 193 & $+0.0113$ [$+0.0039,+0.0191$] & 0.0028 \\
\backbone{} & whole $-$ $D$ & $\Delta\simgt$ & 193 & $+0.0057$ [$+0.0010,+0.0103$] & 0.0166 \\
\backbone{} & whole $-$ $D$ & $\Delta\copygeo$ & 185 & $+0.0111$ [$+0.0035,+0.0192$] & 0.0048 \\
\midrule
\fluxbackbone{} & whole $-$ face & $\Delta\simref$ & 194 & $+0.0083$ [$+0.0034,+0.0136$] & 0.0016 \\
\fluxbackbone{} & whole $-$ face & $\Delta\simgt$ & 194 & $+0.0075$ [$+0.0033,+0.0118$] & 0.0006 \\
\fluxbackbone{} & whole $-$ face & $\Delta\copygeo$ & 178 & $+0.0026$ [$-0.0021,+0.0072$] & 0.2813 \\
\midrule
\fluxbackbone{} & $D$ $-$ face & $\Delta\simref$ & 194 & $-0.0027$ [$-0.0058,+0.0003$] & 0.0768 \\
\fluxbackbone{} & $D$ $-$ face & $\Delta\simgt$ & 194 & $-0.0010$ [$-0.0035,+0.0016$] & 0.4469 \\
\fluxbackbone{} & $D$ $-$ face & $\Delta\copygeo$ & 178 & $-0.0027$ [$-0.0060,+0.0006$] & 0.1132 \\
\midrule
\fluxbackbone{} & whole $-$ $D$ & $\Delta\simref$ & 194 & $+0.0111$ [$+0.0065,+0.0159$] & 0.00002 \\
\fluxbackbone{} & whole $-$ $D$ & $\Delta\simgt$ & 194 & $+0.0085$ [$+0.0047,+0.0124$] & 0.00002 \\
\fluxbackbone{} & whole $-$ $D$ & $\Delta\copygeo$ & 179 & $+0.0049$ [$+0.0004,+0.0094$] & 0.0388 \\
\bottomrule
\end{tabular}
\end{table}

\paragraph{Reading.} Table~\ref{tab:mass-matched} shows that the
equal-$\alpha$ whole-reference identity advantage
reproduces under this protocol on both backbones, and the Qwen CP cost of
whole-reference routing reproduces as well. After mass matching,
against $D$, face-local routing shows no resolved identity or CP difference on
either backbone, while whole-reference routing at fixed $\alpha$ retains a
resolved increase over $D$ on all three metrics for both backbones, including
the CP cost. These results identify injected reference mass as an important
confound in the equal-$\alpha$ comparison; they do not isolate the identity
contribution of non-face tokens or establish scope equivalence.

\paragraph{What this does not show.} An unresolved interval is not evidence of
equivalence; we pre-specified no equivalence margin, and these intervals are
pointwise and uncorrected for the multiple contrasts in this table. $D$
equalizes attention mass, not resulting identity similarity, so it does not
answer what CP face-local routing would pay at matched $\simref$. Appendix~\ref{sec:matched-similarity-app}
compares $\simgt$ and CP at matched $\simref$. Within the swept range, neither
$D$ nor whole-reference routing differs resolvably from the face-local curve
after Bonferroni correction. An earlier variant that
boosted only face keys to match whole-reference totals (arm $C$) failed its
generation guards and is excluded from all inference here.

\paragraph{Preference-proxy reading of the same arms.}
The FLUX arms are also scored with a learned human-preference reward that
never sees the reference images, and therefore lies outside the face-embedding
space that defines \simref{} and \copygeo{}
(Appendix~\ref{sec:preference-proxy}). The preference gap follows the same
pattern as identity and CP: face-local routing scores above fixed
whole-reference routing by $+0.2033$ $[+0.0777,+0.3389]$, but against $D$ the
contrast is unresolved ($+0.0129$ $[-0.0417,+0.0756]$) while whole-reference
routing scores lower ($-0.1903$ $[-0.3114,-0.0773]$). This attenuation is
consistent with injected mass contributing to the equal-strength reward gap;
it does not exclude a role for scope content. This reward is a proxy rather
than a human study, and this pinned protocol
regenerates only the three routed arms, so it carries no unrouted baseline of
its own; the separately scored cohorts that do include one rank every routed
arm below it. See Appendix~\ref{sec:preference-proxy} for both caveats in
full.

\section{Learned Preference Proxy}
\label{sec:preference-proxy}

\paragraph{Protocol.} Both \copygeo{} and \simref{} are built from the same
face-embedding space, so they cannot by themselves establish that the cost of
routing is visible outside that space. We therefore score the \fluxbackbone{}
arms with HPSv3~\citep{hpsv3}, a learned wide-spectrum human-preference
reward. The scorer receives the complete generated image and its original
generation prompt and never sees the reference images, so it is independent of
the embeddings that define \simref{} and \copygeo{}. We report raw reward
\(\mu\) (higher is preferred) and paired contrasts over common sample IDs,
with percentile bootstrap 95\% intervals (5{,}000 replicates, seed 1729,
pointwise and uncorrected). Images and prompts are deduplicated by content
before scoring. Cohorts are scored and compared only within themselves;
absolute values are not comparable across cohorts or protocols.

\begin{table}[ht]
\centering
\caption{HPSv3 arm means on \fluxbackbone{}. Higher is preferred. Values are
raw reward, not a rating on a fixed scale and not a human vote share.}
\label{tab:preference-arms}
\small
\setlength{\tabcolsep}{4pt}
\begin{tabular}{llcc}
\toprule
Cohort & Arm & \(n\) & \(\mu\) \\
\midrule
two-person & unrouted baseline & 194 & 14.6012 \\
two-person & face-local (\(\alpha=1.5\)) & 194 & 14.5240 \\
two-person & face-local (\(\alpha=2.0\)) & 194 & 14.4520 \\
two-person & whole-reference (\(\alpha=1.5\)) & 194 & 14.3400 \\
two-person & whole-reference (\(\alpha=2.0\)) & 194 & 14.1349 \\
\midrule
three-/four-person & unrouted baseline & 33 & 14.9782 \\
three-/four-person & face-local (\(\alpha=1.5\)) & 33 & 14.9597 \\
three-/four-person & face-local (\(\alpha=2.0\)) & 33 & 14.6665 \\
three-/four-person & whole-reference (\(\alpha=1.5\)) & 33 & 14.7439 \\
three-/four-person & whole-reference (\(\alpha=2.0\)) & 33 & 14.4949 \\
\midrule
small-face & unrouted baseline & 33 & 16.0019 \\
small-face & face-local (\(\alpha=1.5\)) & 33 & 15.9801 \\
small-face & whole-reference (\(\alpha=1.5\)) & 33 & 15.8609 \\
small-face & cropped references & 32 & 15.9093 \\
\midrule
pinned two-person (Appendix~\ref{sec:mass-matched}) & face-local & 194 & 14.5357 \\
pinned two-person (Appendix~\ref{sec:mass-matched}) & whole-reference & 194 & 14.3325 \\
pinned two-person (Appendix~\ref{sec:mass-matched}) & \(D\) (mass-matched) & 194 & 14.5228 \\
\bottomrule
\end{tabular}
\end{table}

\begin{table}[ht]
\centering
\caption{Paired HPSv3 contrasts within cohort, over common sample IDs, with
percentile bootstrap 95\% intervals (5{,}000 replicates, seed 1729). A positive
baseline-minus-arm value is a preference cost of routing. Win counts are strict
numeric comparisons of the reward without perceptual calibration. Intervals are
pointwise and uncorrected, and an interval spanning zero is an unresolved
contrast, not evidence of equivalence.}
\label{tab:preference-paired}
\small
\setlength{\tabcolsep}{4pt}
\begin{tabular}{lllcc}
\toprule
Cohort & Contrast & \(n\) & \(\Delta\) [95\% CI] & wins \\
\midrule
two-person & baseline \(-\) face (\(\alpha=1.5\)) & 194 & \(+0.0773\) [\(-0.0095,+0.1652\)] & 112/82 \\
two-person & baseline \(-\) whole (\(\alpha=1.5\)) & 194 & \(+0.2612\) [\(+0.1372,+0.3922\)] & 121/73 \\
two-person & baseline \(-\) face (\(\alpha=2.0\)) & 194 & \(+0.1492\) [\(+0.0391,+0.2572\)] & 120/74 \\
two-person & baseline \(-\) whole (\(\alpha=2.0\)) & 194 & \(+0.4663\) [\(+0.3116,+0.6309\)] & 132/62 \\
two-person & face \(-\) whole (\(\alpha=1.5\)) & 194 & \(+0.1839\) [\(+0.0632,+0.3132\)] & 116/78 \\
two-person & face \(-\) whole (\(\alpha=2.0\)) & 194 & \(+0.3171\) [\(+0.1734,+0.4716\)] & 121/73 \\
\midrule
three-/four-person & baseline \(-\) face (\(\alpha=1.5\)) & 33 & \(+0.0185\) [\(-0.2400,+0.2388\)] & 21/12 \\
three-/four-person & baseline \(-\) whole (\(\alpha=1.5\)) & 33 & \(+0.2343\) [\(+0.0047,+0.4754\)] & 21/12 \\
three-/four-person & baseline \(-\) face (\(\alpha=2.0\)) & 33 & \(+0.3117\) [\(+0.0686,+0.5976\)] & 23/10 \\
three-/four-person & baseline \(-\) whole (\(\alpha=2.0\)) & 33 & \(+0.4833\) [\(+0.1820,+0.8178\)] & 24/9 \\
three-/four-person & face \(-\) whole (\(\alpha=1.5\)) & 33 & \(+0.2158\) [\(-0.0139,+0.5095\)] & 21/12 \\
three-/four-person & face \(-\) whole (\(\alpha=2.0\)) & 33 & \(+0.1716\) [\(-0.1307,+0.4999\)] & 17/16 \\
\midrule
small-face & baseline \(-\) face (\(\alpha=1.5\)) & 33 & \(+0.0218\) [\(-0.0353,+0.0821\)] & 20/13 \\
small-face & baseline \(-\) whole (\(\alpha=1.5\)) & 33 & \(+0.1410\) [\(-0.0001,+0.3586\)] & 21/12 \\
small-face & face \(-\) whole (\(\alpha=1.5\)) & 33 & \(+0.1192\) [\(-0.0341,+0.3279\)] & 20/13 \\
small-face & face \(-\) cropped references & 32 & \(+0.0393\) [\(-0.2344,+0.2885\)] & 21/11 \\
\midrule
pinned two-person & face \(-\) whole & 194 & \(+0.2033\) [\(+0.0777,+0.3389\)] & 113/81 \\
pinned two-person & face \(-\) \(D\) & 194 & \(+0.0129\) [\(-0.0417,+0.0756\)] & 96/98 \\
pinned two-person & whole \(-\) \(D\) & 194 & \(-0.1903\) [\(-0.3114,-0.0773\)] & 87/107 \\
\bottomrule
\end{tabular}
\end{table}

\paragraph{Results.} At matched strength, face-local routing has higher
mean HPSv3 reward than whole-reference routing in every tested cohort
(Tables~\ref{tab:preference-arms} and~\ref{tab:preference-paired}). The direct
paired difference is resolved on P2 at both strengths ($+0.1839$ at
$\alpha=1.5$ and $+0.3171$ at $\alpha=2.0$) and under the pinned protocol
($+0.2033$); the P3 and small-face intervals span zero. Under mass matching,
face-local minus $D$ is unresolved, while fixed whole-reference routing
scores below $D$. This pattern is consistent with injected reference mass
contributing to the equal-strength preference gap.

The unrouted baseline has higher mean reward than each routed arm in all
three cohorts that include it. The baseline difference is resolved for
whole-reference routing on P2 and P3 and for face-local routing at
$\alpha=2.0$, while the face-local $\alpha=1.5$ intervals span zero on
all three cohorts. Whole-reference routing's small-face interval also spans
zero. On P2, the baseline-minus-arm gap increases from $+0.0773$ to
$+0.1492$ for face-local routing and from $+0.2612$ to $+0.4663$ for
whole-reference routing when $\alpha$ increases from $1.5$ to $2.0$.

The FLUX small-face reward cohort contains 33 images (32 for the crop
contrast), distinct from the 49-example Qwen identity summary in
Figure~\ref{fig:smallface-vs-p2}. Face-local routing differs from baseline
by $-0.0218$ and exceeds cropped references by $+0.0393$; both paired
intervals span zero.

\paragraph{Interpretation.} HPSv3 provides a complementary image--prompt
preference score, not a human vote or a direct measure of identity retention,
background transfer, or aesthetics. These single-seed FLUX results use
pointwise, uncorrected intervals; repeated identities across samples may
reduce the effective sample size. Scoring at roughly $448\times448$ may also
limit sensitivity to fine facial detail. The measured reward differences
therefore describe the tested image--prompt preference trade-off, with
perceptual effects left to direct human evaluation.

\section{Appearance-Based Reference-Preference Audit}
\label{sec:appearance-copy-audit}

CP and identity similarity share recognition embeddings. We therefore repeat
the reference-preference contrast with two hand-designed appearance
descriptors. This changes the measurement of appearance, but not every stage
of detection and matching.

\paragraph{Protocol.}
SCRFD detection and ArcFace-based reference assignment follow
Appendix~\ref{sec:position-binding-audit}. Assigned faces are warped to
$112\times112$ grayscale crops by a five-point similarity transform, removing
scale, in-plane rotation, and translation. We compute zero-mean normalized
cross-correlation (intensity) and cosine similarity of a dense
$7\times7\times9$ gradient-orientation histogram (texture). The descriptors
have no trained weights; the upstream detector and identity assignment do.
Reference preference is
\begin{equation}
 \rho_d=\frac{d(g,t)-d(g,r)}{d(g,t)+d(g,r)},\qquad
 d(a,b)=1-\operatorname{sim}(a,b).
\end{equation}
We use 10,000 paired-bootstrap resamples with analysis seed 20260918.

\paragraph{Results.}
On 187 common Qwen two-person examples, texture preference increases from
$0.0789$ to $0.0925$: $\Delta=+0.0137$ $[0.0053,0.0220]$.
Intensity preference changes from $0.0461$ to $0.0566$, with an unresolved
contrast of $+0.0105$ $[-0.0001,0.0219]$. Texture similarity to the reference
increases by $0.0074$ $[0.0031,0.0118]$. Changes in ground-truth similarity
are unresolved in both channels ($+0.0006$ and $-0.0078$).
On the three-/four-person split ($n=26$), texture preference increases by
$0.0256$ $[0.0040,0.0488]$, from $0.1132$ to $0.1388$, and texture reference
similarity rises by $0.0111$ $[0.0036,0.0186]$. All intensity contrasts remain
unresolved.

\paragraph{Interpretation.}
The texture result supplies evidence of increased reference preference beyond
the recognition descriptor used by CP. It does not make the audit fully
embedding-independent, establish literal copying, or identify sharpening as
the cause. Magnitudes from different descriptors are not directly comparable,
and intervals spanning zero do not establish unchanged appearance. Together
with the geometry diagnostic, these results qualify the identity gain with a
measured appearance cost rather than certifying that copying is absent.

\section{Pre-Bias Face-Key Attention-Mass Diagnostic}
\label{sec:baseline-face-mass}

Equation~\ref{eq:face-mass} describes a fixed-logit operation. To locate its
operating regime, we instrument the 40-step Qwen editor on 24 two-person
examples at $\alpha=1.5$, without a mass cap. At each attention operation,
the logger computes the pre-bias face-key mass $S$ and its analytical
uncapped transformation $S'$. Crucially, the inference trajectory already
contains routing in earlier operations. These measurements are not an
independent unrouted baseline trajectory paired with a routed trajectory.

For each of the 60 transformer layers, the saved diagnostic averages over
heads, target-query rows, and denoising steps, yielding 1,440 sample--layer
cells. The recorded $S'$ averages the row-wise transformation; it is not the
transformation of a layer-averaged $S$, nor a separately measured output mass.
An implementation guard at numerically saturated rows can slightly alter the
applied offset. The legacy step field in these summaries is not a resolved
denoising-step index, so no step-specific distribution is inferred.

\begin{table}[htbp]
\centering
\small
\caption{Pre-bias mass and its analytical transformation along the routed
Qwen trajectory. Values are percentages of attention mass; each observation
is a sample--layer mean pooled over denoising steps.}
\label{tab:baseline-face-mass}
\begin{tabular}{lrrrrr}
\toprule
Quantity & Mean & Q1 & Median & Q3 & Max \\
\midrule
Pre-bias $S$ & 1.655 & 0.867 & 1.417 & 2.219 & 7.446 \\
Analytical $S'$ & 2.303 & 1.222 & 1.998 & 3.056 & 9.970 \\
$S'-S$ & 0.648 & 0.360 & 0.576 & 0.863 & 2.524 \\
\bottomrule
\end{tabular}
\end{table}

Table~\ref{tab:baseline-face-mass} summarizes the distribution. The median pre-bias mass is $1.42\%$, with interquartile range
$[0.87\%,2.22\%]$. At $\alpha=1.5$, the analytical transformed mass has
median $2.00\%$; the median increase is $0.58$ percentage points. The increase
is at least $0.5$ percentage points in $57.6\%$ of cells and at least $25\%$
relative to pre-bias mass in $99.4\%$. These descriptive summaries show that
the offset changes mass at the observed operating points. Cells share inputs
and layers, so they are not independent benchmark samples. A separate
unrouted run with step-resolved logging is still needed to characterize the
baseline distribution; the present diagnostic
neither supplies that distribution nor identifies the layers or steps causing
the final identity gain.

\section{Text-Key Pathway Control}
\label{sec:text-key-control}

\paragraph{Question and protocol.}
This diagnostic tests whether the identity gain follows from perturbing any
conditioning pathway or specifically from increasing access to reference-face
evidence. We retain the 40-step Qwen two-person protocol, all 194 inputs, seed
S0, $\alpha=1.5$, target-image queries, model weights, and input images. The
control changes only the biased key set: instead of adding $\log\alpha$ to
reference-face keys, it adds the same offset to all text-token keys. It is a
mechanistic negative control, not a task-matched competing method.

We intersect exact common sample IDs, compute untrimmed paired changes, and
use 10{,}000 percentile-bootstrap replicates with analysis seed 20260818.
Identity values average ArcFace, FaceNet, and AdaFace per sample. The CP entry
below is explicitly ArcFace-only; other quality metrics are paired
per-image evaluator outputs.

\begin{table}[ht]
\centering
\caption{Pathway control on the MultiID-Bench two-person split. Each cell is
the paired mean change from the same unrouted baseline with a 95\% bootstrap
interval. Identity and quality metrics use $n=194$; ArcFace CP uses $n=178$
for text-key routing and $n=180$ for reference-face routing. Positive CP is a
cost. Intervals crossing zero are unresolved.}
\label{tab:text-key-control}
\small
\setlength{\tabcolsep}{5pt}
\renewcommand{\arraystretch}{1.15}
\begin{tabular}{llrc}
\toprule
Biased keys & Metric & $n$ & $\Delta$ [95\% CI] \\
\midrule
Text tokens & $\simref$ & 194 & $-0.0475$ [$-0.0574,-0.0373$] \\
 & $\simgt$ & 194 & $-0.0215$ [$-0.0282,-0.0149$] \\
 & ArcFace CP & 178 & $-0.0374$ [$-0.0468,-0.0283$] \\
 & AES & 194 & $+0.0370$ [$+0.0027,+0.0722$] \\
 & CLIP-I & 194 & $-0.0023$ [$-0.0058,+0.0012$] \\
 & CLIP-T & 194 & $+0.0004$ [$-0.0012,+0.0019$] \\
\midrule
Reference-face tokens & $\simref$ & 194 & $+0.0451$ [$+0.0384,+0.0521$] \\
 & $\simgt$ & 194 & $+0.0262$ [$+0.0211,+0.0313$] \\
 & ArcFace CP & 180 & $+0.0319$ [$+0.0252,+0.0387$] \\
 & AES & 194 & $-0.0214$ [$-0.0465,+0.0035$] \\
 & CLIP-I & 194 & $+0.0043$ [$+0.0016,+0.0072$] \\
 & CLIP-T & 194 & $+0.0008$ [$-0.0003,+0.0019$] \\
\bottomrule
\end{tabular}
\end{table}

\paragraph{Reading.}
Text-key routing reverses both identity effects (Table~\ref{tab:text-key-control}): its $\simref$ and $\simgt$
intervals lie below zero, while the corresponding reference-face intervals lie
above zero. The text control also lowers ArcFace CP, consistent with weaker
reference preference, and slightly raises AES; its CLIP changes are unresolved.
Thus, under the tested protocol, a positive logit offset is not generically
identity-improving. The result supports pathway specificity of the reference
access intervention, rather than the stronger claim that insufficient
reference access is the only cause of identity drift.

\paragraph{Scope.}
Equal $\log\alpha$ does not equalize injected attention mass across text and
face key sets, whose cardinalities and learned roles differ. This control
therefore isolates the destination of the same scalar intervention, not a
mass-matched text-versus-face comparison. It also uses one backbone, the
two-person split, and one fixed generation seed; we do not claim that text-key
routing must reduce identity under every architecture or prompt distribution.

\section{Exploratory Single-Person Video Extension}
\label{sec:h3-extension}

This study asks whether reference-face reweighting can also help a frozen
image-to-video model retain a single identity. It uses MiniMax-H3's FL2VA
variant~\citep{minimaxh3}, not either image backbone. The video intervention
is trajectory-guided and requires two passes, so it is not a direct transfer
of the image method's all-target query rule.

\subsection{Two-Pass Routing Protocol}

For each conditioning image, an unmodified generation supplies a baseline
video. SCRFD detections are assigned to conditioning identities using ArcFace;
missing track positions are interpolated, the trajectory is smoothed, and
coordinates are resampled onto the latent temporal grid. A second generation
reuses the input, prompt, and seed, but adds $\log1.5$ from target-video queries
inside the baseline face trajectory to the corresponding conditioning-frame
face keys. The full conditioning image remains available.

The token layout contains text, conditioning video, target audio, and target
video streams. Routing acts only on the selected target-video queries and
conditioning-face keys. The recorded key-box margin ratio is $0.15$ and the
query-track margin ratio is $0.35$; the offset is constant across transformer
layers and generated frames, starting at frame 1. Text, audio, and non-face
video queries receive no direct bias. The baseline trajectory can diverge
from the second generation, so spatial restriction does not guarantee that
biased queries continue to follow the generated face. The model is
guidance-distilled and has no separate negative CFG pass in this protocol.

We evaluate ten single-person inputs with seed 42. Each video has 124 frames
at 24 fps (approximately 5.17 seconds, from a requested duration of 5 seconds).
Portrait and landscape outputs use $512\times768$ and $768\times512$
canvases, respectively, with aspect-preserving containment and black padding.
The prompt deliberately keeps the face visible; it does not test arbitrary
head motion, occlusion, or scene changes:
\begin{quote}\small
A continuous full-body, front-facing shot. The person walks straight forward
toward the camera at a relaxed, natural pace, with a gentle natural smile and
relaxed arm swings. The person keeps facing the camera for the entire video;
the full face, both eyes, and facial features remain clearly visible at all
times. The person never turns around, turns sideways, looks away, or leaves
the frame. The camera smoothly tracks backward at the same speed, keeping
the person's head and face centered and fully inside the frame while
maintaining a stable full-body composition and consistent scale. Preserve
the person's identity, hairstyle, clothing, and the original setting. Smooth
realistic motion, stable framing, no cuts.
\end{quote}
The recorded runtime uses Python 3.10, PyTorch 2.10 with CUDA 12.8, a
Diffusers 0.41 development build, and H100 GPUs. The two-pass adaptation
incurs an additional baseline generation and face-tracking stage; no
controlled video runtime comparison is available.

\subsection{Evaluation and Results}

We evaluate every generated frame with zero-based indices 1--123, excluding
the conditioning frame 0. The 20 single-person videos therefore contribute
2,460 evaluated frames, but the independent comparison unit is the paired
input video, not the frame. Evaluation uses SCRFD (\texttt{det\_10g},
$640^2$ detector input, threshold $0.5$) and ArcFace
(\texttt{buffalo\_l/w600k\_r50}). Per-frame Hungarian assignment uses no
identity-similarity acceptance threshold and no evaluation-time temporal
tracking. Identity is averaged over valid assigned faces and frames within
each video, then equally across videos. Both arms have 100\% valid-face
coverage and face-count accuracy on the single-person cohort.

\begin{table}[htbp]
\centering
\small
\caption{Descriptive identity results on ten paired single-person H3 inputs.
Last-frame identity evaluates frame 123 only, not a final temporal window.
Counts of improvements refer to paired inputs, not individual frames.}
\label{tab:h3-single}
\begin{tabular}{lrrrr}
\toprule
Metric & Baseline & Routed & Mean change & Improved pairs \\
\midrule
Video-mean ArcFace & 0.3752 & 0.4019 & $+0.0268$ & 9/10 \\
Last-frame ArcFace & 0.3257 & 0.3690 & $+0.0434$ & 8/10 \\
\bottomrule
\end{tabular}
\end{table}

Video-averaged identity rises by $0.0268$, with nine positive paired changes;
last-frame identity rises by $0.0434$, with eight positive changes
(Table~\ref{tab:h3-single}). Table~\ref{tab:h3-pairs} exposes the variation:
one input loses average identity, and two lose last-frame identity despite
positive video means. No inferential claim is based on treating the 2,460
frames as independent samples.

\begin{table}[htbp]
\centering
\small
\caption{Per-input H3 identity changes, routed minus baseline. Anonymous IDs
index the ten single-person inputs; no sample is removed from the summary.}
\label{tab:h3-pairs}
\begin{tabular}{lrr}
\toprule
Input & Video-mean change & Last-frame change \\
\midrule
01 & $+0.0391$ & $+0.0721$ \\
02 & $+0.0316$ & $-0.0876$ \\
03 & $+0.0414$ & $+0.1155$ \\
04 & $+0.0214$ & $+0.0718$ \\
05 & $+0.0383$ & $+0.0362$ \\
06 & $+0.0231$ & $+0.0550$ \\
07 & $+0.0011$ & $-0.0176$ \\
08 & $-0.0231$ & $+0.0788$ \\
09 & $+0.0796$ & $+0.0888$ \\
10 & $+0.0153$ & $+0.0206$ \\
\bottomrule
\end{tabular}
\end{table}

\paragraph{Scope of the extension.}
These results describe single-person identity retention on ten H3 inputs
with one seed and face-visible prompts under the two-pass protocol. Motion,
temporal quality, prompt adherence, audio, and human preference remain
separate evaluation targets.

\section{Local MultiID-Bench System Comparisons}
\label{sec:multiid-systems}

Main-text Table~\ref{tab:main} reports fourteen configurations on each of the two-person and
three-/four-person splits. All entries come from our local evaluation
artifacts, not numbers transcribed from the cited papers. The same metric
names and aggregation rule align reporting, but do not make the inference
protocols or metric-valid sets identical. Each backbone's Base-to-Whole
comparison controls the backbone, prompt, references, and generation seed.
The appendix records the protocols, coverage, and provenance needed to
interpret the main comparison.

Table~\ref{tab:main} groups XVerse, MOSAIC, and WithAnyone as trained
personalization methods: their personalization components are learned beyond
backbone pretraining. PAF and the reference-bias variants operate without additional
personalization training; we include the unmodified backbones in this group
as reference points. All systems use pretrained backbones. Color highlighting
marks the best and second-best aggregates within each split and training group,
ranked before rounding.

\subsection{Generation Protocols}

\begin{table}[htbp]
\centering
\caption{Recorded local generation settings for Table~\ref{tab:main}.
The $\alpha=1.5$ Qwen and FLUX.2 Whole variants bias all reference VAE keys
from all target queries, without reference isolation. The primary seed is shown here; additional backbone seed tests
are reported separately. A shared seed number across different systems does
not imply matched latent noise or sampling trajectories.}
\label{tab:multiid-system-settings}
\small
\setlength{\tabcolsep}{4pt}
\begin{tabular}{lcccl}
\toprule
System & Backbone & Output & Steps / guidance & Seed \\
\midrule
XVerse & FLUX.1-dev & $1024^2$ & 28 / 3.5 & 42 \\
MOSAIC & FLUX.1-dev & $512^2$ & 28 / 3.5 & 42 \\
WithAnyone & FLUX.1-dev & $1024^2$ & 25 / 4.0 & 1234 \\
PAF variant & FLUX.1-dev & $1024^2$ & 28 / 3.5 & 42 \\
Qwen Base / Whole & Qwen-Image-Edit-2511 & $1024^2$ & 40 / 4.0 & See text \\
FLUX.2 Base / Whole & FLUX.2-klein-base-9B & $1024^2$ & 40 / 4.0 & 42 \\
\bottomrule
\end{tabular}
\end{table}

XVerse uses its released adapter, full RGB references, and deterministic
subject-word anchors. MOSAIC uses its released subject LoRA at scale $1.0$,
reference scale $0.9$, and official reference layout. This MultiID-Bench
MOSAIC run is $512^2$; it is distinct from the two MOSAIC configurations on
XVerseBench in Section~\ref{sec:xverse-generalization}. WithAnyone uses ID
and SigLIP weights of $0.5$. Seven of its two-person generation retries use
a fallback face-detection scale. The local FaceNet and AdaFace reference
helpers select the first detected reference face where upstream handling
can retain multiple detections. These compatibility changes preclude a
claim that all preprocessing exactly reproduces the official pipeline.
The primary Qwen seed is $1091359629774735$.

\paragraph{What the PAF comparison tests.}
We run the released FLUX.1-dev PAF variant~\citep{feng2025personalize},
not a full reproduction of every configuration in that paper. The source
revision is \texttt{30e3b773a7723e525551bba65b77e49f7328b61b}.
The recorded settings are $\tau=0.6$, $\gamma=1$, $\eta=1$, maximum sequence
length 512, concept processing enabled, and automatic perturbation disabled.
Reference-person masks are obtained with SAM3; baseline-person masks come
from previously generated FLUX.2 Base images. ArcFace Hungarian matching
associates references with baseline faces, and unique person instances must
cover at least $40\%$ of the corresponding face. Source masks are face-scale
aligned and translated, then intersected with baseline person segmentation.
No ground-truth image or ground-truth person position is used for generation.

This protocol gives PAF additional target-layout information from another
model's output. It evaluates a released training-free system under that
layout policy, not a same-input or same-backbone comparison with the \method{} variants.
Its measured identity scores are lower than the routed backbones' in this
run, but the contribution of backbone, preprocessing, layout extraction,
and algorithm cannot be separated by these aggregates. Output person counts
can differ from the requests; evaluation success alone does not measure
count correctness or attribute all failures to PAF itself.

\subsection{Metric Sources, Denominators, and Missing Values}

For each identity metric, encoder-level collected scores are pooled before
applying the evaluator's $1.5\times\mathrm{IQR}$ filter. The table uses
\texttt{average.sim\_ori.mean}, \texttt{average.sim\_ref.mean},
\texttt{average.copy\_geo.mean}, and
\texttt{average.non\_matched\_ori.mean}. The last is Bld: non-matched
\emph{ground-truth} identity similarity, not the wrong-reference score
\texttt{non\_matched\_ref}. CLIP-I, CLIP-T, and Aesthetic are the corresponding
filtered general means; FID is a separately computed set-level statistic.
The anatomy field is a placeholder and is not reported. CP measures relative
embedding-space reference preference, not a literal copy rate.

\begin{table}[htbp]
\centering
\caption{Supplementary FID and CP availability. A/F/D denote ArcFace, FaceNet, and AdaFace. Counts are samples per encoder before IQR filtering, not faces or independent replicates. FID uses the available evaluation images; the small three-/four-person split makes its estimates unstable.}
\label{tab:multiid-coverage}
\small
\begin{tabular}{lcccc}
\toprule
& \multicolumn{2}{c}{Two-person} & \multicolumn{2}{c}{Three-/four-person} \\
System & CP $n_{\rm A}/n_{\rm F}/n_{\rm D}$ & FID $\downarrow$ & CP $n_{\rm A}/n_{\rm F}/n_{\rm D}$ & FID $\downarrow$ \\
\midrule
XVerse & 169/164/164 & 114.64 & 26/27/27 & 186.19 \\
MOSAIC & 171/166/166 & 121.73 & 21/22/22 & 191.16 \\
WithAnyone & 172/166/166 & 113.08 & 28/29/29 & 173.75 \\
PAF$^\dagger$ & 68/70/70 & 119.50 & 5/5/5 & 188.39 \\
Qwen Base & 181/180/180 & 115.18 & 23/23/23 & 186.27 \\
Qwen + Whole image & 185/179/179 & 114.40 & 24/24/24 & 186.82 \\
FLUX.2 Base & 177/173/173 & 118.35 & 27/27/27 & 195.34 \\
FLUX.2 + Whole image & 178/172/172 & 118.95 & 27/27/27 & 192.73 \\
\bottomrule
\end{tabular}
\end{table}

\paragraph{Processed records and metric availability.}
Processed/Total counts saved evaluation records over the benchmark size,
194 or 33; it does not count correctly generated people. Base and Whole
retain completed 33-record P3 evaluations. Two ground truths missed by
earlier JPG-only staging were recovered from their original PNG and WebP
files and evaluated against the existing outputs. XVerse, MOSAIC, and
WithAnyone also retain 33 P3 records.
PAF retains 31: two four-identity inputs failed layout preparation before
generation because their baseline-derived layouts had only three detected
faces. All P2 configurations retain 194 records. Availability and IQR
retention remain metric-specific; null values are not imputed.

WithAnyone's original two-person evaluation omitted three complete records
when no encoder returned a reference-identity score. We reevaluate only these
three outputs and retain their null identity metrics and measurable CLIP
and Aesthetic scores, reusing the original 191 records unchanged. CLIP and
Aesthetic aggregates and set-level FID are recomputed on the completed set;
194/194 denotes processing coverage, not 194 valid face-identity measurements.
No images are regenerated or nulls imputed.

The main table reports both routing scopes at the indicated strengths.
The paired scope comparison at $\alpha=1.5$ uses 194 P2 and 33 P3 inputs
from the same original generation arms. Multi-seed cohorts remain tied to
their original arms.

\paragraph{Whole--Base paired identity effects.}
We average available encoder scores within each example, retain exact IDs
with defined scores in both arms, and bootstrap the untrimmed paired
differences 10,000 times (analysis seed 20260923). Generation seeds remain
those in Table~\ref{tab:multiid-system-settings}. Each identity comparison
has 194 P2 or 33 P3 examples. The completed P3 scores reuse the same
generated images and add only the two previously unstaged benchmark records.

\begin{table}[t]
\centering
\caption{\faceroutew{} minus Base at $\alpha=1.5$. Untrimmed exact-ID paired identity effects with 95\% percentile-bootstrap intervals (10,000 resamples). P2/P3 identity comparisons use 194/33 examples.}
\label{tab:whole-base-paired}
\small
\setlength{\tabcolsep}{4pt}
\begin{tabular}{lcc}
\toprule
Backbone / split & $\Delta\simref$ $\uparrow$ & $\Delta\simgt$ $\uparrow$ \\
\midrule
Qwen / P2 & $+0.0565$ [+0.0471, +0.0658] & $+0.0305$ [+0.0246, +0.0366] \\
Qwen / P3 & $+0.0737$ [+0.0520, +0.0969] & $+0.0237$ [+0.0109, +0.0371] \\
FLUX.2 / P2 & $+0.0470$ [+0.0400, +0.0544] & $+0.0292$ [+0.0235, +0.0351] \\
FLUX.2 / P3 & $+0.0622$ [+0.0479, +0.0763] & $+0.0339$ [+0.0240, +0.0444] \\
\bottomrule
\end{tabular}
\end{table}

\paragraph{Interpreting sparse CP.}
PAF CP is available for 68, 70, and 70 two-person samples, and only five
three-/four-person samples per encoder before filtering
(Table~\ref{tab:multiid-coverage}). These conditional values cannot establish
less copying across the requested dataset. A low Bld likewise does not by
itself establish identity preservation: a face may have low similarity to
both the correct and incorrect identities. WithAnyone's $\simgt$, Whole's identity gains, and the backbone Aesthetic
scores therefore describe different aspects of system behavior, not one total ranking.

\paragraph{Verification boundary.}
A deterministic export records each summary's path and SHA-256 digest in the
local audit manifest. Identity, CP, CLIP, and Aesthetic means are recomputed
from serialized sample scores. Bld is reaggregated where per-sample values
are available, including the completed Base evaluations. WithAnyone's historical Bld scores are recovered from ordered
raw collectors after verifying the corresponding identity-score sequences and
exactly reproducing the archived aggregates; only its three omitted records
are newly evaluated. Other older JSON files that omit Bld use hashed summaries.
FLUX \faceroutew{} at $\alpha=1.5$ uses the completed 194-image P2 Bld
evaluation: 582 encoder scores before IQR filtering and 545 retained,
giving 0.0746. Table~\ref{tab:main} marks PAF's sparse CP cells explicitly.
Completion audits verify exact ID sets, explicit null fields, original
image hashes, and regression against historical per-sample scores.
FID is recomputed on each completed set and otherwise taken from the archived
summary; it is not averaged from per-sample values. Metric formulas and IQR
filtering are unchanged, but local null retention and the reference-face
helpers above preclude claiming end-to-end upstream equivalence.
The export preserves all available
precision and rounds only for display. A common-ID cross-system evaluation,
a zero-penalty all-input comparison, and a harmonized end-to-end runtime
comparison are not claimed here.

\subsection{Published Attention-Control Interfaces}

Table~\ref{tab:attention-control-applicability} separates interface compatibility from empirical
performance. PAF in Table~\ref{tab:main} adds an actual training-free system
comparison; it does not substitute for matched adaptations of
Prompt-to-Prompt, MasaCtrl, or FreeControl to our frozen joint-attention
backbones.

\begin{table}[t]
\centering
\caption{Interface comparison for the published methods. Checks denote
properties, not performance or impossibility of adaptation. A spatial
condition means an external structure input, not an automatically derived
foreground mask.}
\label{tab:attention-control-applicability}
\small
\setlength{\tabcolsep}{3pt}
\begin{tabular}{lcccc}
\toprule
Method & \shortstack{No test-time\\training} & \shortstack{Native multi-\\reference input} & \shortstack{No external\\spatial condition} & \shortstack{Existing ref.-\\VAE-key bias} \\
\midrule
Prompt-to-Prompt~\citep{prompt2prompt} & $\checkmark$ & $\times$ & $\checkmark$ & $\times$ \\
MasaCtrl~\citep{masactrl} & $\checkmark$ & $\times$ & $\checkmark$ & $\times$ \\
FreeControl~\citep{freecontrol} & $\checkmark$ & $\times$ & $\times$ & $\times$ \\
\method{} & $\checkmark$ & $\checkmark$ & $\checkmark$ & $\checkmark$ \\
\bottomrule
\end{tabular}
\end{table}

\FloatBarrier
\section{Supplementary Controlled Comparisons}
\label{sec:supp-controls}

This section supplements the original experiments without changing the
intervention. Unless noted otherwise, pairs share references, prompts,
backbone, seed, 40 steps, and $1024\times1024$ output resolution. F and W
denote \faceroutef{} and \faceroutew{} at $\alpha=1.5$; B denotes no routing.
We report unfiltered source-paired differences with 10,000-resample percentile
95\% intervals; valid $n$ is stated in tables or with the comparison, without imputing missing scores.
SimGT denotes $\simgt$;
CP denotes the embedding reference-preference score in Eq.~\ref{eq:copygeo},
not a literal copying rate. Intervals
describe fixed generations, not uncertainty across generation seeds.

\subsection{Same-Backbone Reference-Strength Controls}
\label{sec:supp-knobs}

\paragraph{Attention temperature on FLUX P3.}
We divide target-image queries by $\tau\in\{0.8,0.9\}$ after rotary position
encoding. This sharpens attention over all keys read by those queries;
unlike FaceRoute, it does not specifically boost reference keys. Routing
is disabled in these controls. The original 33 P3 prompts, seed, reference
canvases, and guidance scale 4 are unchanged. Table~\ref{tab:supp-temperature}
reports all 33 source pairs for identity and quality, using original B/F/W
outputs as the controls. Lower temperature does not produce a resolved
identity improvement here; F and W improve identity with different CP and
quality costs. These are tested operating points, not optimized frontiers.

\begin{table}[t]
\centering\small
\setlength{\tabcolsep}{3pt}
\caption{FLUX P3: changes versus B. Identity averages common finite
ArcFace, FaceNet, and AdaFace scores per source. Brackets give pointwise
95\% paired CIs. Identity, Aes, and CLIP-T use $n=33$; CP uses
$n=21/25/26/26$ for the respective rows.}
\label{tab:supp-temperature}
\begin{tabular}{lccc}
\toprule
Arm & $\Delta\simref$ & $\Delta\simgt$ & $\Delta$CP\\
\midrule
$\tau=0.8$ & \shortstack{$-0.0220$\\$[-0.0457,0.0008]$} & \shortstack{$-0.0084$\\$[-0.0257,0.0069]$} & \shortstack{$-0.0141$\\$[-0.0299,0.0011]$}\\
\addlinespace[3pt]
$\tau=0.9$ & \shortstack{$-0.0020$\\$[-0.0222,0.0191]$} & \shortstack{$-0.0017$\\$[-0.0137,0.0099]$} & \shortstack{$-0.0076$\\$[-0.0209,0.0045]$}\\
\addlinespace[3pt]
F & \shortstack{$+0.0446$\\$[0.0368,0.0528]$} & \shortstack{$+0.0258$\\$[0.0194,0.0327]$} & \shortstack{$+0.0159$\\$[0.0038,0.0289]$}\\
\addlinespace[3pt]
W & \shortstack{$+0.0741$\\$[0.0554,0.0956]$} & \shortstack{$+0.0381$\\$[0.0270,0.0506]$} & \shortstack{$+0.0380$\\$[0.0196,0.0571]$}\\
\bottomrule
\end{tabular}
\medskip\par
\begin{tabular}{lcc}
\toprule
Arm & $\Delta$Aes & $\Delta$CLIP-T\\
\midrule
$\tau=0.8$ & $-0.0866\;[-0.1922,0.0104]$ & $+0.0031\;[-0.0007,0.0073]$\\
$\tau=0.9$ & $-0.0317\;[-0.1226,0.0568]$ & $-0.0001\;[-0.0036,0.0031]$\\
F & $-0.0502\;[-0.0928,-0.0095]$ & $-0.0042\;[-0.0058,-0.0025]$\\
W & $-0.1818\;[-0.2642,-0.1023]$ & $-0.0050\;[-0.0088,-0.0012]$\\
\bottomrule
\end{tabular}
\end{table}

Direct F--temperature $\Delta\simgt$ is $+0.0342$ $[0.0164,0.0539]$
against $\tau=0.8$ and $+0.0275$ $[0.0139,0.0414]$ against $\tau=0.9$
($n=33$). On joint SimGT--CP panels, F--B gives $+0.0280$
$[0.0204,0.0361]$ in SimGT and $+0.0159$ $[0.0038,0.0289]$ in CP
($n=26$). Temperature--B gives $-0.0160$ $[-0.0389,0.0041]$ and
$-0.0141$ $[-0.0299,0.0011]$ at $\tau=0.8$ ($n=21$), and
$-0.0040$ $[-0.0177,0.0075]$ and $-0.0076$ $[-0.0209,0.0045]$
at $\tau=0.9$ ($n=25$). The differing valid sets are not pooled into a
common Pareto frontier.

\paragraph{Identity-emphasized prompts on FLUX P3.}
We append the same instruction to every original prompt:
\emph{Preserve the facial identity and distinctive facial features of every
referenced person. Keep each person's face consistent with the corresponding
reference image.} We generate B/F/W for all 33 sources. CLIP-T always uses
the original prompt. Relative to original-prompt B, prompt-only B changes
ArcFace $\simref$ by $-0.0326$ $[-0.0598,-0.0060]$ and Aes by
$+0.2083$ $[0.0710,0.3532]$. With the emphasized prompt fixed, F--B gives
ArcFace $\Delta\simref=+0.0742$ $[0.0581,0.0914]$ and
$\Delta\simgt=+0.0437$ $[0.0326,0.0545]$ ($n=33$), alongside ArcFace
$\Delta\mathrm{CP}=+0.0390$ $[0.0265,0.0524]$ ($n=26$),
$\Delta\mathrm{Aes}=-0.0511$ $[-0.1165,0.0085]$, and
$\Delta\mathrm{CLIP\mbox{-}T}=-0.0006$ $[-0.0026,0.0014]$.
These ArcFace effects are not mixed with three-encoder identity effects.

\paragraph{Actual reference resolution on FLUX P3.}
Separately from canvas occupancy, we reduce the reference VAE canvas area
cap from $1024^2$ to $0.5\times1024^2$ or $0.25\times1024^2$, retaining
aspect ratio and full reference content. Actual encoder dimensions and
token counts are recorded; preprocessing does not undo this change.
Without routing, the half-area and quarter-area controls reduce
metric-wise SimGT by $0.0185$ $[0.0073,0.0294]$ and $0.0452$
$[0.0297,0.0600]$, respectively ($n=33$). Lower resolution does not
reproduce FaceRoute's identity gain under these settings.

\paragraph{K/V scaling and GRAG on Qwen P3/P2.}
We multiply reference K or V by $0.8$ or $1.25$, separately. Our GRAG
adaptation uses $b=1$, $d\in\{0.8,1.2,1.5\}$, and one group containing
all reference keys: $K'=\bar K+d(K-\bar K)$
\citep{zhang2025grouprelativeattentionguidance}. It tests the group-relative
key operation on Qwen-Image-Edit-2511, not a full reproduction of GRAG's
original backbone and task. Controls have no FaceRoute bias and use
guidance 4. All seven controls have 33 P3 and 194 P2 outputs; the fully
audited ten-arm B/F/W comparison uses P3. Only 19 P2 sources passed the
historical B/F/W overlap audit, so P2 is not a full-194-source FaceRoute
ranking.

\begin{table}[t]
\centering\small
\caption{Qwen P3, all 33 inputs. K/V numbers are scale factors; GRAG numbers
are $d$ with $b=1$. Identity and CP here are \emph{ArcFace-only} means;
parentheses give metric-specific valid $n$. Aes and CLIP-T use all 33
outputs. Exact count is a detector diagnostic, not identity success.
NA CP is not zero.}
\label{tab:supp-kv-grag}
\begin{tabular}{lccccc}
\toprule
Arm & SimGT & CP & Aes & CLIP-T & Exact count / 33\\
\midrule
B & 0.3113 (33) & 0.1910 (22) & 5.4669 & 0.3209 & 22\\
F & 0.3518 (33) & 0.2347 (22) & 5.4375 & 0.3181 & 22\\
W & 0.3498 (33) & 0.2514 (24) & 5.3461 & 0.3185 & 24\\
K 0.8 & 0.0742 (33) & 0.0187 (24) & 5.6619 & 0.3205 & 24\\
K 1.25 & 0.1199 (28) & 0.0188 (16) & 3.8016 & 0.2897 & 16\\
V 0.8 & 0.2826 (33) & 0.1511 (24) & 5.4716 & 0.3206 & 24\\
V 1.25 & 0.2874 (33) & 0.1850 (22) & 5.5123 & 0.3160 & 22\\
GRAG 0.8 & 0.0861 (33) & 0.0220 (23) & 5.6165 & 0.3224 & 23\\
GRAG 1.2 & 0.2551 (33) & 0.1304 (23) & 4.3693 & 0.3115 & 23\\
GRAG 1.5 & 0.4025 (33) & NA (0) & 3.7741 & 0.1948 & 0\\
\bottomrule
\end{tabular}
\end{table}

On common-encoder joint identity/CP panels, F--B gives
$\Delta\simgt=+0.0201$ $[0.0078,0.0330]$ and
$\Delta\mathrm{CP}=+0.0582$ $[0.0417,0.0742]$ ($n=21$).
F--GRAG~1.2 gives $+0.0728$ $[0.0375,0.1106]$ in SimGT and
$+0.0693$ $[0.0346,0.1053]$ in CP ($n=21$), with
$\Delta\mathrm{Aes}=+1.0682$ $[0.8807,1.2566]$ ($n=33$).
GRAG~1.5 has fewer detected faces than requested on all 33 P3 inputs and
179/194 P2 inputs. Its high matched-face similarity does not establish
retention of all requested identities.

\begin{figure}[t]
\centering
\includegraphics[width=\linewidth]{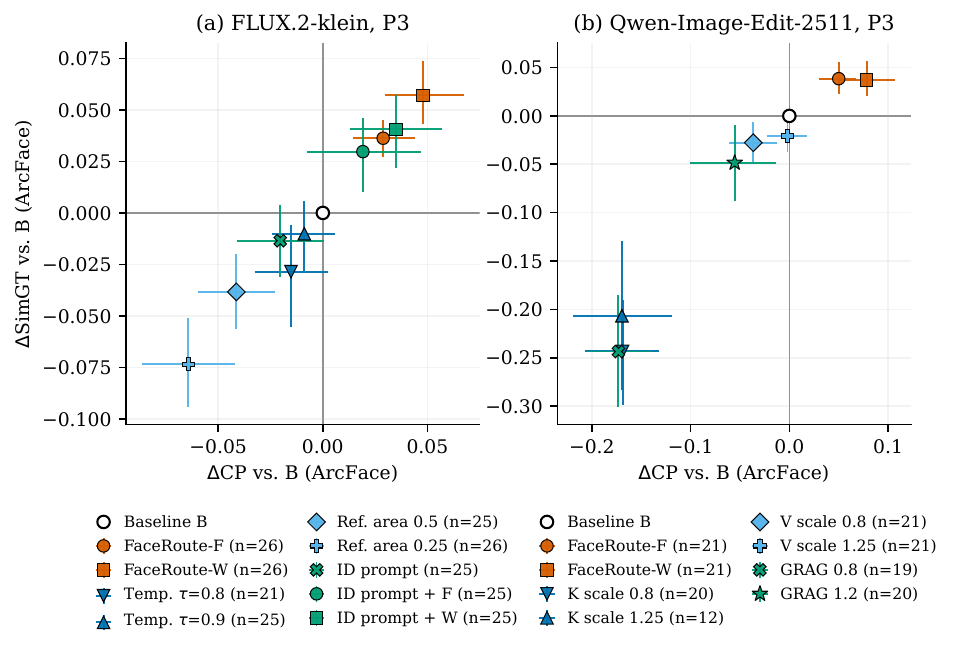}
\caption{Same-backbone reference-strength controls on one
$(\Delta\mathrm{CP},\Delta\simgt)$ plane (P3, ArcFace on both axes). Each
point is a paired difference from the same-backbone original-prompt baseline
B on the sources where both metrics are valid for that arm and B ($n$ in the
legend); bars are 10{,}000-resample paired-bootstrap 95\% intervals.
FaceRoute-F/W use $\alpha=1.5$. Among the tested operating points, only the
FaceRoute arms raise $\simgt$ on either backbone, together with a higher CP;
temperature, reduced reference area, the identity prompt alone, K/V scaling,
and GRAG do not raise $\simgt$. GRAG~1.5 is omitted because it has no valid
CP. CP is an embedding-level reference-preference proxy, and the points are
tested settings on contrast-specific valid sets, not an optimized frontier.}
\label{fig:supp-knob-plane}
\end{figure}

\paragraph{CFG on/off on Qwen P2.}
Of 120 planned B/F/W combinations on 20 sources at true CFG 1/4, 114 are
available; one source has unavailable reference detection in all six cells.
In the six-cell joint common-encoder panel ($n=17$), F--B $\Delta\simgt$
is $+0.0384$ $[0.0231,0.0558]$ at CFG4 and $+0.0281$
$[-0.0072,0.0742]$ at CFG1. The on-minus-off identity interaction is
$+0.0102$ $[-0.0397,0.0504]$. This does not establish CFG independence
or equivalence of its two settings.

\FloatBarrier
\subsection{Unfiltered Small-Face and Same-Reference Scale Controls}
\label{sec:supp-scope}

Table~\ref{tab:supp-smallface-ci} reports unfiltered exact-source paired
95\% CIs, complementing the descriptive IQR-filtered Figure~\ref{fig:smallface-vs-p2};
all intervals span zero, resolving neither a scope advantage nor equivalence.
All 49 examples are shown in Appendix~\ref{sec:supp-smallface-gallery}.

\begin{table}[t]
\centering\small
\caption{Small-face F--W: unfiltered paired effects with 95\% CIs and
metric-specific valid $n$. The combined Qwen cohort contains the original
31 examples and an 18-example supplement, with identity resampling
stratified by data source; FLUX uses the aligned original subset.}
\label{tab:supp-smallface-ci}
\begin{tabular}{llrcc}
\toprule
Backbone / cohort & Metric & $n$ & F--W & 95\% CI\\
\midrule
Qwen, combined 49 & SimRef & 49 & $+0.00265$ & $[-0.01083,0.01675]$\\
 & SimGT & 49 & $+0.00275$ & $[-0.00717,0.01164]$\\
 & CP & 32 & $-0.01099$ & $[-0.03119,0.00863]$\\
Qwen, original 31 & SimRef & 31 & $+0.00833$ & $[-0.00830,0.02730]$\\
 & SimGT & 31 & $+0.00344$ & $[-0.00449,0.01217]$\\
 & CP & 18 & $-0.00821$ & $[-0.03461,0.02008]$\\
FLUX, original 31 & SimRef & 31 & $+0.00463$ & $[-0.00335,0.01296]$\\
 & SimGT & 31 & $+0.00750$ & $[-0.00069,0.01689]$\\
 & CP & 20 & $-0.00635$ & $[-0.01556,0.00239]$\\
\bottomrule
\end{tabular}
\end{table}

\paragraph{Same-reference scale intervention.}
For each of the 33 FLUX P3 sources, full references are centered on a
neutral RGB $(127,127,127)$ canvas at width/height occupancies
$1.0/0.75/0.50$, with the same total VAE token budget. Canonical face
boxes transform with the image; actual encoder dimensions, face pixels,
and face-token counts are verified. Three scales crossed with B/F/W
produce 297 outputs; two resolution controls bring the parent experiment
to 363. At occupancies $1/0.75/0.5$, joint F--B SimGT gains are
$+0.0280$ $[0.0204,0.0361]$ ($n=26$), $+0.0255$
$[0.0080,0.0410]$ ($n=24$), and $+0.0322$ $[0.0240,0.0403]$
($n=27$). W--B gains are also positive. F--W scale-interaction intervals
include zero. Padding retains reference content but changes its spatial
context, so it is not a pure intervention on face size alone.

\paragraph{Scale-specific attention-mass matching.}
We generate 198 further outputs: 33 sources, three scales, and two arms.
F512 uses face-local $\alpha=1.5$ in a shared FP32 blockwise attention
kernel. D uses the same kernel and whole-reference reweighting, matching
counterfactual F reference mass at each query/head/reference under the
\emph{same} logits. Subsequent generation trajectories are not constrained
to have identical attention. The primary comparison is D--F512, not D
against a different-kernel historical F.

\begin{table}[t]
\centering\small
\caption{FLUX same-reference mass control: D--F512, common-encoder
joint panels. All scale-specific SimGT and CP intervals include zero.}
\label{tab:supp-scale-mass}
\begin{tabular}{crcc}
\toprule
Occupancy & $n$ & $\Delta\simgt$ [95\% CI] & $\Delta$CP [95\% CI]\\
\midrule
1.00 & 26 & $-0.001447\;[-0.004647,0.001768]$ & $-0.000839\;[-0.005828,0.004337]$\\
0.75 & 24 & $-0.000817\;[-0.004489,0.002899]$ & $-0.000688\;[-0.007454,0.005202]$\\
0.50 & 27 & $-0.000132\;[-0.005418,0.004935]$ & $-0.001076\;[-0.008133,0.005116]$\\
\bottomrule
\end{tabular}
\end{table}

\paragraph{Scope at different strengths on Qwen.}
F at $\alpha=2.5$ versus W at $\alpha=1.5$ gives larger identity gains
with unresolved Aes/CLIP-T differences and increased CP
(Table~\ref{tab:supp-strength-scope}). Identity averages all three
encoders; CP is ArcFace-only. These operating points illustrate strength
flexibility, not equivalence of quality or dominance of W.

\begin{table}[t]
\centering\small
\caption{Qwen F2.5--W1.5 paired effects. Identity/Aes/CLIP-T use
$n=191/31$ for P2/P3; ArcFace CP uses $n=179/21$.}
\label{tab:supp-strength-scope}
\setlength{\tabcolsep}{4pt}
\begin{tabular}{lccc}
\toprule
Split & $\Delta\simref$ & $\Delta\simgt$ & $\Delta$CP\\
\midrule
P2 & \shortstack{$+0.0295$\\$[0.0225,0.0369]$} & \shortstack{$+0.0153$\\$[0.0108,0.0199]$} & \shortstack{$+0.0292$\\$[0.0220,0.0367]$}\\
\addlinespace[3pt]
P3 & \shortstack{$+0.0396$\\$[0.0212,0.0616]$} & \shortstack{$+0.0141$\\$[0.0023,0.0255]$} & \shortstack{$+0.0415$\\$[0.0211,0.0656]$}\\
\bottomrule
\end{tabular}
\medskip\par
\begin{tabular}{lcc}
\toprule
Split & $\Delta$Aes & $\Delta$CLIP-T\\
\midrule
P2 & $+0.0196\;[-0.0160,0.0556]$ & $+0.0010\;[-0.0005,0.0025]$\\
P3 & $+0.0035\;[-0.0796,0.0857]$ & $-0.0039\;[-0.0086,0.0005]$\\
\bottomrule
\end{tabular}
\end{table}

\FloatBarrier
\subsection{Cross-Split Strength Selection and Fixed-Setting Transfer}
\label{sec:supp-selection}

We reuse the rule in Appendix~\ref{sec:alpha-selection}: choose the smallest
swept $\alpha$ whose mean paired $\Delta\simref$ reaches $0.04$.
Selecting using P2 and evaluating on P3, then reversing the split roles,
both select $\alpha=1.5$. This separates the split used for the numerical
choice from the evaluated split, but reuses historical sweeps and a
retrospective rule; it is not a prospectively registered validation study.
The Qwen-selected strength is also applied unchanged to FLUX P2.

\begin{table}[t]
\centering\small
\caption{Cross-split/cross-backbone F--B at selected $\alpha=1.5$.
Identity averages all three encoders; CP is ArcFace-only and has its own
valid $n$. No per-image strength selection is performed.}
\label{tab:supp-crosssplit}
\setlength{\tabcolsep}{4pt}
\begin{tabular}{lrccc}
\toprule
Selection $\to$ evaluation & $n$ & $\Delta\simref$ & $\Delta\simgt$ & $\Delta$CP; $n$\\
\midrule
Qwen P2 $\to$ P3 & 31 & \shortstack{$+0.0605$\\$[0.0420,0.0803]$} & \shortstack{$+0.0277$\\$[0.0175,0.0386]$} & \shortstack{$+0.0453$; 20\\$[0.0275,0.0611]$}\\
\addlinespace[3pt]
Qwen P3 $\to$ P2 & 178 & \shortstack{$+0.0474$\\$[0.0373,0.0580]$} & \shortstack{$+0.0220$\\$[0.0157,0.0286]$} & \shortstack{$+0.0329$; 164\\$[0.0243,0.0416]$}\\
\addlinespace[3pt]
Qwen $\to$ FLUX P2 & 194 & \shortstack{$+0.0393$\\$[0.0338,0.0447]$} & \shortstack{$+0.0218$\\$[0.0174,0.0263]$} & \shortstack{$+0.0297$; 176\\$[0.0250,0.0344]$}\\
\bottomrule
\end{tabular}
\end{table}

The rule targets identity gain, not a quality constraint. For Qwen
P2$\to$P3, $\Delta$Aes is $-0.0141$ $[-0.0806,0.0585]$ and
$\Delta$CLIP-T is $-0.0032$ $[-0.0079,0.0015]$ ($n=31$).
For P3$\to$P2, $\Delta$Aes is $+0.0339$ $[-0.0125,0.0816]$
($n=178$); paired CLIP-T is unavailable in that analysis.
For FLUX P2 transfer, $\Delta$Aes is $-0.0151$ $[-0.0354,0.0042]$ and
$\Delta$CLIP-T is $-0.0001$ $[-0.0011,0.0008]$ ($n=194$).
The new five-person task below keeps both scopes and $\alpha$ fixed
before generation, without selecting the best arm per test image.

\FloatBarrier
\subsection{Five-Person Groups from Public P1 Inputs}
\label{sec:supp-five-person}

From eligible MultiID-Bench P1 inputs, we sample five distinct source IDs
per group with Python's random generator, seed 20261110, for 50 groups.
Source IDs may recur across groups; there are 148 distinct P1 source IDs.
Each member contributes its reference and a separate GT photograph for
evaluation. A fixed prompt requests exactly five people, each retaining
their reference identity, standing together for a group photo.
FLUX B/F/W use guidance 1 and 4, 40 steps, $1024\times1024$ outputs,
$\alpha=1.5$ for F/W, and generation seed 1091359629774735 across methods.
The input references are also identical across methods. No GT conditions
generation, and no output is chosen by metric score. The grouping manifest
and construction seed specify the task. Both scopes and $\alpha$ were fixed
before the initial CFG1 run and retained in the controlled CFG4 follow-up.

\begin{table}[t]
\centering\small
\caption{P1-derived five-person groups at CFG1/4, unfiltered $n=50$
per method and guidance setting.
Identity averages ArcFace, FaceNet, and AdaFace per image. SimGT uses five
independent per-person photos, not a GT group composition; CLIP-I-ref
compares to references, not a GT scene.}
\label{tab:supp-five-person}
\begin{tabular}{llrrrr}
\toprule
CFG & Arm & SimRef & SimGT & CLIP-T & CLIP-I-ref\\
\midrule
1 & B & 0.325193 & 0.250501 & 0.265865 & 0.494392\\
1 & F & 0.375870 & 0.275347 & 0.263096 & 0.508058\\
1 & W & 0.403777 & 0.283554 & 0.260325 & 0.518380\\
\midrule
4 & B & 0.427152 & 0.304506 & 0.258622 & 0.475942\\
4 & F & 0.456104 & 0.322172 & 0.256977 & 0.480662\\
4 & W & 0.468271 & 0.325768 & 0.256097 & 0.487783\\
\bottomrule
\end{tabular}
\end{table}

\begin{table}[t]
\centering\small
\caption{Five-person paired changes within each CFG setting, all $n=50$,
with 95\% CIs.
All three identity encoders are available on every image.}
\label{tab:supp-five-person-pairs}
\footnotesize
\setlength{\tabcolsep}{4pt}
\begin{tabular}{lcccc}
\toprule
Contrast & $\Delta$SimRef & $\Delta$SimGT & $\Delta$CLIP-T & $\Delta$CLIP-I-ref\\
\midrule
\multicolumn{5}{l}{CFG1}\\
F--B & \shortstack{$+0.0507$\\$[0.0389,0.0635]$} & \shortstack{$+0.0248$\\$[0.0153,0.0348]$} & \shortstack{$-0.0028$\\$[-0.0056,0.0004]$} & \shortstack{$+0.0137$\\$[0.0073,0.0201]$}\\
\addlinespace[3pt]
W--B & \shortstack{$+0.0786$\\$[0.0491,0.1128]$} & \shortstack{$+0.0331$\\$[0.0156,0.0539]$} & \shortstack{$-0.0055$\\$[-0.0112,-0.0005]$} & \shortstack{$+0.0240$\\$[0.0152,0.0333]$}\\
\addlinespace[3pt]
W--F & \shortstack{$+0.0279$\\$[0.0015,0.0597]$} & \shortstack{$+0.0082$\\$[-0.0064,0.0254]$} & \shortstack{$-0.0028$\\$[-0.0077,0.0015]$} & \shortstack{$+0.0103$\\$[0.0029,0.0182]$}\\
\midrule
\multicolumn{5}{l}{CFG4}\\
F--B & \shortstack{$+0.0290$\\$[0.0162,0.0412]$} & \shortstack{$+0.0177$\\$[0.0080,0.0266]$} & \shortstack{$-0.0016$\\$[-0.0035,0.0001]$} & \shortstack{$+0.0047$\\$[-0.0002,0.0097]$}\\
\addlinespace[3pt]
W--B & \shortstack{$+0.0411$\\$[0.0233,0.0582]$} & \shortstack{$+0.0213$\\$[0.0086,0.0335]$} & \shortstack{$-0.0025$\\$[-0.0066,0.0011]$} & \shortstack{$+0.0118$\\$[0.0060,0.0176]$}\\
\addlinespace[3pt]
W--F & \shortstack{$+0.0122$\\$[-0.0032,0.0273]$} & \shortstack{$+0.0036$\\$[-0.0073,0.0142]$} & \shortstack{$-0.0009$\\$[-0.0045,0.0022]$} & \shortstack{$+0.0071$\\$[0.0021,0.0122]$}\\
\bottomrule
\end{tabular}
\end{table}

Both routed methods improve SimRef and SimGT over B at CFG1 and CFG4.
At CFG4, W--F identity and CLIP-T differences remain unresolved; CLIP-I-ref
is higher for W. At CFG1, W--B has a resolved CLIP-T decrease, while at
CFG4 both F--B and W--B CLIP-T intervals span zero.
Exact-five detected/matched counts (ArcFace/FaceNet/AdaFace) are 39/35/35,
40/37/37, and 31/29/29 for B/F/W at CFG1; at CFG4 they are 50/47/47,
49/46/46, and 50/47/47. These detector counts are not five-identity success
rates. Bootstrap intervals
condition on the fixed grouping and are not independent-identity
uncertainty estimates. This evaluator does not supply Aes, group-scene CP,
or a group-scene GT.

\paragraph{Guidance dependence.}
Table~\ref{tab:supp-five-person-cfg} compares the same groups across CFG
settings. Absolute SimGT rises for all three methods. Incremental SimRef
gains over B are smaller at CFG4; the corresponding SimGT interactions
remain unresolved. CLIP-T decreases for B and F when moving from CFG1 to
CFG4, while W's cross-CFG CLIP-T interval spans zero.

\begin{table}[t]
\centering\footnotesize
\caption{Five-person guidance changes on the same 50 groups. Top: CFG4
minus CFG1 for each method. Bottom: the method contrast at CFG4 minus the
same contrast at CFG1. Interactions are bootstrapped from within-group
differences of differences, not from CI endpoints. Brackets give pointwise
95\% paired CIs.}
\label{tab:supp-five-person-cfg}
\setlength{\tabcolsep}{4pt}
\begin{tabular}{lcccc}
\toprule
Method & $\Delta$SimRef & $\Delta$SimGT & $\Delta$CLIP-T & $\Delta$CLIP-I-ref\\
\midrule
B & \shortstack{$+0.1020$\\$[0.0800,0.1237]$} & \shortstack{$+0.0540$\\$[0.0380,0.0703]$} & \shortstack{$-0.0072$\\$[-0.0124,-0.0018]$} & \shortstack{$-0.0185$\\$[-0.0271,-0.0098]$}\\
\addlinespace[3pt]
F & \shortstack{$+0.0802$\\$[0.0564,0.1039]$} & \shortstack{$+0.0468$\\$[0.0320,0.0612]$} & \shortstack{$-0.0061$\\$[-0.0112,-0.0008]$} & \shortstack{$-0.0274$\\$[-0.0373,-0.0180]$}\\
\addlinespace[3pt]
W & \shortstack{$+0.0645$\\$[0.0258,0.1013]$} & \shortstack{$+0.0422$\\$[0.0190,0.0640]$} & \shortstack{$-0.0042$\\$[-0.0106,0.0026]$} & \shortstack{$-0.0306$\\$[-0.0433,-0.0190]$}\\
\midrule
Contrast & $\Delta\Delta$SimRef & $\Delta\Delta$SimGT & $\Delta\Delta$CLIP-T & $\Delta\Delta$CLIP-I-ref\\
\midrule
F--B & \shortstack{$-0.0217$\\$[-0.0390,-0.0053]$} & \shortstack{$-0.0072$\\$[-0.0201,0.0055]$} & \shortstack{$+0.0011$\\$[-0.0024,0.0044]$} & \shortstack{$-0.0089$\\$[-0.0181,0.0002]$}\\
\addlinespace[3pt]
W--B & \shortstack{$-0.0375$\\$[-0.0769,-0.0044]$} & \shortstack{$-0.0118$\\$[-0.0358,0.0095]$} & \shortstack{$+0.0030$\\$[-0.0030,0.0095]$} & \shortstack{$-0.0121$\\$[-0.0224,-0.0023]$}\\
\addlinespace[3pt]
W--F & \shortstack{$-0.0157$\\$[-0.0525,0.0157]$} & \shortstack{$-0.0046$\\$[-0.0255,0.0153]$} & \shortstack{$+0.0019$\\$[-0.0030,0.0074]$} & \shortstack{$-0.0032$\\$[-0.0122,0.0055]$}\\
\bottomrule
\end{tabular}
\end{table}

\paragraph{Visual inspection.}
Author inspection flagged visible degradation in some CFG1 outputs,
particularly with whole-reference routing. In the reviewed CFG4 outputs,
no obvious background blurring, loss of facial clarity, or unintended
subject dominance was observed. This is a qualitative author inspection,
separate from the automatic metrics. Appendix~\ref{sec:supp-five-person-gallery}
shows all groups at CFG1 and CFG4 side by side, in manifest order without selection by score or
appearance.

\paragraph{In-house five-person inputs.}
As a second check outside the benchmark, we evaluate 50 in-house
five-person inputs on FLUX with the same fixed $\alpha=1.5$; neither this
set nor P1 was used to choose any setting. Matched-face $\simref$ (three-encoder mean)
rises from $0.3755$ (B) to $0.4259$ (F) and $0.4307$ (W): F--B is
$+0.0504$ $[0.0397,0.0608]$ and W--B is $+0.0552$ $[0.0406,0.0706]$
($n=50$); W--F is unresolved. These inputs have no GT photographs, so
SimGT and CP are not available, and the images are not publicly released.

\FloatBarrier
\subsection{SigLIP-Branch Adaptation in WithAnyone}
\label{sec:supp-withanyone}

WithAnyone uses FLUX.1-dev with dedicated SigLIP and ArcFace identity
branches, rather than reference VAE tokens in joint attention. We bias
SigLIP face-patch attention at $\alpha=1.5$, leaving ArcFace and the original
layout inputs unchanged. P3 has 33/33 sources; P2 has 187/194 available
sources, with all three arms unavailable for seven sources whose
reference detection fails. Joint F--B SimGT changes are $-0.000231$
$[-0.002021,0.001575]$ ($n=29$) on P3 and $+0.000300$
$[-0.000715,0.001346]$ ($n=167$) on P2, without a resolved identity gain.
References are already tight face crops (mean SigLIP face-patch coverage
approximately 80\%); this is a possible explanation, not a demonstrated
mechanism. Layouts may use GT-derived metadata, so these within-WithAnyone
results are not pooled with layout-free Qwen/FLUX experiments.
PuLID is not evaluated.

\paragraph{Small-face data source and use.}
The 49 small-face examples use web-collected photographs of public figures,
following MultiID-Bench's collection practice rather than being drawn
from that benchmark. They are used for research evaluation. Copyright
remains with the respective rightsholders. Selected figures display reference photographs and
generated outputs; no standalone source-photo archive accompanies this
manuscript.

\clearpage
\subsection{Five-Person Reference and Output Gallery at CFG1 and CFG4}
\label{sec:supp-five-person-gallery}

\begin{figure}[!ht]
\centering
\includegraphics[width=\linewidth]{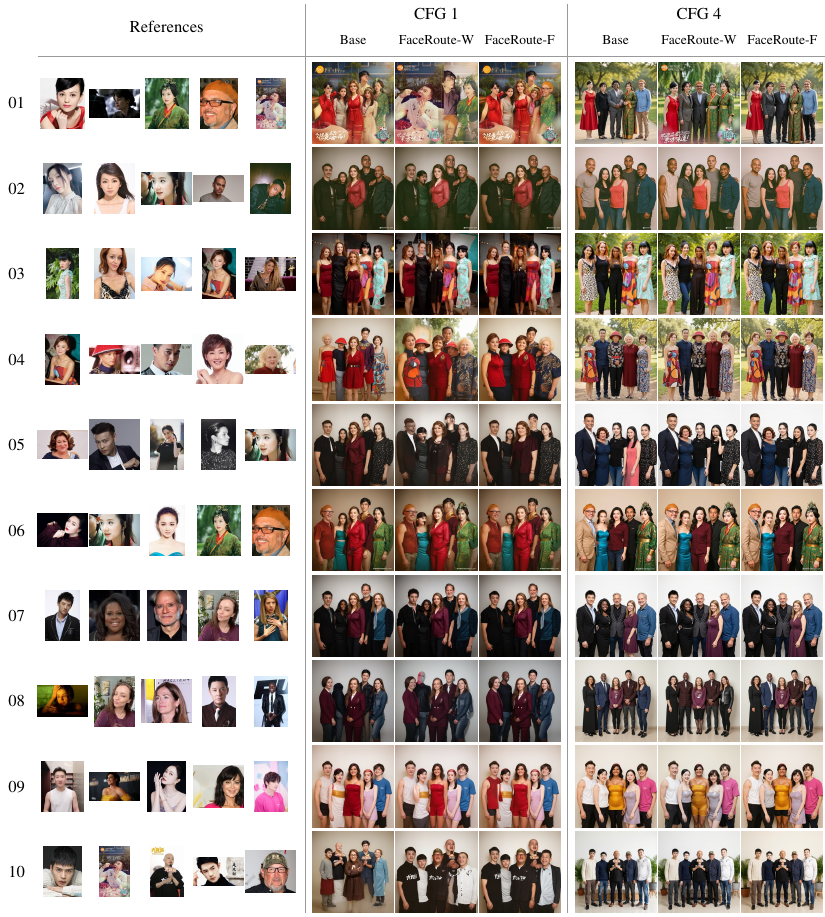}
\caption{All 50 P1-derived five-person groups in manifest order (this and
the following pages): five input references and FLUX outputs for Base,
FaceRoute-W, and FaceRoute-F at guidance 1 and guidance 4 ($\alpha=1.5$,
40 steps, shared prompt and seed). Row labels are group indices.}
\label{fig:p1g5-gallery}
\end{figure}

\clearpage
\begin{figure}[!ht]
\centering
\includegraphics[width=\linewidth]{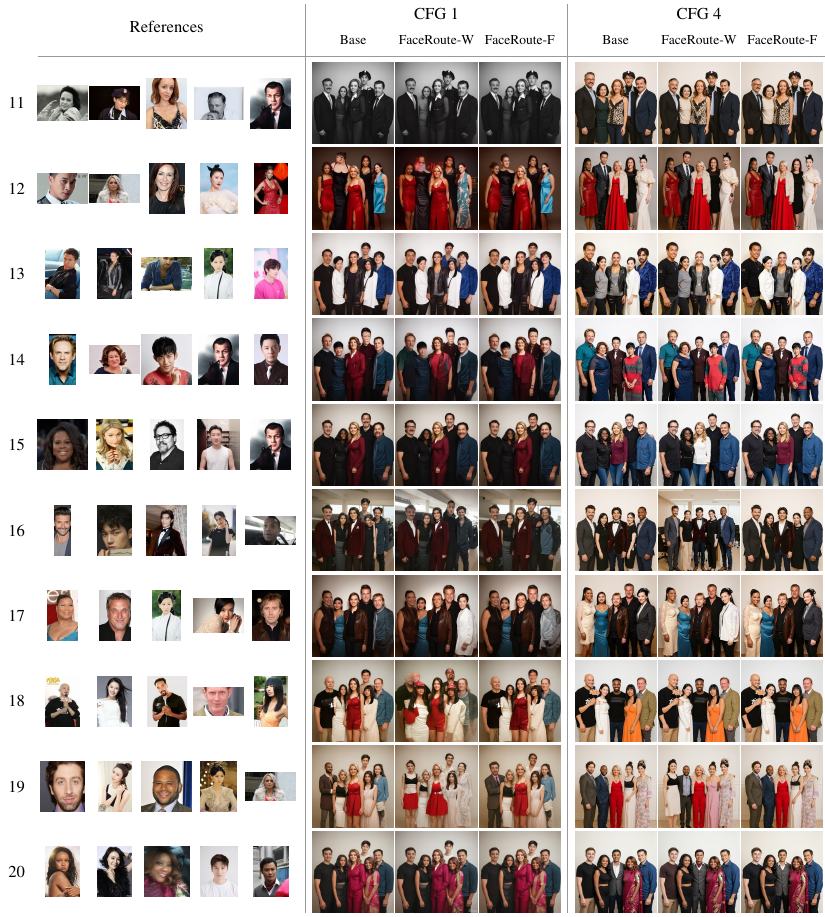}
\end{figure}

\clearpage
\begin{figure}[!ht]
\centering
\includegraphics[width=\linewidth]{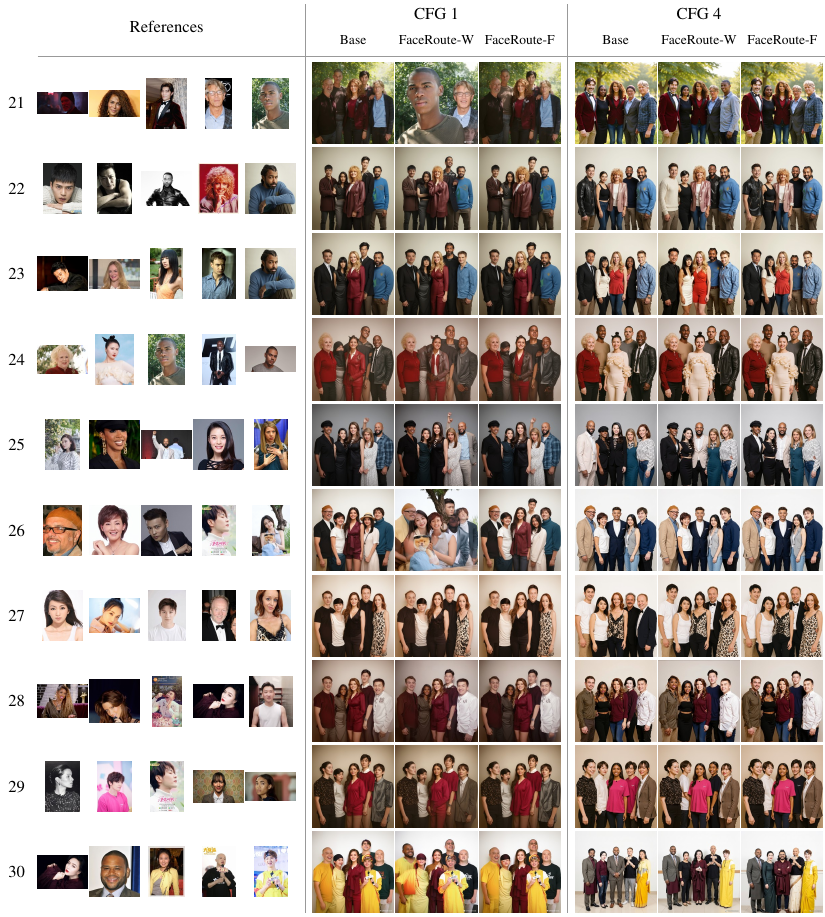}
\end{figure}

\clearpage
\begin{figure}[!ht]
\centering
\includegraphics[width=\linewidth]{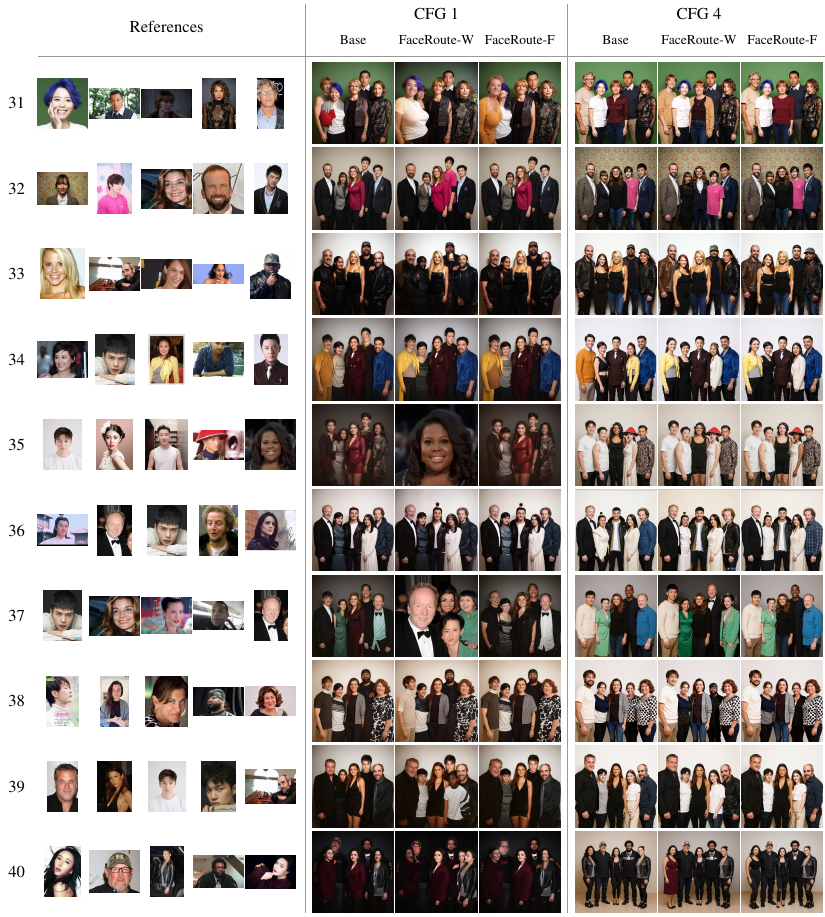}
\end{figure}

\clearpage
\begin{figure}[!ht]
\centering
\includegraphics[width=\linewidth]{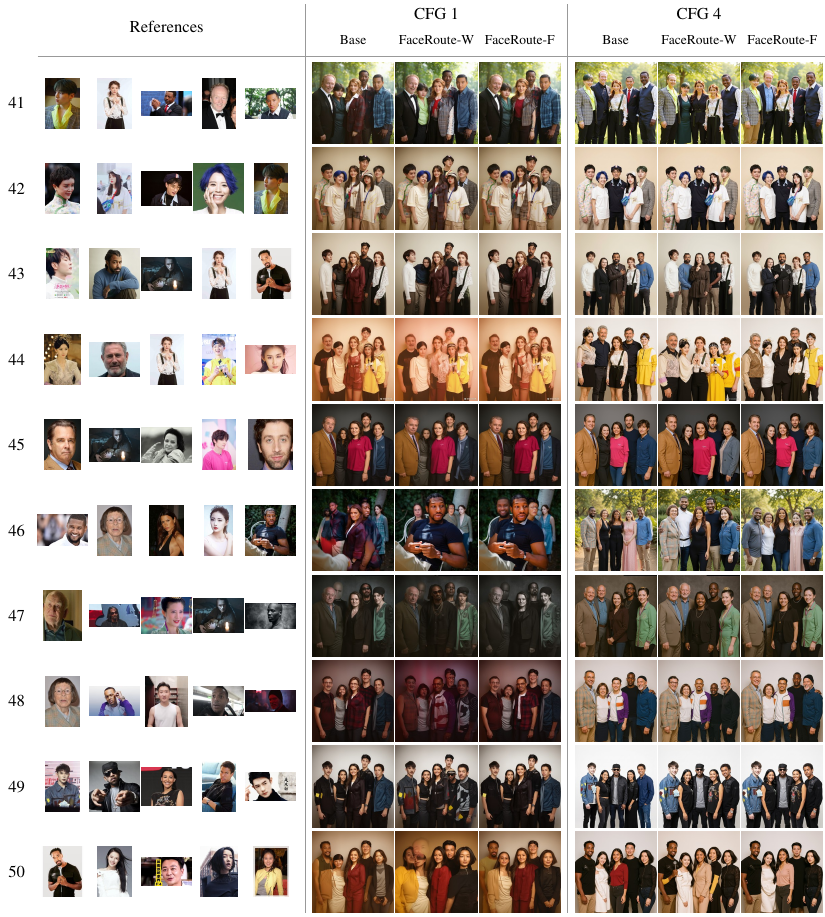}
\end{figure}

\clearpage
\subsection{Small-Face Reference and Output Gallery}
\label{sec:supp-smallface-gallery}

\begin{figure}[!ht]
\centering
\includegraphics[width=5.5in]{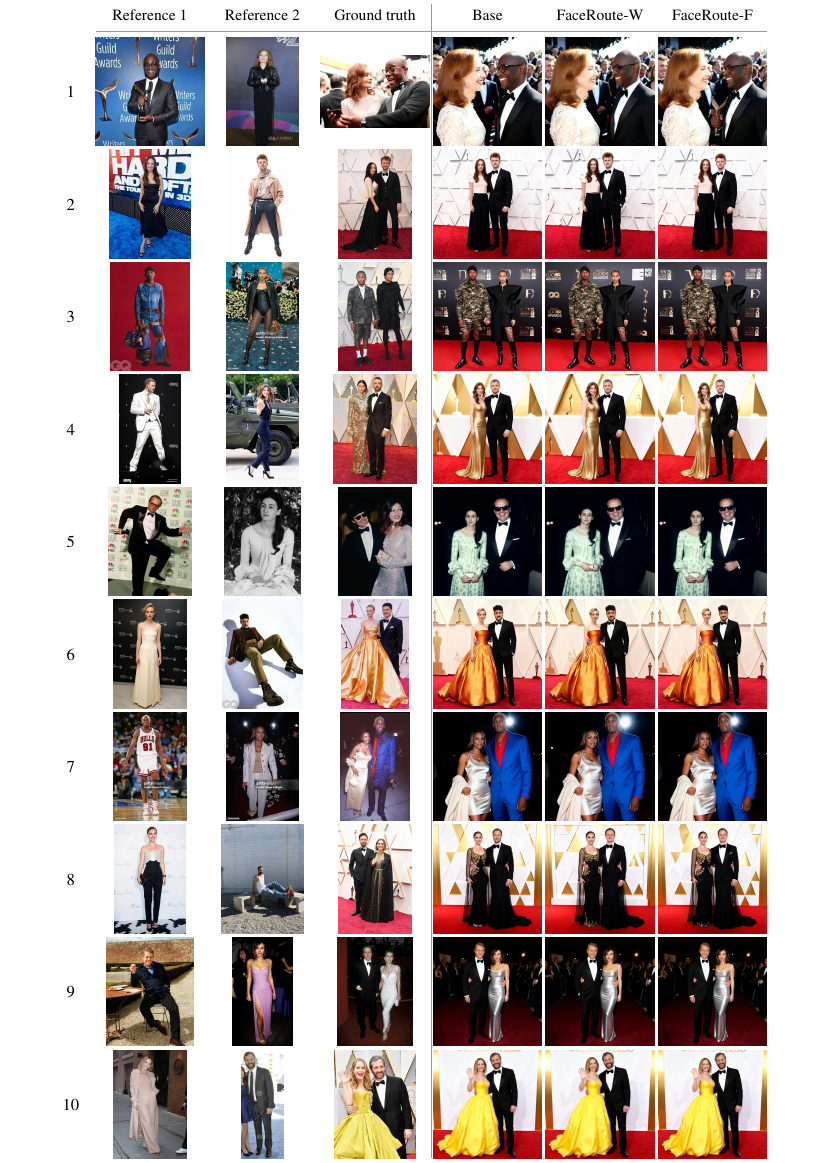}
\caption{All 49 small-face examples (this and the following pages): two input
references, ground truth, and Qwen outputs for Base, FaceRoute-W, and
FaceRoute-F ($\alpha=1.5$, shared prompt and seed). Row labels are example
indices.}
\label{fig:smallface-gallery}
\end{figure}

\clearpage
\begin{figure}[!ht]
\centering
\includegraphics[width=5.5in]{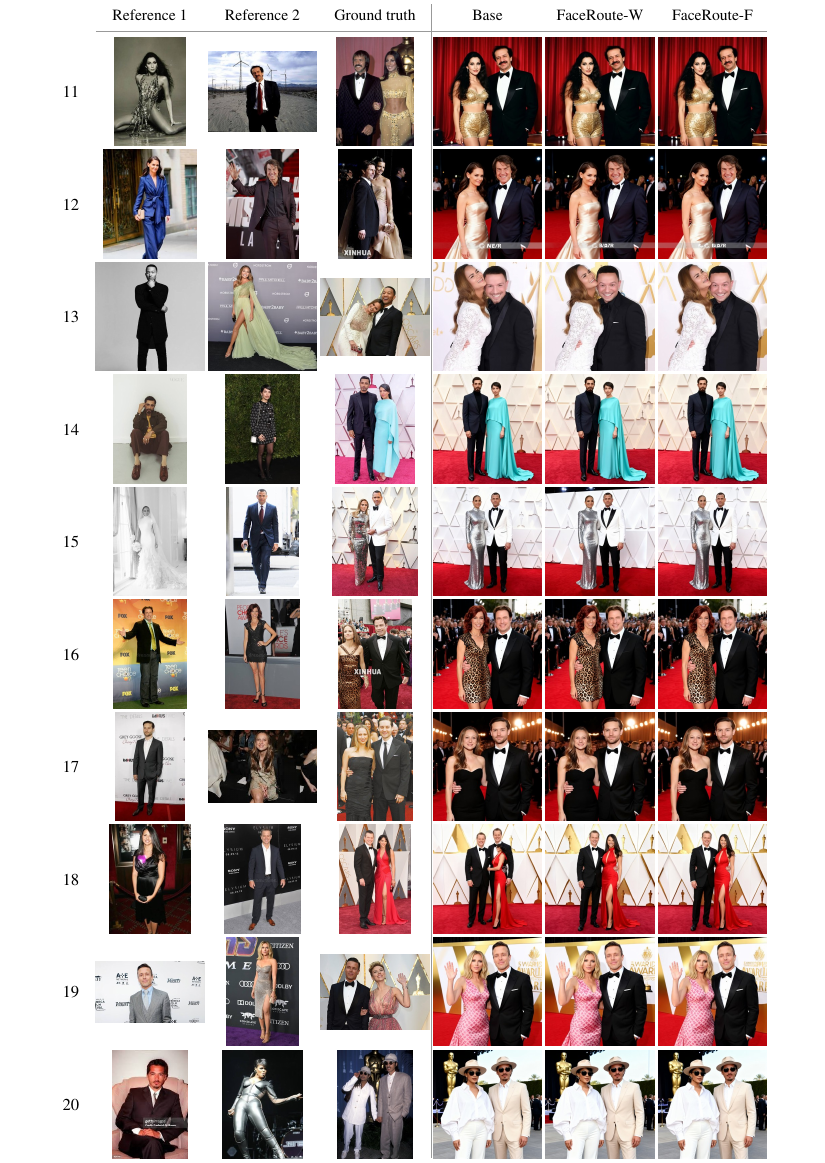}
\end{figure}

\clearpage
\begin{figure}[!ht]
\centering
\includegraphics[width=5.5in]{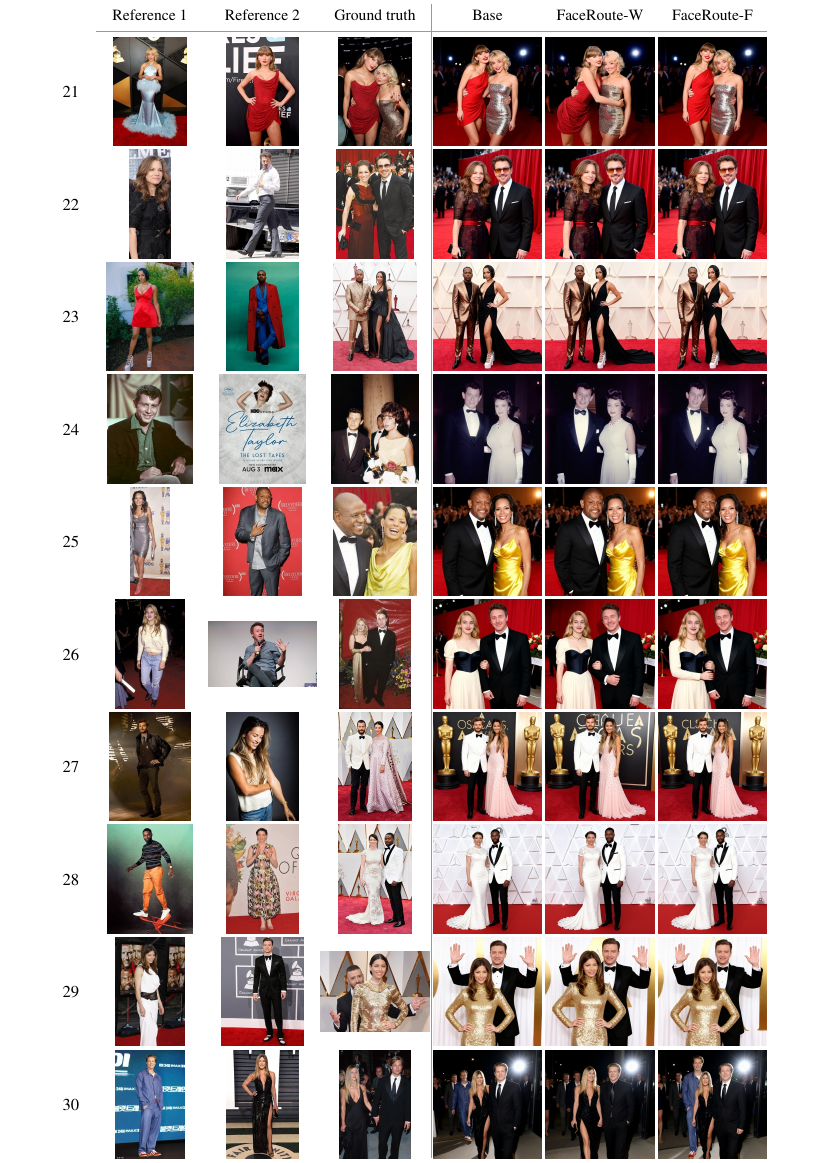}
\end{figure}

\clearpage
\begin{figure}[!ht]
\centering
\includegraphics[width=5.5in]{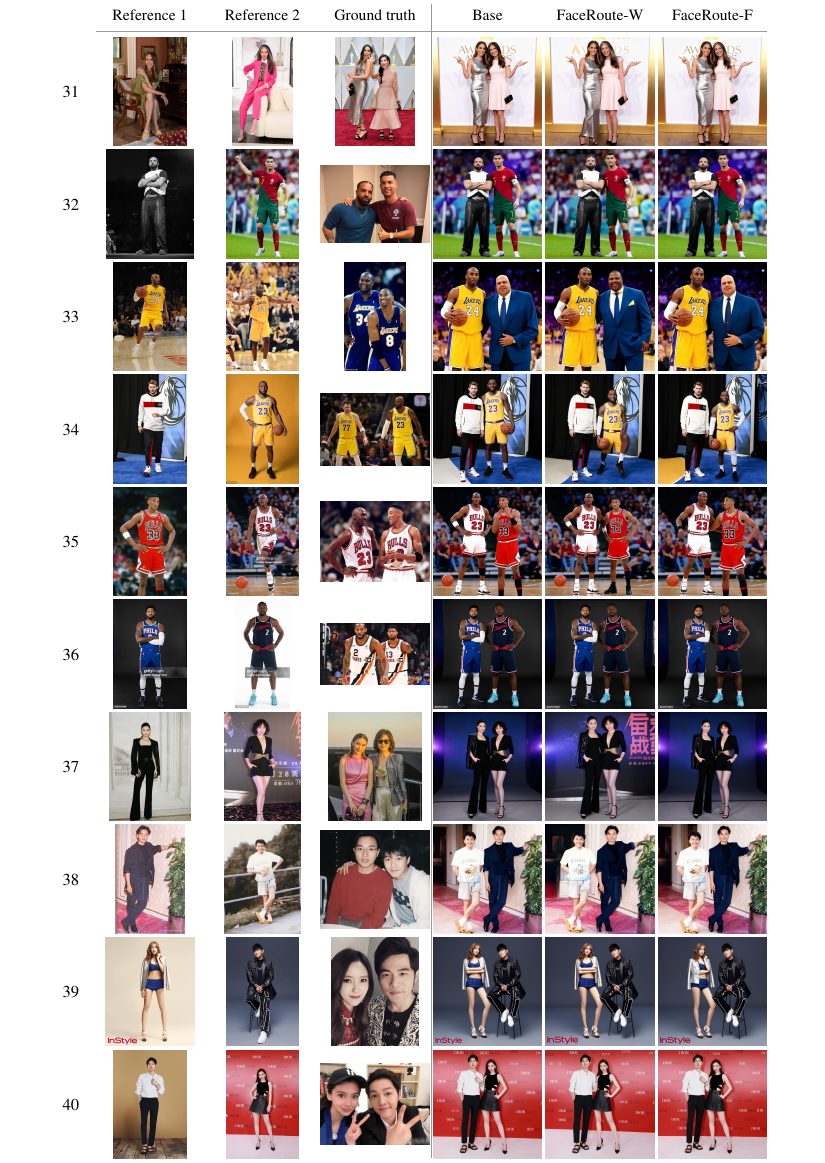}
\end{figure}

\clearpage
\begin{figure}[!ht]
\centering
\includegraphics[width=5.5in]{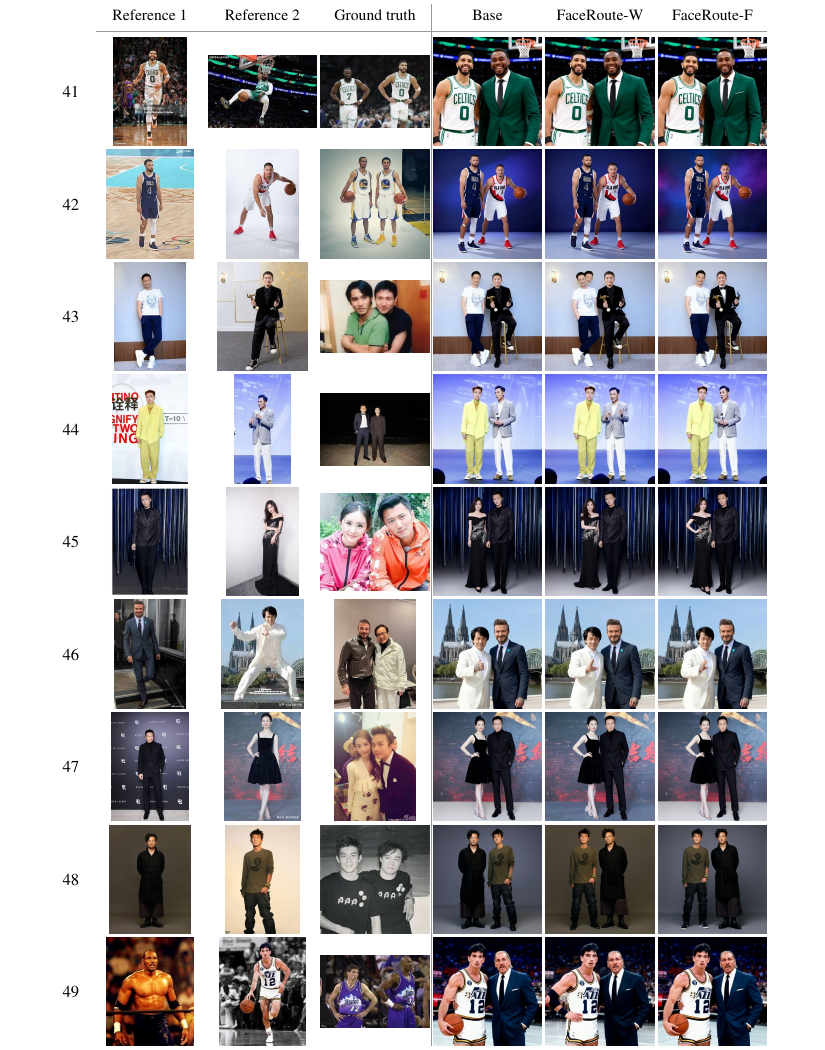}
\end{figure}

\clearpage
\subsection{Guidance-Scale Sweep on Five-Person Groups}
\label{sec:supp-cfg-sweep}

\begin{figure}[!ht]
\centering
\includegraphics[width=\linewidth]{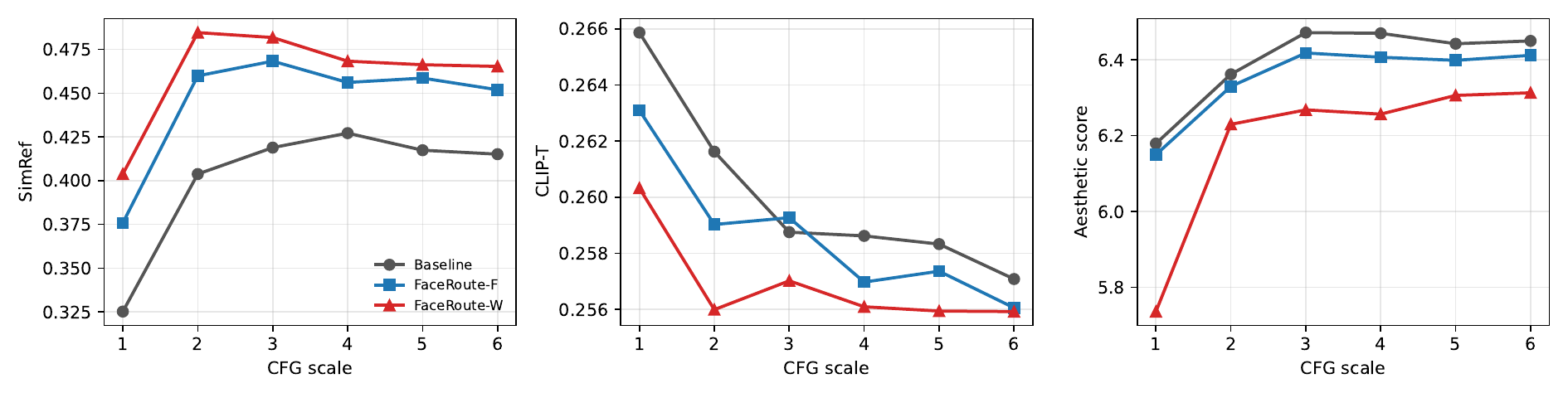}
\caption{Guidance-scale sweep on the 50 five-person groups
(FLUX.2-klein, CFG $\in\{1,\dots,6\}$, shared prompts and seeds). Baseline,
FaceRoute-F, and FaceRoute-W use $\alpha=1.5$. Left: SimRef. Middle:
CLIP-T. Right: aesthetic score. FaceRoute raises SimRef at every guidance
scale.}
\label{fig:supp-cfg-sweep}
\end{figure}

\FloatBarrier
\subsection{Matched-Similarity Comparison: All Runs}
\label{sec:matched-similarity-app}

Table~\ref{tab:collapse-runs} lists the 23 P2 runs behind
Section~\ref{sec:collapse} and seven on smaller cohorts.
Tables~\ref{tab:collapse-p3} and~\ref{tab:collapse-cp} add P3 and CP. Residuals follow Eq.~\ref{eq:collapse-residual},
with 10,000 bootstrap replicates. Bonferroni intervals correct for the number
of tests in each block. A dagger marks runs outside the swept \simref{} range,
where $f$ is extrapolated. Pinned reruns repeat the whole-image setting under
the protocol of Appendix~\ref{sec:mass-matched}, so they are not independent
evidence.

\begingroup
\setlength{\intextsep}{6pt}
\begin{table}[H]
\centering
\small
\setlength{\tabcolsep}{4pt}
\caption{Residual \simgt{} relative to the face-local $\alpha$ sweep. A
positive residual lies above the curve. $\dagger$: outside the swept range.}
\label{tab:collapse-runs}
\resizebox{5.5in}{!}{\begin{tabular}{lcccc}
\toprule
Run & $\Delta\simref$ & $\Delta\simgt$ & Residual [95\% CI] & Bonferroni CI \\
\midrule
\multicolumn{5}{l}{\emph{Qwen P2, $n=191$, 18 tests}} \\
Layer schedule, $\alpha$ $2\to1$ & $+0.0282$ & $+0.0150$ & $-0.0027$ [$-0.0069,+0.0014$] & [$-0.0088,+0.0034$] \\
Layer schedule, $\alpha$ $2\to1.5$ & $+0.0522$ & $+0.0273$ & $-0.0020$ [$-0.0046,+0.0006$] & [$-0.0061,+0.0023$] \\
Layer schedule, $\alpha$ $2\to1.75$ & $+0.0656$ & $+0.0337$ & $+0.0002$ [$-0.0019,+0.0026$] & [$-0.0030,+0.0039$] \\
Step schedule, $\alpha$ $2\to1$ & $+0.0356$ & $+0.0189$ & $-0.0025$ [$-0.0064,+0.0014$] & [$-0.0083,+0.0032$] \\
Early layers only, $\alpha=2$ & $+0.0022$ & $+0.0039$ & $+0.0025$ [$-0.0019,+0.0067$] & [$-0.0048,+0.0088$] \\
Middle layers only, $\alpha=2$ & $+0.0259$ & $+0.0161$ & $-0.0003$ [$-0.0035,+0.0030$] & [$-0.0053,+0.0046$] \\
Late layers only, $\alpha=2$ & $+0.0525$ & $+0.0291$ & $-0.0003$ [$-0.0037,+0.0032$] & [$-0.0057,+0.0050$] \\
Late-layer decay, $\alpha$ $2\to1$ & $+0.0586$ & $+0.0307$ & $-0.0013$ [$-0.0045,+0.0020$] & [$-0.0062,+0.0037$] \\
Face box $\times0.8$, $\alpha=1.5$ & $+0.0445$ & $+0.0242$ & $-0.0017$ [$-0.0045,+0.0012$] & [$-0.0064,+0.0024$] \\
Face box $\times1.2$, $\alpha=1.5$ & $+0.0487$ & $+0.0255$ & $-0.0023$ [$-0.0053,+0.0009$] & [$-0.0067,+0.0027$] \\
Attention-derived mask, soft, $\alpha=1.5$ & $+0.0357$ & $+0.0218$ & $+0.0003$ [$-0.0033,+0.0040$] & [$-0.0051,+0.0059$] \\
Attention-derived mask, hard, $\alpha=1.5$ & $+0.0176$ & $+0.0104$ & $-0.0008$ [$-0.0033,+0.0019$] & [$-0.0048,+0.0031$] \\
Mass-matched whole image & $+0.0457$ & $+0.0233$ & $-0.0031$ [$-0.0058,-0.0003$] & [$-0.0073,+0.0014$] \\
Whole image, $\alpha=1.5$ & $+0.0566$ & $+0.0305$ & $-0.0008$ [$-0.0046,+0.0033$] & [$-0.0067,+0.0052$] \\
Whole image, $\alpha=1.5$ (pinned rerun) & $+0.0571$ & $+0.0291$ & $-0.0024$ [$-0.0067,+0.0022$] & [$-0.0091,+0.0045$] \\
Whole image, $\alpha=2.5$\,$^\dagger$ & $+0.0924$ & $+0.0462$ & $-0.0041$ [$-0.0115,+0.0020$] & [$-0.0172,+0.0054$] \\
Text keys, $\alpha=1.5$\,$^\dagger$ & $-0.0483$ & $-0.0219$ & $+0.0086$ [$-0.0003,+0.0188$] & [$-0.0046,+0.0252$] \\
Mid-generation per-person routing & $+0.0195$ & $+0.0179$ & $+0.0056$ [$-0.0011,+0.0118$] & [$-0.0044,+0.0146$] \\
\midrule
\multicolumn{5}{l}{\emph{FLUX P2, $n=194$, 5 tests}} \\
Mass-matched whole image & $+0.0355$ & $+0.0206$ & $+0.0009$ [$-0.0009,+0.0027$] & [$-0.0015,+0.0033$] \\
Whole image, $\alpha=1.5$ & $+0.0470$ & $+0.0292$ & $+0.0027$ [$-0.0001,+0.0055$] & [$-0.0009,+0.0064$] \\
Whole image, $\alpha=1.5$ (pinned rerun) & $+0.0465$ & $+0.0291$ & $+0.0028$ [$+0.0001,+0.0056$] & [$-0.0008,+0.0066$] \\
Whole image, $\alpha=2$ & $+0.0762$ & $+0.0413$ & $+0.0002$ [$-0.0037,+0.0042$] & [$-0.0050,+0.0055$] \\
Whole image, $\alpha=2.5$\,$^\dagger$ & $+0.0973$ & $+0.0495$ & $+0.0020$ [$-0.0034,+0.0074$] & [$-0.0051,+0.0092$] \\
\midrule
\multicolumn{5}{l}{\emph{Qwen small-face, $n=31$, 4 tests}} \\
Whole image, $\alpha=1.5$ & $+0.0562$ & $+0.0228$ & $-0.0001$ [$-0.0096,+0.0081$] & [$-0.0123,+0.0105$] \\
Cropped references, all keys, $\alpha=1.5$ & $+0.0468$ & $+0.0239$ & $+0.0048$ [$-0.0088,+0.0215$] & [$-0.0120,+0.0267$] \\
Fixed mass per reference, $\alpha=1.5$ & $+0.0092$ & $+0.0013$ & $-0.0025$ [$-0.0116,+0.0053$] & [$-0.0143,+0.0073$] \\
Capped face-mass increase, $\alpha=1.5$ & $+0.0416$ & $+0.0169$ & $+0.0000$ [$-0.0062,+0.0066$] & [$-0.0081,+0.0084$] \\
\midrule
\multicolumn{5}{l}{\emph{FLUX P2 pilot, $n=10$, 3 tests}} \\
Negative branch, $\beta=0.8$ & $+0.0335$ & $+0.0227$ & $-0.0036$ [$-0.0162,+0.0055$] & [$-0.0191,+0.0070$] \\
Negative branch, $\beta=0.5$\,$^\dagger$ & $+0.0891$ & $+0.0531$ & $-0.0061$ [$-0.0398,+0.0099$] & [$-0.0670,+0.0138$] \\
Negative branch, $\beta=0$\,$^\dagger$ & $+0.2021$ & $+0.0897$ & $-0.0353$ [$-0.2242,+0.0365$] & [$-0.3470,+0.0547$] \\
\bottomrule
\end{tabular}%
}
\end{table}
\endgroup

\paragraph{Smaller cohorts.} The small-face block uses the 31-example Qwen
cohort of Table~\ref{tab:smallface}; its curve has only one swept strength,
$\alpha=1.5$. The cropped-reference run is compared with its own cropped
baseline. The negative-branch runs multiply face-key weights by $\beta$ in the
unconditional guidance branch only, on ten FLUX P2 images. Two of the three
lie outside the swept range, so we draw no conclusion from them.

\paragraph{Mid-generation routing.} This run blocks attention between
references, decodes a predicted image at step 10, and matches its faces to the
references. It then strengthens each target face's own reference and weakens
the other one. Table~\ref{tab:midstep-seeds} separates the two parts. Routing
alone stays on the curve with both seeds. Isolation alone lowers both
similarities and has a positive mean residual, but at negative
$\Delta\simref$, where $f$ is extrapolated; interpreting it would need sweep
points with $\alpha<1$. Both seeds use the first-seed curve. With a curve from
the second seed's own $\alpha=1.5$ run, its combined residual is $+0.0027$
[$-0.0023,+0.0078$].

\begin{table}[H]
\centering
\small
\caption{Mid-generation per-person routing on Qwen P2 with two seeds
($n=191$). Routing is measured against an isolation-only baseline, and
isolation against the ordinary baseline; the combined rows use the ordinary
baseline. $\dagger$: outside the swept range.}
\label{tab:midstep-seeds}
\begin{tabular}{llccc}
\toprule
Seed & Part & $\Delta\simref$ & $\Delta\simgt$ & Residual [95\% CI] \\
\midrule
First & Routing & $+0.0634$ & $+0.0309$ & $-0.0021$ [$-0.0074,+0.0029$] \\
 & Isolation\,$^\dagger$ & $-0.0438$ & $-0.0130$ & $+0.0147$ [$+0.0060,+0.0250$] \\
 & Combined & $+0.0195$ & $+0.0179$ & $+0.0056$ [$-0.0011,+0.0118$] \\
\midrule
Second & Routing & $+0.0643$ & $+0.0349$ & $+0.0017$ [$-0.0036,+0.0069$] \\
 & Isolation\,$^\dagger$ & $-0.0447$ & $-0.0222$ & $+0.0060$ [$-0.0017,+0.0149$] \\
 & Combined & $+0.0195$ & $+0.0127$ & $+0.0003$ [$-0.0061,+0.0066$] \\
\midrule
Mean & Routing & $+0.0638$ & $+0.0329$ & $-0.0002$ [$-0.0051,+0.0045$] \\
 & Isolation\,$^\dagger$ & $-0.0443$ & $-0.0176$ & $+0.0104$ [$+0.0029,+0.0192$] \\
 & Combined & $+0.0195$ & $+0.0153$ & $+0.0029$ [$-0.0024,+0.0079$] \\
\bottomrule
\end{tabular}
\end{table}

\paragraph{CP of mid-generation routing.} Table~\ref{tab:midstep-cp} repeats
this split for CP, on the 159 IDs with defined CP in every run. The first seed
lowers CP relative to the curve; the second does not. The two-seed mean,
$-0.0059$ [$-0.0111,-0.0006$], includes zero after correcting for the 18 Qwen P2
tests ($[-0.0135,+0.0023]$). With a curve from the second seed's own
$\alpha=1.5$ run, its combined residual is $-0.0038$ [$-0.0095,+0.0018$]. The
first-seed result is itself borderline: its upper Bonferroni limit is $+0.0001$
on the 163 IDs of Table~\ref{tab:collapse-cp} and just below zero on these 159.

\begin{table}[H]
\centering
\small
\caption{CP of mid-generation per-person routing on Qwen P2 with two seeds
($n=159$), with the baselines of Table~\ref{tab:midstep-seeds}. A negative
residual means less copying than the $\alpha$ sweep gives at the same \simref{}.
$\dagger$: outside the swept range.}
\label{tab:midstep-cp}
\begin{tabular}{llccc}
\toprule
Seed & Part & $\Delta\simref$ & $\Delta$CP & Residual [95\% CI] \\
\midrule
First & Routing & $+0.0617$ & $+0.0433$ & $+0.0012$ [$-0.0051,+0.0081$] \\
 & Isolation\,$^\dagger$ & $-0.0450$ & $-0.0429$ & $-0.0159$ [$-0.0275,-0.0054$] \\
 & Combined & $+0.0167$ & $+0.0004$ & $-0.0096$ [$-0.0159,-0.0034$] \\
\midrule
Second & Routing & $+0.0632$ & $+0.0396$ & $-0.0041$ [$-0.0099,+0.0024$] \\
 & Isolation\,$^\dagger$ & $-0.0413$ & $-0.0285$ & $-0.0037$ [$-0.0134,+0.0052$] \\
 & Combined & $+0.0220$ & $+0.0111$ & $-0.0021$ [$-0.0090,+0.0052$] \\
\midrule
Mean & Routing & $+0.0625$ & $+0.0414$ & $-0.0015$ [$-0.0070,+0.0046$] \\
 & Isolation\,$^\dagger$ & $-0.0431$ & $-0.0357$ & $-0.0098$ [$-0.0196,-0.0009$] \\
 & Combined & $+0.0193$ & $+0.0057$ & $-0.0059$ [$-0.0111,-0.0006$] \\
\bottomrule
\end{tabular}%

\end{table}

\paragraph{P3.} Table~\ref{tab:collapse-p3} repeats the comparison on P3. Most
Qwen runs reuse P2 settings. Two others normalize $\alpha$ by the number of
references or tokens, and two block attention between references as in
Table~\ref{tab:isolation}. The frequency-split run is the only one that changes
the input: it separates the reference faces into frequency bands. In-range
strengths left out of $f$ deviate from it by at most $0.0035$ on Qwen and
$0.0007$ on FLUX. P3 has no other-seed control, so these values understate the
noise.

\paragraph{CP.} Table~\ref{tab:collapse-cp} uses the three-encoder mean CP. CP is
undefined for some images, so each row uses the IDs with CP in the baseline, in
every sweep strength, and in that run. The largest control deviation is $0.0081$
on Qwen P2, $0.0037$ on FLUX P2, $0.0100$ on Qwen P3, and $0.0013$ on FLUX P3.
One out-of-range run, FLUX P3 whole-image routing at $\alpha=2.5$, keeps a
negative residual after correction. Its $f$ is extrapolated, so we draw no
conclusion from it.

\begin{figure}[!ht]
\centering
\includegraphics[width=0.92\textwidth]{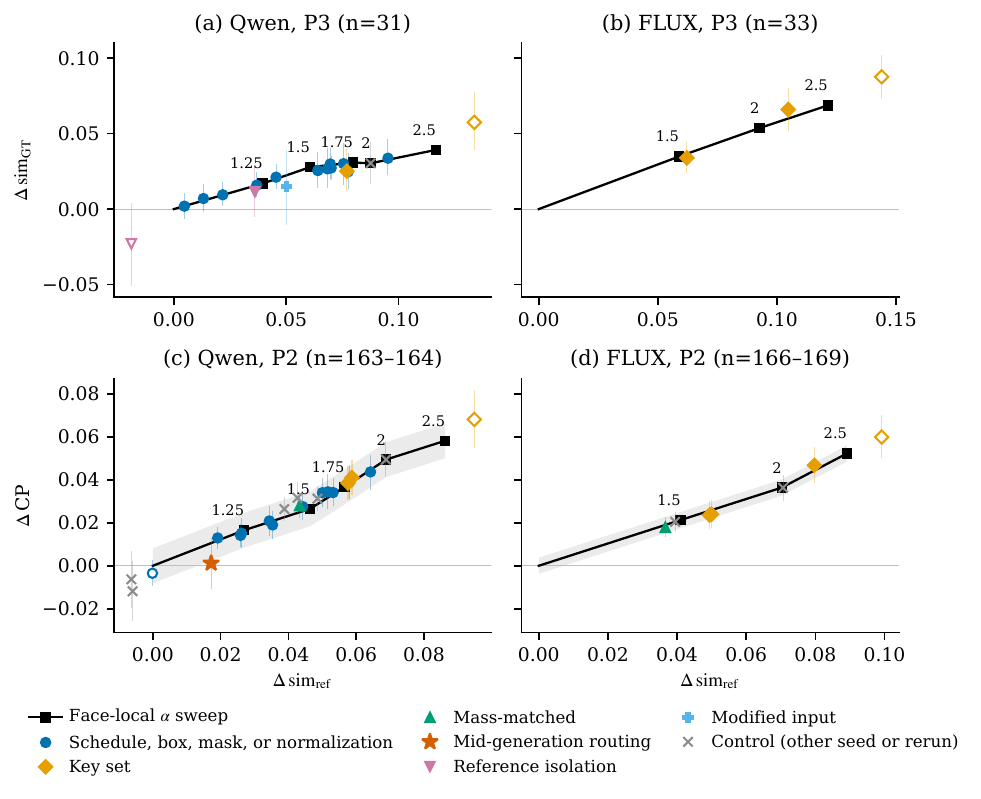}
\caption{Reweighting variants against the face-local $\alpha$ sweep (black):
\simgt{} on P3 (top) and CP on P2 (bottom). Vertical bars are 95\% bootstrap
intervals; hollow points lie outside the sweep. The gray band spans the largest
control deviation on P2; P3 has no other-seed control and therefore no band.
The Qwen text-key control, at $(-0.047,-0.037)$ in (c), is outside the axes.}
\label{fig:collapse-p3-cp}
\end{figure}

\begin{table}[!ht]
\centering
\small
\setlength{\tabcolsep}{4pt}
\caption{Residual \simgt{} on P3 relative to the face-local $\alpha$ sweep. A
positive residual lies above the curve. $\dagger$: outside the swept range.}
\label{tab:collapse-p3}
\resizebox{\textwidth}{!}{\begin{tabular}{lcccc}
\toprule
Run & $\Delta\simref$ & $\Delta\simgt$ & Residual [95\% CI] & Bonferroni CI \\
\midrule
\multicolumn{5}{l}{\emph{Qwen P3, $n=31$, 17 tests}} \\
Layer schedule, $\alpha$ $2\to1$ & $+0.0217$ & $+0.0095$ & $+0.0002$ [$-0.0067,+0.0071$] & [$-0.0103,+0.0110$] \\
Layer schedule, $\alpha$ $2\to1.5$ & $+0.0775$ & $+0.0247$ & $-0.0058$ [$-0.0134,+0.0040$] & [$-0.0187,+0.0101$] \\
Layer schedule, $\alpha$ $2\to1.75$ & $+0.0755$ & $+0.0301$ & $-0.0001$ [$-0.0079,+0.0071$] & [$-0.0132,+0.0105$] \\
Step schedule, $\alpha$ $2\to1$ & $+0.0641$ & $+0.0255$ & $-0.0028$ [$-0.0100,+0.0067$] & [$-0.0137,+0.0122$] \\
Early layers only, $\alpha=2$ & $+0.0047$ & $+0.0020$ & $-0.0001$ [$-0.0086,+0.0095$] & [$-0.0135,+0.0151$] \\
Middle layers only, $\alpha=2$ & $+0.0369$ & $+0.0158$ & $-0.0000$ [$-0.0080,+0.0083$] & [$-0.0116,+0.0132$] \\
Late layers only, $\alpha=2$ & $+0.0700$ & $+0.0272$ & $-0.0020$ [$-0.0083,+0.0047$] & [$-0.0115,+0.0086$] \\
Late-layer decay, $\alpha$ $2\to1$ & $+0.0683$ & $+0.0266$ & $-0.0023$ [$-0.0088,+0.0055$] & [$-0.0125,+0.0094$] \\
$\alpha$ normalized by reference count & $+0.0696$ & $+0.0299$ & $+0.0007$ [$-0.0056,+0.0075$] & [$-0.0099,+0.0127$] \\
$\alpha$ normalized by token count & $+0.0953$ & $+0.0337$ & $+0.0010$ [$-0.0078,+0.0085$] & [$-0.0128,+0.0126$] \\
Attention-derived mask, soft, $\alpha=1.5$ & $+0.0455$ & $+0.0211$ & $+0.0011$ [$-0.0035,+0.0063$] & [$-0.0067,+0.0091$] \\
Attention-derived mask, hard, $\alpha=1.5$ & $+0.0132$ & $+0.0070$ & $+0.0013$ [$-0.0052,+0.0090$] & [$-0.0088,+0.0139$] \\
Whole image, $\alpha=1.5$ & $+0.0770$ & $+0.0251$ & $-0.0053$ [$-0.0124,+0.0036$] & [$-0.0166,+0.0084$] \\
Whole image, $\alpha=2.5$\,$^\dagger$ & $+0.1337$ & $+0.0574$ & $+0.0130$ [$-0.0013,+0.0288$] & [$-0.0124,+0.0421$] \\
Isolation of face tokens, $\alpha=2$ & $+0.0361$ & $+0.0115$ & $-0.0039$ [$-0.0150,+0.0063$] & [$-0.0210,+0.0117$] \\
Full isolation, $\alpha=2$\,$^\dagger$ & $-0.0189$ & $-0.0229$ & $-0.0148$ [$-0.0337,+0.0028$] & [$-0.0459,+0.0118$] \\
Frequency-split references, $\alpha=2$ & $+0.0501$ & $+0.0151$ & $-0.0073$ [$-0.0225,+0.0107$] & [$-0.0319,+0.0191$] \\
\midrule
\multicolumn{5}{l}{\emph{FLUX P3, $n=33$, 3 tests}} \\
Whole image, $\alpha=1.5$ & $+0.0622$ & $+0.0339$ & $-0.0027$ [$-0.0088,+0.0032$] & [$-0.0102,+0.0043$] \\
Whole image, $\alpha=2$ & $+0.1048$ & $+0.0659$ & $+0.0060$ [$-0.0008,+0.0129$] & [$-0.0024,+0.0144$] \\
Whole image, $\alpha=2.5$\,$^\dagger$ & $+0.1440$ & $+0.0875$ & $+0.0071$ [$-0.0015,+0.0158$] & [$-0.0034,+0.0182$] \\
\bottomrule
\end{tabular}%
}
\end{table}

\begin{table}[!ht]
\centering
\small
\setlength{\tabcolsep}{4pt}
\caption{Residual CP relative to the face-local $\alpha$ sweep. A negative
residual means less copying at the same \simref{}. $\dagger$: outside the swept
range.}
\label{tab:collapse-cp}
\resizebox{\textwidth}{!}{\begin{tabular}{lccccc}
\toprule
Run & $n$ & $\Delta\simref$ & $\Delta$CP & Residual [95\% CI] & Bonferroni CI \\
\midrule
\multicolumn{6}{l}{\emph{Qwen P2, 18 tests}} \\
Layer schedule, $\alpha$ $2\to1$ & 164 & $+0.0262$ & $+0.0151$ & $-0.0010$ [$-0.0049,+0.0031$] & [$-0.0072,+0.0054$] \\
Layer schedule, $\alpha$ $2\to1.5$ & 164 & $+0.0517$ & $+0.0344$ & $+0.0026$ [$-0.0011,+0.0071$] & [$-0.0028,+0.0100$] \\
Layer schedule, $\alpha$ $2\to1.75$ & 164 & $+0.0642$ & $+0.0437$ & $-0.0010$ [$-0.0045,+0.0021$] & [$-0.0068,+0.0037$] \\
Step schedule, $\alpha$ $2\to1$ & 163 & $+0.0344$ & $+0.0208$ & $+0.0007$ [$-0.0033,+0.0047$] & [$-0.0054,+0.0068$] \\
Early layers only, $\alpha=2$\,$^\dagger$ & 164 & $-0.0001$ & $-0.0035$ & $-0.0034$ [$-0.0075,+0.0006$] & [$-0.0097,+0.0026$] \\
Middle layers only, $\alpha=2$ & 164 & $+0.0259$ & $+0.0141$ & $-0.0017$ [$-0.0052,+0.0019$] & [$-0.0069,+0.0037$] \\
Late layers only, $\alpha=2$ & 164 & $+0.0532$ & $+0.0341$ & $+0.0008$ [$-0.0041,+0.0056$] & [$-0.0064,+0.0083$] \\
Late-layer decay, $\alpha$ $2\to1$ & 164 & $+0.0580$ & $+0.0389$ & $+0.0008$ [$-0.0029,+0.0046$] & [$-0.0046,+0.0067$] \\
Face box $\times0.8$, $\alpha=1.5$ & 164 & $+0.0443$ & $+0.0275$ & $+0.0021$ [$-0.0014,+0.0056$] & [$-0.0031,+0.0076$] \\
Face box $\times1.2$, $\alpha=1.5$ & 164 & $+0.0501$ & $+0.0340$ & $+0.0038$ [$-0.0005,+0.0075$] & [$-0.0038,+0.0096$] \\
Attention-derived mask, soft, $\alpha=1.5$ & 164 & $+0.0353$ & $+0.0190$ & $-0.0018$ [$-0.0058,+0.0020$] & [$-0.0080,+0.0039$] \\
Attention-derived mask, hard, $\alpha=1.5$ & 164 & $+0.0191$ & $+0.0130$ & $+0.0012$ [$-0.0020,+0.0045$] & [$-0.0041,+0.0063$] \\
Whole image, $\alpha=1.5$ & 164 & $+0.0576$ & $+0.0385$ & $+0.0008$ [$-0.0051,+0.0061$] & [$-0.0079,+0.0084$] \\
Whole image, $\alpha=2.5$\,$^\dagger$ & 163 & $+0.0949$ & $+0.0681$ & $+0.0056$ [$-0.0018,+0.0142$] & [$-0.0061,+0.0204$] \\
Text keys, $\alpha=1.5$\,$^\dagger$ & 163 & $-0.0470$ & $-0.0372$ & $-0.0088$ [$-0.0194,+0.0007$] & [$-0.0262,+0.0048$] \\
Mid-generation per-person routing & 163 & $+0.0172$ & $+0.0012$ & $-0.0093$ [$-0.0154,-0.0033$] & [$-0.0182,+0.0001$] \\
Whole image, $\alpha=1.5$ (pinned rerun) & 164 & $+0.0588$ & $+0.0410$ & $+0.0021$ [$-0.0034,+0.0076$] & [$-0.0062,+0.0101$] \\
Mass-matched whole image & 164 & $+0.0433$ & $+0.0280$ & $+0.0031$ [$+0.0000,+0.0060$] & [$-0.0015,+0.0076$] \\
\midrule
\multicolumn{6}{l}{\emph{FLUX P2, 5 tests}} \\
Whole image, $\alpha=1.5$ & 169 & $+0.0500$ & $+0.0240$ & $-0.0019$ [$-0.0050,+0.0012$] & [$-0.0060,+0.0021$] \\
Whole image, $\alpha=2$ & 166 & $+0.0797$ & $+0.0467$ & $+0.0025$ [$-0.0021,+0.0070$] & [$-0.0035,+0.0086$] \\
Whole image, $\alpha=2.5$\,$^\dagger$ & 166 & $+0.0992$ & $+0.0598$ & $-0.0014$ [$-0.0077,+0.0046$] & [$-0.0098,+0.0064$] \\
Whole image, $\alpha=1.5$ (pinned rerun) & 169 & $+0.0494$ & $+0.0236$ & $-0.0020$ [$-0.0050,+0.0010$] & [$-0.0059,+0.0019$] \\
Mass-matched whole image & 169 & $+0.0366$ & $+0.0179$ & $-0.0011$ [$-0.0031,+0.0009$] & [$-0.0036,+0.0015$] \\
\midrule
\multicolumn{6}{l}{\emph{Qwen P3, 17 tests}} \\
Layer schedule, $\alpha$ $2\to1$ & 19 & $+0.0207$ & $+0.0232$ & $+0.0062$ [$-0.0018,+0.0135$] & [$-0.0077,+0.0176$] \\
Layer schedule, $\alpha$ $2\to1.5$ & 19 & $+0.0723$ & $+0.0714$ & $+0.0075$ [$-0.0092,+0.0253$] & [$-0.0178,+0.0332$] \\
Layer schedule, $\alpha$ $2\to1.75$ & 19 & $+0.0852$ & $+0.0818$ & $+0.0003$ [$-0.0095,+0.0129$] & [$-0.0162,+0.0200$] \\
Step schedule, $\alpha$ $2\to1$ & 18 & $+0.0660$ & $+0.0558$ & $+0.0062$ [$-0.0102,+0.0127$] & [$-0.0176,+0.0168$] \\
Early layers only, $\alpha=2$ & 20 & $+0.0011$ & $-0.0018$ & $-0.0027$ [$-0.0165,+0.0075$] & [$-0.0254,+0.0117$] \\
Middle layers only, $\alpha=2$ & 18 & $+0.0274$ & $+0.0229$ & $-0.0002$ [$-0.0119,+0.0083$] & [$-0.0185,+0.0121$] \\
Late layers only, $\alpha=2$ & 20 & $+0.0712$ & $+0.0672$ & $-0.0008$ [$-0.0113,+0.0171$] & [$-0.0172,+0.0241$] \\
Late-layer decay, $\alpha$ $2\to1$ & 18 & $+0.0799$ & $+0.0701$ & $-0.0061$ [$-0.0164,+0.0114$] & [$-0.0230,+0.0184$] \\
$\alpha$ normalized by reference count & 20 & $+0.0653$ & $+0.0562$ & $+0.0012$ [$-0.0130,+0.0115$] & [$-0.0175,+0.0160$] \\
$\alpha$ normalized by token count & 20 & $+0.0914$ & $+0.0850$ & $-0.0032$ [$-0.0156,+0.0101$] & [$-0.0208,+0.0177$] \\
Attention-derived mask, soft, $\alpha=1.5$ & 19 & $+0.0426$ & $+0.0326$ & $-0.0035$ [$-0.0120,+0.0040$] & [$-0.0169,+0.0070$] \\
Attention-derived mask, hard, $\alpha=1.5$ & 19 & $+0.0088$ & $-0.0017$ & $-0.0092$ [$-0.0218,+0.0016$] & [$-0.0294,+0.0051$] \\
Whole image, $\alpha=1.5$ & 20 & $+0.0759$ & $+0.0782$ & $+0.0045$ [$-0.0032,+0.0173$] & [$-0.0087,+0.0218$] \\
Whole image, $\alpha=2.5$\,$^\dagger$ & 19 & $+0.1336$ & $+0.1199$ & $-0.0130$ [$-0.0507,+0.0107$] & [$-0.1167,+0.0374$] \\
Isolation of face tokens, $\alpha=2$ & 18 & $+0.0325$ & $+0.0381$ & $+0.0115$ [$-0.0054,+0.0292$] & [$-0.0153,+0.0379$] \\
Full isolation, $\alpha=2$\,$^\dagger$ & 18 & $-0.0186$ & $+0.0015$ & $+0.0190$ [$-0.0037,+0.0431$] & [$-0.0158,+0.0576$] \\
Frequency-split references, $\alpha=2$ & 19 & $+0.0699$ & $+0.0622$ & $+0.0032$ [$-0.0196,+0.0188$] & [$-0.0289,+0.0277$] \\
\midrule
\multicolumn{6}{l}{\emph{FLUX P3, 3 tests}} \\
Whole image, $\alpha=1.5$ & 26 & $+0.0630$ & $+0.0368$ & $+0.0041$ [$-0.0031,+0.0114$] & [$-0.0044,+0.0132$] \\
Whole image, $\alpha=2$ & 26 & $+0.1056$ & $+0.0533$ & $-0.0036$ [$-0.0127,+0.0052$] & [$-0.0151,+0.0073$] \\
Whole image, $\alpha=2.5$\,$^\dagger$ & 26 & $+0.1363$ & $+0.0653$ & $-0.0112$ [$-0.0215,-0.0027$] & [$-0.0243,-0.0009$] \\
\bottomrule
\end{tabular}%
}
\end{table}
\FloatBarrier

\end{document}